\documentclass[journal]{IEEEtran}
\pdfinfoomitdate=1 \pdftrailerid{}
\usepackage{amsmath,amssymb}
\usepackage{graphicx}
\usepackage{booktabs}
\usepackage{multirow}
\usepackage{url}
\usepackage{algorithm}
\usepackage{algpseudocode}
\usepackage{xcolor}
\usepackage{array}
\usepackage{tabularx}
\graphicspath{{figures/}}
\newtheorem{proposition}{Proposition}

\begin{document}

\title{Self-Validating Heuristics: Reliable Delivery under Distribution Shift in Language-Model-Driven Online Heuristic Design}

\author{Tianyu Wang, Xi Vincent Wang, Lihui Wang, and Mian Li%
\thanks{This work has been submitted to the IEEE for possible publication. Copyright may be transferred without notice, after which this version may no longer be accessible.}%
\thanks{This work was supported by the Swedish research centre of eXcellence in Production RESearch (XPRES).}%
\thanks{T. Wang and X. V. Wang are with the Department of Production Engineering, KTH Royal Institute of Technology, Stockholm, Sweden (e-mail: tianyuwa@kth.se).}%
\thanks{L. Wang is with the Department of Industrial and Systems Engineering, The Hong Kong Polytechnic University, Hung Hom, Kowloon, Hong Kong SAR, China, and also with the Department of Production Engineering, KTH Royal Institute of Technology, Stockholm, Sweden.}%
\thanks{M. Li is with the Global Institute of Future Technology, Shanghai Jiao Tong University, Shanghai, China.}%
\thanks{Corresponding author: Tianyu Wang.}}

\markboth{Preprint}{Self-Validating Heuristics}

\maketitle

\begin{abstract}
Language-model-driven heuristic search evolves programs on few training instances and delivers the training winner. Under distribution shift this winner often fails despite better archived programs. Most remedies alter training; we propose runtime self-validation. At deployment, it replays a greedily chosen archive portfolio plus a reference rule on the observed prefix and continues with the winner, using fixed checkpoints to bound replayed placements in bin packing.
On the main online bin-packing group, self-validation lowers waste from 2.31 to 1.85 percent and brings all 61 archives below BestFit on the test set.
It passes pre-specified tests on 540 new-seed instances and 180 from three held-out generators. On new instances of the test families, its archived programs lower waste by about 0.17 points beyond a switch between two classical rules. On the held-out generators it removes the collapse of pool delivery (8.56 to 4.89 percent) and is level with that switch (4.85). On an online knapsack it cuts the gap from 10.1 to 3.2 percent (3.1 with two members). Across four matched searches, the best retained programs differ by at most 0.14 points; the delivered programs, by up to 3.7.
\end{abstract}


\section{Introduction}

\IEEEPARstart{L}{arge} language models (LLMs) serve as variation operators in evolutionary computation~\cite{ecllmsurvey}.
FunSearch~\cite{funsearch} and Evolution of Heuristics (EoH)~\cite{eoh} use LLMs to evolve heuristics.
Other searches evolve complete metaheuristics and evolutionary algorithms~\cite{llamea,automoea,lama}.
Typically, an LLM writes or modifies programs, selection retains those that score well on training instances,
and the search delivers the training winner. Its held-out score is the reported performance.

Whether a heuristic designed on training instances generalizes beyond them is a long-standing question in
evolutionary computation. Genetic programming hyper-heuristics showed that the training instances
determine whether an evolved packing heuristic is a generalist or a specialist of one item
distribution~\cite{burke2006gp,burke2007jack}. The question has returned with LLMs~\cite{beyondhype,instspec}, and
recent remedies change what the search trains on: they evolve a
complementary set of heuristics~\cite{eohs}, add adversarial instances near the training ones~\cite{raise},
meta-optimize the search across tasks~\cite{moh}, or co-evolve instances with specialists~\cite{mosaic}.

\begin{figure}[t]
\centering
\includegraphics[width=252pt]{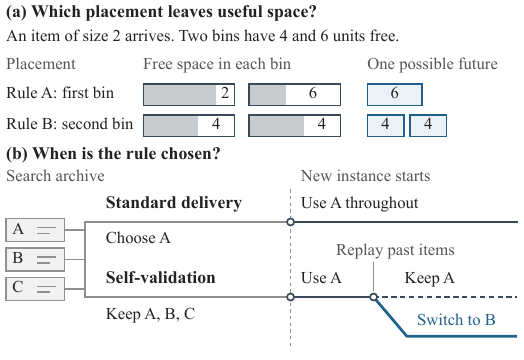}
\caption{Heuristic choice under distribution shift. (a) In this example each placement fits the arrivals in its own row, but needs another bin for the other row. The next items are unknown at placement time. (b) Self-validation can switch rules using only the input seen so far.}\label{fig:choice}
\end{figure}

Changing the input distribution can reverse which rule is preferable (Fig.~\ref{fig:choice}(a)), so a held-out failure can have two causes, which the delivered score conflates. A search may never write a good program, a failure of \emph{reach}, or it may write
one and deliver another, a failure of \emph{delivery}; the first calls for better generators, operators, prompts or
training instances, the second for a better way to deliver what the archive holds. Measuring the two separately on
the online bin-packing protocol of RAISE~\cite{raise}, which we re-implemented, shows that, under the item-distribution shifts we study, the second
dominates. The archives of four matched methods all contain programs at least as good as BestFit~\cite{binpacking} on average
over the test families, but the standard protocol delivers a specialist of the training distribution in most runs. Which specialist is
delivered depends on the run, a phenomenon we call the \emph{selection lottery}. This suggests improving delivery while keeping the search fixed.

A training-family pool makes delivery reliable within that family, whereas on an unseen distribution no target validation set exists offline and irrevocable placements rule out keeping parallel solutions. Instead, the items already arrived allow a small portfolio drawn from the finished archive to be compared at runtime (Fig.~\ref{fig:choice}(b)). The prefix winner takes over the live packing with earlier placements intact, adapting greedy portfolio construction~\cite{hydra,nemhauser1978} and follow-the-leader selection~\cite{azar1993,wei2020} to post-hoc delivery of evolved programs.

Our contributions are as follows.
\begin{enumerate}
\item We combine unchanged archived programs and a fixed reference rule in one online heuristic (Section~\ref{sec:svmethod}). Greedy selection guarantees a $(1-1/e)$ fraction of the optimal improvement in the source objective over the first member (Proposition~\ref{prop:greedy}). In bin packing, fixed checkpoints bound the number of replayed placements. Under rate stability, Proposition~\ref{prop:switch} bounds the cost of switching on the live packing.
\item We specify when prefix replay applies to an existing archive or an evolved heuristic set, and instantiate it on online bin packing and knapsack (Section~\ref{sec:instantiate}).
\item On online bin packing, self-validation lowers mean TEST waste in every group (from 2.31 to 1.85\% on the main group), brings all 61 archives below BestFit across nine groups and three LLMs, and beats the best single archived program in 31 of the 36 archives with a measured oracle. It passes pre-specified confirmations on 540 new-seed instances and 180 instances from three held-out generators (8.56 to 4.89\%), with the two-member fallback at 5.03\% on the latter set. On these sets its gains over pool delivery and the fallback also hold for the 41 archives that took no part in its design. On new instances of the test families its archived programs lower waste by about 0.17 points beyond a switch between two classical rules, and on the held-out generators it is level with that switch (Sections~\ref{sec:sv}--\ref{sec:rq5}). On knapsack, the full portfolio lowers the delivered gap from 10.1 to 3.2\%, and the two-member switch gives 3.1\% (Section~\ref{sec:rq6}).
\item We define the archive oracle and the delivery gap to separate reach from delivery (Section~\ref{sec:setting}). Across four matched methods on online bin packing (one a re-implementation of RAISE), archive oracles differ by at most 0.14 points while delivered programs differ by up to 3.7, and delivery also dominates on an online job shop and an online knapsack (Section~\ref{sec:h2h}).
\end{enumerate}

\section{Related Work}\label{sec:related}

\subsection{LLM-Driven Heuristic and Algorithm Design}

FunSearch~\cite{funsearch} pairs an LLM with an evaluator in an island-based program search, and EoH~\cite{eoh}
evolves code together with a description of its idea. Later methods add reflective feedback~\cite{reevo}, tree
search~\cite{mctsahd}, several objectives~\cite{meoh}, niching~\cite{partevo} or fine-tuning of the
generator~\cite{calm}. Nearly all of
these methods score candidates on a fixed, small training set and deliver the top-scoring program; Oved et
al.~\cite{illusion} show that single-seed evaluation can reorder such search strategies.

\subsection{Generalization of Designed Heuristics}

Generative hyper-heuristics evolved bin-packing and strip-packing heuristics with genetic
programming~\cite{burke2006gp,burke2010strip}, whose training instances decide between a generalist and a specialist~\cite{burke2007jack}. Policy matrices evolved for online bin packing are likewise tuned to one item distribution~\cite{asta2016}. Choosing the best-of-run individual on a validation set is an established remedy in
genetic programming~\cite{gagne2006}; pool delivery carries it to LLM-written heuristics. For LLM-designed heuristics, two benchmarking studies question generalization. Sim et
al.~\cite{beyondhype} place LLM-evolved bin-packing heuristics in an instance space and find that most of them
generalize worse than simple existing heuristics, with gains confined to small regions. Zhang et al.~\cite{instspec}
find that EoH's heuristic is about as good as BestFit over a wide range of instance features, and design and select
heuristics per instance subclass instead.

Other methods change how the search is trained. EoH-S~\cite{eohs} evolves a complementary \emph{set} of heuristics on
128 diverse training instances, RAISE~\cite{raise} adds an LLM-free inner loop that searches for hard instances in an
$\varepsilon$-ball around the nominal training instances, and MoH~\cite{moh} meta-optimizes the heuristic optimizer
with multi-task training for cross-size generalization. MOSAIC~\cite{mosaic} co-evolves instances and specialist
heuristics in a quality-diversity archive and delivers a portfolio, and Karimi et al.~\cite{karimi} show the LLM the
instances on which a heuristic underperforms. These methods act on the search (Table~\ref{tab:position}); MOSAIC extracts its
portfolio offline by a greedy step on validation instances, as we do, and reports the best of the portfolio per
instance, which an irrevocable online problem does not allow; we deliver from the archive a search already has and choose on the instance's own items.

\begin{table*}[t]
\centering
\caption{Where recent methods intervene. Gen.: changes the LLM generation step; Train.: changes the training
instances; Inst.\ gen.: generates instances during the search; Deliv.: changes which program is delivered or how;
Online: adapts during the target instance.}\label{tab:position}
\footnotesize
\setlength{\tabcolsep}{5pt}
\begin{tabularx}{\textwidth}{@{}lccccc>{\raggedright\arraybackslash}X@{}}
\toprule
Method & Gen. & Train. & Inst.\ gen. & Deliv. & Online & Delivered object\\
\midrule
EoH, ReEvo, MCTS-AHD~\cite{eoh,reevo,mctsahd} & \checkmark &  &  &  &  & one program, best on training instances\\
RAISE~\cite{raise} &  & \checkmark & \checkmark &  &  & one program, robust near the nominal instances\\
EoH-S~\cite{eohs} & \checkmark & \checkmark &  & \checkmark &  & a complementary set; its best member is scored here\\
InstSpecHH~\cite{instspec} &  & \checkmark &  & \checkmark &  & a program per instance subclass, chosen by features\\
MOSAIC~\cite{mosaic} & \checkmark & \checkmark & \checkmark & \checkmark &  & a portfolio of specialists\\
HeurAgenix~\cite{heuragenix} & \checkmark &  &  & \checkmark & \checkmark & a pool with an LLM or learned selector, on a known instance\\
DSevolve~\cite{dsevolve} & \checkmark &  &  & \checkmark & \checkmark & a rule portfolio with a selector trained on state features\\
Per-instance algorithm selection~\cite{satzilla,kerschke} &  &  &  & \checkmark &  & one algorithm, chosen by a trained feature model\\
Selection hyper-heuristics~\cite{hhsurvey,ross2002} &  &  &  &  & \checkmark & online switching among given low-level heuristics\\
\midrule
Pool delivery (Section~\ref{sec:d2}) &  &  &  & \checkmark &  & one archived program, best on a training-family pool\\
Self-validation (ours) &  &  &  & \checkmark & \checkmark & one online program switching among archived programs and a reference rule by replay\\
\bottomrule
\end{tabularx}
\end{table*}

\subsection{Selection Hyper-Heuristics, Algorithm Selection and Portfolios}\label{sec:selectionrelated}

Selection hyper-heuristics~\cite{hhsurvey,drake2020} choose low-level heuristics during a run from observed performance
or state features, including in bin packing~\cite{ross2002}. Per-instance selectors~\cite{rice,kerschke} typically
learn from instance features~\cite{satzilla}, sometimes obtained from short probe runs~\cite{kerschke}.
Portfolios can run several algorithms and keep the best~\cite{gomes2001}. Like our archive-based construction,
Hydra~\cite{hydra} adds the configuration with the largest marginal gain. Sim et al.~\cite{sim2015} retain a network
of generated bin-packing specialists. Ensembles of evolved dispatching rules use voting or weighting~\cite{park2018}.

Recent LLM-driven methods also pair portfolios with online or dynamic selection. HeurAgenix~\cite{heuragenix} selects among evolved heuristics during construction using an LLM or a fine-tuned model
and simulated continuations of the known instance. DSevolve~\cite{dsevolve} selects evolved dispatching rules
from state features at each job-shop event using a trained neural model. MuEvo~\cite{muevo} evolves selection
hyper-heuristic components. The single-best to virtual-best gap measures the potential gain from selection~\cite{bischl2016}.
Our delivery gap measures the loss from choosing one archived program, and our portfolio oracle
(Section~\ref{sec:portdeliv}) plays the role of the virtual best. Dynamic algorithm portfolios~\cite{gagliolo2007}, per-run algorithm selection~\cite{kostovska2022} and dynamic
algorithm configuration~\cite{dac} adapt the choice while a run proceeds. Chen and Liu~\cite{chen2026illuminating}
use quality-diversity search to evolve an archive of specialist heuristics and retrieve a match for each new instance.
Our selection hyper-heuristic packages unchanged archived programs and a reference rule behind the members' interface.
At each checkpoint it replays the requests revealed so far to select the active member (Section~\ref{sec:switch}).
To our knowledge, earlier LLM-based heuristic design has not combined these features in one online program
for irrevocable decisions without a learned selector or a runtime model call.

\subsection{Online Learning and Online Bin Packing}

Combining several online algorithms into one that competes with the best of them on every input goes back to Azar et
al.~\cite{azar1993}. Switching to the member with the best record so far is the follow-the-leader rule of prediction
with expert advice~\cite{cesabianchi2006}, applied to two simulated algorithms in learning-augmented caching~\cite{wei2020}, and Blum and Burch~\cite{blum2000} extend expert advice to metrical task
systems, in which moving between experts has a cost. With expert advice, full-information rules such as Hedge~\cite{freund1997} observe the
loss of every expert, whereas bandit rules such as UCB1~\cite{auer2002finite} and EXP3~\cite{auer2002nonstochastic}
observe only the loss of the expert that acted. Selection hyper-heuristics that credit only the applied heuristic receive bandit feedback; prefix replay gives full information, and Section~\ref{sec:sv} compares both. Learning-augmented online algorithms pair a prediction-following algorithm with a robust one~\cite{antoniadis2023}; our reference member plays that role without its worst-case guarantee, and Section~\ref{sec:properties} bounds handover loss directly.
In parallel online bin packing, the best of several completed packings determines the score~\cite{fekete2023parallel}. Here every switch inherits the one live packing. Sum-of-Squares~\cite{sumofsquares} adapts to an unknown discrete distribution without learning, and later algorithms estimate it online~\cite{gupta2020} or take predicted item frequencies as input~\cite{angelopoulos2023}; self-validation models no item distribution.

\section{Problem Formulation}\label{sec:setting}

\subsection{Online Heuristic Design under Distribution Shift}

We consider online problems in which an instance $I$ presents a sequence of requests $x_1,\dots,x_n$ that must be
answered irrevocably on arrival. In online bin packing, the requests are items of size $s_i\in(0,C]$, each placed into a bin of capacity $C$ with
room for it, either one already open or a new one. A heuristic $h$ is a program that, for
the current request and state, assigns a score to every feasible action, and the action with the highest score is
taken; in bin packing the actions are the bins that can hold the item, and the program reads the item size and the
remaining capacity of each of them, including unopened bins. The live evaluator starts with $n$ candidate bins, so the initial array length reveals the horizon. The cost of $h$ on a bin-packing instance is
its relative excess over the lower bound $L_1(I)=\lceil\sum_i s_i/C\rceil$,
\begin{equation}\label{eq:waste}
f(h,I)=\frac{\mathrm{bins}(h,I)-L_1(I)}{L_1(I)},
\end{equation}
which we report in percent as \emph{waste}. Automated heuristic design seeks a program in a space $\mathcal{H}$ of
programs that performs well on instances drawn from a target distribution $\mathcal{D}$,
\begin{equation}\label{eq:target}
h^\dagger\in\arg\min_{h\in\mathcal{H}}\ \mathbb{E}_{I\sim\mathcal{D}}\,[f(h,I)].
\end{equation}
The search cannot sample $\mathcal{D}$ and therefore cannot optimize (\ref{eq:target}) directly. It scores candidates on a training set $\mathcal{I}_{\mathrm{tr}}$ drawn from a
training distribution $\mathcal{D}_{\mathrm{tr}}$, and under distribution shift
$\mathcal{D}_{\mathrm{tr}}\neq\mathcal{D}$. In our main task the item distribution changes, while the instance sizes
and capacities remain within a known deployment range. A run of an LLM-driven search produces an archive
$\mathcal{A}\subset\mathcal{H}$, the distinct programs that were members of its population in any generation, and a
\emph{delivery rule}
$\delta$ returns the program $\pi^\star=\delta(\mathcal{A})$ that is handed over. The standard rule returns the
member of the final population $\mathcal{A}_{\mathrm{fin}}\subseteq\mathcal{A}$ with the best mean training cost,
\begin{equation}\label{eq:dtrain}
\delta_{\mathrm{tr}}(\mathcal{A})=\arg\min_{h\in\mathcal{A}_{\mathrm{fin}}}\ \frac{1}{|\mathcal{I}_{\mathrm{tr}}|}
\sum_{I\in\mathcal{I}_{\mathrm{tr}}}f(h,I).
\end{equation}

\subsection{Reach and Delivery}

Let $T(h)$ denote the cell-weighted mean cost of program $h$ on a held-out set TEST (a cell holds the instances of one family,
one item count and capacity), which enters neither the search nor the delivery rule. For one run we define the \emph{delivered score}, the \emph{archive oracle} and the
\emph{delivery gap},
\begin{equation}\label{eq:dog}
D=T(\pi^\star),\qquad O=\min_{h\in\mathcal{A}}T(h),\qquad G=D-O.
\end{equation}
The archive oracle measures \emph{reach}, the best program the search retained; it is computed after the run and never
used to select. The delivery gap is how far the delivered program falls short of it, and is nonnegative for every rule
that delivers a member of $\mathcal{A}$. For two methods $a$ and
$b$, the difference in delivered score is the sum of a reach part and a delivery part,
\begin{equation}\label{eq:decomp}
D_a-D_b=(O_a-O_b)+(G_a-G_b),
\end{equation}
and we call $(G_a-G_b)/(D_a-D_b)$ the \emph{delivery share} of the difference. A share near one means that the two
methods wrote programs of equal quality and differ in which one they delivered. Because $O$ selects and scores on the
same instances, it is an optimistic estimate of reach, more so for larger archives. We therefore report archive sizes
and a held-out $O$ chosen on one half of TEST and scored on the other.

\subsection{Portfolio Delivery}\label{sec:portdeliv}

A delivery rule need not return a member of $\mathcal{A}$. It may return a program $\pi_{\mathcal{P}}$ that contains a
portfolio $\mathcal{P}$ of archived programs, completed by a reference rule, and decides during each instance which member answers
each request. Such a program is itself an online heuristic and is scored like any other, and its cost can fall below
$O$. As a reference we report the \emph{per-instance portfolio oracle}, the TEST score of choosing on every instance
the member that is best on it. Like $O$, it is never used to choose. Reach in this paper always refers to $O$, the best single archived program.

\section{Method}\label{sec:method}

\begin{figure*}[t]
\centering
\includegraphics[width=\textwidth]{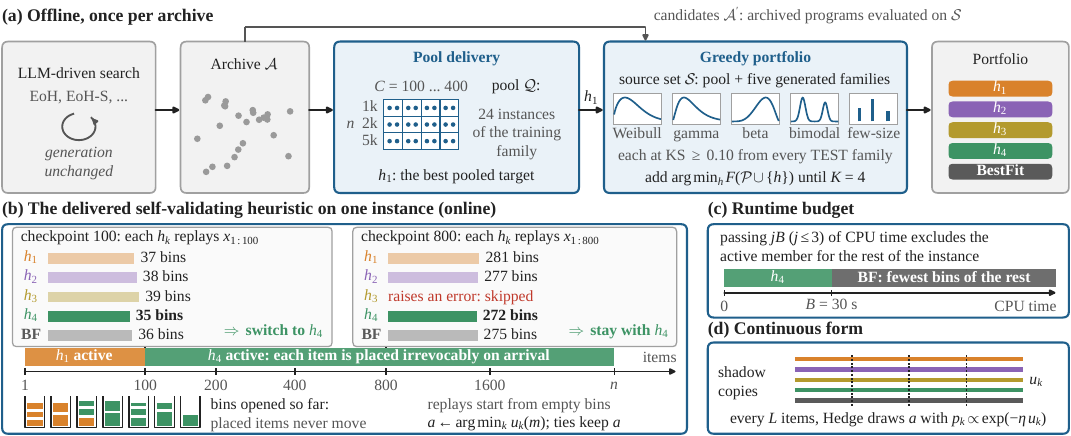}
\caption{Runtime self-validation. (a) Pool delivery (\ref{eq:dpool}) supplies $h_1$. Greedy selection on source instances (\ref{eq:portobj}) adds three archived members, followed by BestFit (BF). The guard uses TEST-family definitions. (b) Two of five checkpoints are illustrated. Each eligible member replays the revealed prefix from empty bins. The winner (\ref{eq:switch}) inherits the live packing. (c) CPU-budget handover using the last replay ranking. (d) Continuous shadow execution (Section~\ref{sec:continuous}).}
\label{fig:overview}
\end{figure*}

Pool delivery chooses one archived program on training-family instances. Runtime self-validation adds a portfolio and a switching rule (Fig.~\ref{fig:overview}).

\subsection{Pool Delivery}\label{sec:d2}

Pool delivery ranks programs on training-family instances grouped into cells (in bin packing, item count $n$ by capacity $C$). For pool $\mathcal{Q}$, with $\bar f_{\mathcal{Q}}(h)$
the cell-weighted mean cost of $h$ on $\mathcal{Q}$, the \emph{pooled target}, pool delivery returns
\begin{equation}\label{eq:dpool}
\delta_{\mathcal{Q}}(\mathcal{A})=\arg\min_{h\in\mathcal{A}_{\mathcal{Q}}}\bar f_{\mathcal{Q}}(h),
\end{equation}
where $\mathcal{A}_{\mathcal{Q}}\subseteq\mathcal{A}$ are the archived programs evaluated on the whole pool. A search
whose evaluator already scores programs on the pool has these values at no extra cost. For others, such as EoH, we
evaluate the members of every tenth generation on the pool after the run. Pool delivery is the selection baseline of
this paper. It initializes portfolios built from pool-scored archives. For EoH-S and knapsack, we start with the delivered program.

The pool can also be used inside the search, by scoring children on pool instances instead of the published training
set. Our pool-based searches score each child on five pool instances, chosen either as a fixed
random five or as a \emph{witness set} that is re-chosen as the population moves so that it reproduces the pool's
ranking (Algorithm~S1; labels prefixed with S refer to the supplement), and deliver the best member of their final population on these
five; for the witness set this is also its pool delivery (\ref{eq:dpool}) in nine of ten runs. Under pool delivery the two choices give similar TEST waste (Section~\ref{sec:controls}); what matters is that the scoring instances come from the pool.

\subsection{Runtime Self-Validation}\label{sec:svmethod}

Selection on a pool can use only what the pool covers. Runtime self-validation moves the final decision to run time,
onto the instance being solved. It consists of a portfolio chosen offline from the archive and an online rule that
switches among the portfolio members (Algorithm~\ref{alg:sv}).

\subsubsection{Portfolio construction}\label{sec:portfolio}
The first member $h_1$ is the run's pool delivery $\delta_{\mathcal{Q}}(\mathcal{A})$ where its archive is scored on the pool, and
otherwise the program it delivers, so the portfolio starts from the best available single choice. Further members should complement it on distributions other than the training one.
Since no TEST instance may be used, we build a set $\mathcal{S}$ of 64 source instances: the 24 pool instances
and eight draws from each of five generated families (Weibull with random shape and scale, gamma, beta, bimodal
mixtures and few-size discrete distributions). In our experiments each generated family is kept at
an empirical Kolmogorov--Smirnov (KS) statistic of at least 0.10, between item-size samples at each capacity, from every TEST
family. This guard is a safeguard of the evaluation, not a step of the method: it reads only the definitions of the
TEST families, and a user who does not know the deployment distribution omits it. Let
$\Phi$ be the six groups of $\mathcal{S}$ (the pool and the five generated families), $\mathcal{S}_\phi$ the instances
of group $\phi$, and $\beta_\phi>0$ BestFit's mean cost on them. The portfolio objective is the group-averaged,
BestFit-normalized cost of the per-instance best member,
\begin{equation}\label{eq:portobj}
F(\mathcal{P})=\frac{1}{|\Phi|}\sum_{\phi\in\Phi}\frac{1}{|\mathcal{S}_\phi|}\sum_{I\in\mathcal{S}_\phi}
\frac{\min_{h\in\mathcal{P}}f(h,I)}{\beta_\phi}.
\end{equation}
The normalization keeps groups with large absolute waste from dominating, and the per-instance minimum is the
quantity the switching rule tries to realize. Starting from $\mathcal{P}_1=\{h_1\}$, the greedy step adds the
candidate that lowers $F$ most, $\mathcal{P}_{k+1}=\mathcal{P}_k\cup\{\arg\min_{h\in\mathcal{A}'\setminus\mathcal{P}_k}F(\mathcal{P}_k\cup
\{h\})\}$, until $K=4$ members are chosen, where $\mathcal{A}'\subseteq\mathcal{A}$ are the archived programs evaluated
on $\mathcal{S}$. Greedy selection is near-optimal for the improvement of this objective over $h_1$
(Proposition~\ref{prop:greedy}). The delivered portfolio is completed by one fixed member that is not chosen: the
reference rule of the problem, $h_{K+1}=\rho$, on bin packing BestFit, the rule that already normalizes
(\ref{eq:portobj}). It gives the switch a member whose behavior does not depend on the archive, so that the program
can fall back on that rule. The greedy guarantee applies before the reference is appended, so an archived member can duplicate its behavior.

\begin{proposition}\label{prop:greedy}
For $\mathcal{R}\subseteq\mathcal{A}'$, let $g(\mathcal{R})=F(\{h_1\})-F(\{h_1\}\cup\mathcal{R})$. Then $g$ is
nonnegative, monotone and submodular, and for $K\ge 2$ the $K-1$ greedy additions $\mathcal{R}_{\mathrm{g}}$ satisfy
\begin{equation*}
g(\mathcal{R}_{\mathrm{g}})\ \ge\ \Bigl(1-\bigl(1-\tfrac{1}{K-1}\bigr)^{K-1}\Bigr)\,g^\ast\ \ge\ \bigl(1-\tfrac{1}{e}\bigr)\,g^\ast,
\end{equation*}
where $g^\ast=\max_{|\mathcal{R}|\le K-1}g(\mathcal{R})$.
\end{proposition}

The proof (Section~\mbox{S5-A}) writes $g$ as a positive combination of
facility-location functions and applies the classical guarantee of greedy maximization under a cardinality
constraint~\cite{nemhauser1978}.
By Proposition~\ref{prop:greedy}, with $K=4$ the greedy portfolio attains at least 70\% of the largest improvement over $h_1$ that any three
additions from $\mathcal{A}'$ could achieve on the source instances. The guarantee concerns the source objective and the archived
members; how well the source instances represent unseen distributions is an empirical question, which
Section~\ref{sec:rq5} examines.

\subsubsection{Switching on revealed items}\label{sec:switch}
The delivered program is a single online heuristic that starts with $h_1$. At each checkpoint
$m\in\mathcal{C}=\{100,200,400,800,1600\}$ that the instance reaches, it simulates every member from empty bins on the
revealed prefix $x_{1:m}$ and continues with
\begin{equation}\label{eq:switch}
a\leftarrow\arg\min_{k\in\{1,\dots,K+1\}}u_k(m),
\end{equation}
where $u_k(m)$ is the number of bins member $h_k$ uses on the prefix. A tie retains the active member if eligible and otherwise favors the lower index. Failed replays are skipped. The selected member places the current item in the live packing. A stateless member replaying a prefix sees $m$ candidate bins initially, whereas the live evaluator starts with $n$. Section~\ref{sec:schedule} gives the source-selected checkpoints.

\subsubsection{Runtime budget}
Total process CPU time includes all replays. At each elapsed threshold $B$, $2B$ and $3B$ ($B=30$\,s, one quarter of the evaluation limit), the current member is excluded. The replacement follows the latest successful replay ranking. A single long replay can cross multiple thresholds, irrespective of which member consumed the time. These handovers depend on machine speed (Section~\mbox{S5-B}2). An uncaught live scoring error incurs the evaluator's failure cost (Section~\ref{sec:protocol}).

\subsubsection{Checkpoint schedule}\label{sec:schedule}
The menu contained six candidate schedules that started at 100 items, doubled or quadrupled, and ended at 1{,}600 items or earlier (the source
instances have 1{,}000 to 5{,}000 items). The longest schedule gave the lowest source objective for the four archived members, averaged over the main group: $\{100,200,400,800,1600\}$, with 0.749 against 0.796 for
$\{100,400\}$ and a lower value for each of the ten archives.

\begin{algorithm}[t]
\caption{A self-validating online heuristic}\label{alg:sv}
\begin{algorithmic}[1]
\Require portfolio $h_1,\dots,h_{K+1}$ ($h_1$: first member; $h_{K+1}$: reference rule); checkpoints $\mathcal{C}$; CPU budget $B$
\State $a\gets 1$, $j\gets 1$; $S\gets[\,]$ \Comment{active member; items seen}
\For{each arriving item $x$}
  \State append $x$ to $S$
  \If{$|S|\in\mathcal{C}$}
    \For{each $h_k$ not excluded whose replay succeeds} $u_k\gets$ bins used by $h_k$ packing $S$ from empty bins \EndFor
    \State $a\gets\arg\min_k u_k$ over those $k$ (ties keep $a$; if no replay succeeds, keep $a$)
  \EndIf
  \While{$j\le 3$ and elapsed process CPU time $\ge jB$} $j\gets j+1$; exclude $h_a$ for the rest of the instance; $a\gets$ the
  best remaining member in the latest nonempty replay (ties or missing ranks: lowest eligible index; if none remain, keep $a$) \EndWhile
  \State place $x$ in the feasible bin that $h_a$ scores highest
\EndFor
\end{algorithmic}
\end{algorithm}

\subsubsection{Continuous form}\label{sec:continuous}
The checkpoints can be made dense without replaying the prefix at each of them. In the continuous form
(Algorithm~S2), every member packs its own shadow copy of the instance from the first item, so after $m$
items copy $k$ holds the $u_k(m)$ bins of (\ref{eq:switch}) without a simulation. The real items are still placed
irrevocably by the active member into the bins opened so far, whereas each copy opens exactly the bins its member
would open alone, so the counts compare the members on identical items. A copy differs from a replay only in the
number of empty bins it offers, $n$ instead of $m$, which a member's scores may read: three of the 41 members of the main group do, which changes 0.8\% of the checkpoint decisions (Section~\mbox{S5-B}2).

The active member is drawn before the first item ($h_1$ when following the leader) and re-chosen every $L$ items from these counts. The re-choice can
follow the leader, $a\leftarrow\arg\min_k u_k$ with ties keeping $a$, or apply any full-information rule of prediction
with expert advice to the counts; we use Hedge~\cite{freund1997}, which draws member $k$ with probability proportional
to $e^{-\eta u_k}$; $\eta=\infty$ denotes follow-the-leader with the tie rule above, which Hedge approaches as $\eta$
grows whenever the leader is unique. For a fixed portfolio, continuous execution uses $O(n)$ extra member placements. Both forms compare the members' counterfactual bin counts on the observed stream. The
runtime budget applies as in Algorithm~\ref{alg:sv}: when CPU time passes $B$, $2B$ or $3B$, the active member is
excluded, the remaining member with the fewest bins in its copy continues, and copies stop. Section~\ref{sec:sv} evaluates both forms; the checkpoint form is the default because its extra placement count is bounded independently of instance length (Section~\ref{sec:properties}).

\subsection{Instantiation on Other Online Problems}\label{sec:instantiate}

Algorithm~\ref{alg:sv} asks three things of a problem: a prefix that can be replayed from the requests alone, a cost
on the prefix that compares the members, and a checkpoint schedule matched to when the decisive evidence arrives. The
portfolio objective (\ref{eq:portobj}) carries over with each source group normalized by a reference rule of the
problem in place of BestFit, and the guard, Kolmogorov--Smirnov distance at least 0.10 between every generated source
family and every TEST family, is applied to the quantity that shifts. The first member is chosen as on bin packing (on the knapsack, the program the run
delivers), three archived members are added greedily, and the reference
rule is the fixed last member.

We instantiate the construction on an online knapsack (Section~\ref{sec:rq6}). Items with integer weights and values
arrive one at a time, the number of items $n$ and the capacity $C$ are known, and each item is accepted or rejected
irrevocably; the cost is the gap to the fractional optimum. A program sees the item, the remaining capacity and the
items seen so far. At the first item that fits once $m$ items have arrived, the $k\ge m$ items seen are replayed from an empty knapsack with capacity $Ck/n$, rounded, and horizon $k$, so
that every member faces the budget the prefix would have had, and the member with the smallest gap to the prefix's
fractional optimum continues. Because the capacity is a budget shared by all items, a member that accepts too much can
exhaust it before a late checkpoint, so the checkpoints come early and double: after 10, 20, 40, 80, 160, 320 and 640
items. The source instances are a 24-instance pool of the training class and eight instances of each of five generated
families (linear, power, lognormal and bimodal densities, and few distinct weights), guarded in their normalized
density, and each group is normalized by the mean of a sample-based density threshold, the Adaptive rule.

\subsection{Properties}\label{sec:properties}

\subsubsection{Prefix length}
The revealed items are a sample of the instance's own distribution, so the switch validates the members on the target
itself, provided that the items revealed early represent the rest of the instance. This
assumption can be stated as a \emph{rate-stability} condition on the members, which is stronger than stationary
arrivals because it also constrains how a member reacts to bins that another member opened. Suppose there are rates
$r_1,\dots,r_{K+1}$ and a
nondecreasing function $\Delta$ such that every member $h_k$, packing any $\ell$ consecutive items of the instance
from any live configuration reachable before them, opens between $\ell
r_k-\Delta(\ell)$ and $\ell r_k+\Delta(\ell)$ bins. The same envelope must hold for each prefix replay from $\ell$ empty bins and for standalone execution from $n$ empty bins. The rate $r_k$ describes the member's per-item bin consumption on the instance's
item distribution, and $\Delta$ absorbs the sampling deviation of a segment and the bins left open at a handover. Let
$b_k$ be the bins $h_k$ uses alone on the instance and $b_{\mathrm{SV}}$ those of the self-validating program with
checkpoints $m_1<\dots<m_c$ (those the instance reaches, $c\ge 1$), when no member fails or is excluded.

\begin{proposition}\label{prop:switch}
Under rate stability, with $r_{\min}=\min_k r_k$ and $r_{\max}=\max_k r_k$,
\begin{equation*}
b_{\mathrm{SV}}-\min_k b_k\ \le\ m_c\,(r_{\max}-r_{\min})+\frac{2n\,\Delta(m_c)}{m_c}+(c+2)\,\Delta(n).
\end{equation*}
\end{proposition}
\begin{IEEEproof}
Let $a_0$ denote the initial member, $m_0=1$ and $m_{c+1}=n+1$. The member $a_j$ chosen at checkpoint $m_j$ places the items $m_j,\dots,m_{j+1}-1$
(the switch precedes the placement of the checkpoint item), $m_{j+1}-m_j$ of them, so $b_{\mathrm{SV}}\le\sum_{j=0}^{c}\bigl((m_{j+1}-m_j)\,r_{a_j}+\Delta(m_{j+1}-m_j)\bigr)$. For $j<c$ we
bound $r_{a_j}$ by $r_{\max}$. The last member minimizes the simulated counts, $u_{a_c}(m_c)\le u_k(m_c)$ for the $k$
with $r_k=r_{\min}$, and every simulation starts from no bins, so $m_c r_{a_c}-\Delta(m_c)\le m_c
r_{\min}+\Delta(m_c)$, that is, $r_{a_c}\le r_{\min}+2\Delta(m_c)/m_c$. Hence $b_{\mathrm{SV}}\le (m_c-1)\,
r_{\max}+(n-m_c+1)\,r_{\min}+2(n-m_c+1)\Delta(m_c)/m_c+(c+1)\Delta(n)$, while $\min_k b_k\ge n\,r_{\min}-\Delta(n)$;
the difference is at most the stated bound because $r_{\min}\le r_{\max}$ and $m_c\ge1$. The proposition covers
follow-the-leader; a Hedge draw at finite $\eta$ need not minimize the counts.
\end{IEEEproof}

The first term allows any member to act before the last checkpoint. As a fraction of $n$, it is $m_c/n$ times the spread in member rates: 16\% of that spread for $m_c=1{,}600$, $n=10{,}000$, and 80\% for $m_c=800$, $n=1{,}000$. The second term captures uncertainty in the rates at the last checkpoint. If $\Delta(\ell)$ grows like $\sqrt{\ell}$, it is of order $n/\sqrt{m_c}$. The third term accumulates deviations from these rates across live segments and the standalone run. Fitting $\Delta$ to the replayed prefixes and observed live segments gives a loose in-sample bound: its median is 16.1 waste points against a median realized loss of 0.15 points (bin counts times $100/L_1$)
(Section~\mbox{S5-L}), illustrating the trade-off between early switching and prefix accuracy. The runtime safeguard falls outside the proposition.

\subsubsection{Cost}
A checkpoint at $m$ items costs $K+1$ simulations of $m$ items, so the schedule adds at most
$(K+1)(100+200+400+800+1600)=15{,}500$ item placements per instance with $K=4$, whatever the instance length; a
1{,}000-item instance reaches four checkpoints and replays 7{,}500. The continuous form places every item $K+1$ extra
times, 5{,}000 placements on a 1{,}000-item instance and 50{,}000 on a 10{,}000-item one. Beyond 3{,}100 items, checkpoints require fewer extra placements. CPU time also depends on the scoring program and the number of feasible bins. The wrapper stores the observed items. Section~\ref{sec:rq5} compares CPU times.

\section{Experimental Design}\label{sec:setup}

\begin{table*}[t]
\centering
\caption{Instance sets. Families: U Uniform, N Normal, L Lognormal, E Exponential, T Triangular. FR3, FR4 and NF2 gated the adoption of the schedule chosen on source instances. No program was run on FR5, FR6 and NF3 (same generators, new seeds) or on NF4 (three held-out generators) before the frozen method and its decision rules were fixed; the other test-side sets were seen during development.}\label{tab:sets}
\footnotesize
\setlength{\tabcolsep}{3.4pt}
\begin{tabular}{@{}llll@{}}
\toprule
Set & Item distribution & Sizes $n$ and capacities $C$ & Instances\\
\midrule
\multicolumn{4}{@{}l}{\emph{Online bin packing}}\\
Training (EoH, RAISE) & Weibull(45,3) & $n=5{,}000$, $C=200$ & 5\\
Selection pool $\mathcal{Q}$ & Weibull(45,3) & $n\in\{1\mathrm{k},2\mathrm{k},5\mathrm{k}\}\times C\in\{100,200,300,400\}$ & 24\\
Source instances (portfolio) & $\mathcal{Q}$ plus five generated families, KS $\ge 0.10$ from TEST & as $\mathcal{Q}$ & 64\\
TEST & U, N, L, E, T & $n\in\{1\mathrm{k},5\mathrm{k},10\mathrm{k}\}\times C\in\{100,200,300,400\}$, 5 each & 300\\
FR1, FR3, FR5 (fresh) & U, N, L, E, T & as TEST, new draws & 300 each\\
FR2, FR4, FR6 (new grid) & U, N, L, E, T & $n\in\{2\mathrm{k},20\mathrm{k}\}\times C\in\{50,150,500,1000\}$, 3 each & 120 each\\
NF, NF2, NF3 (new families) & Pareto; narrow band of middle-sized items & as TEST & 120 each\\
NF4 (new generators) & Schwerin, trimodal, small-heavy & as TEST & 180\\
ND (drift) & sizes drift upward within an instance & as TEST & 60\\

\midrule
\multicolumn{4}{@{}l}{\emph{Online knapsack} (item classes~\cite{pisinger2005}; $\kappa$: capacity over total weight)}\\
Training (EoH) & Uncorrelated & $n=500$, $\kappa=0.1$ & 5\\
Selection pool & Uncorrelated & $n\in\{200,500,1000\}\times\kappa\in\{0.05,0.1,0.2,0.4\}$ & 24\\
TEST & five correlated and similar-weight classes & as the pool, 5 each & 300\\
\bottomrule
\end{tabular}
\end{table*}

\begin{table*}[!t]
\centering
\caption{Matched head-to-head on the unseen-family bin-packing grid (waste \%, lower is better; five seeds per arm,
DeepSeek-flash, 1,000+20 samples). The archive oracle is reach; the delivery gap is delivered minus oracle. Uniform to
Triangular: delivered waste per TEST family. Evals/prog.: training-instance evaluations per program. Per-seed values in
Fig.~\ref{fig:reach}; bold: lowest waste or gap in each column.}
\label{tab:h2h}
\footnotesize
\setlength{\tabcolsep}{3pt}
\begin{tabular}{@{}lcccccccccc@{}}
\toprule
Arm & Delivered & Collapses & Oracle & Gap & Uniform & Normal & Lognormal & Exponential & Triangular & Evals/prog.\\
\midrule
BestFit & 2.22 & -- & -- & -- & \textbf{2.45} & \textbf{2.95} & 2.01 & 0.40 & 3.29 & --\\
EoH (published) & 5.79 & 4/5 & 2.06 & 3.74 & 7.02 & 8.52 & 1.96 & 2.59 & 8.88 & 5.0\\
RAISE (re-impl.) & 4.87 & 3/5 & 2.07 & 2.81 & 6.29 & 7.57 & 1.52 & 2.09 & 6.90 & 14.5\\
Pool-based (witness set) & 2.33 & 0/5 & 1.95 & 0.38 & 3.60 & 4.13 & \textbf{1.04} & 0.52 & \textbf{2.38} & 6.2\\
EoH-S (best member) & \textbf{2.10} & 0/5 & \textbf{1.93} & \textbf{0.17} & 2.49 & 3.05 & 1.77 & \textbf{0.39} & 2.78 & 128\\
\bottomrule
\end{tabular}
\end{table*}

The experiments first establish the premise of the method, that the held-out failure of these searches is a failure
of delivery (Section~\ref{sec:h2h}), and then address four research questions. RQ1: does runtime self-validation
deliver better heuristics than pool delivery and than alternatives that use the same information? RQ2: do its gains
hold on instances first evaluated after its design was fixed? RQ3: where does the gain come from, and how sensitive is it to
the design choices? RQ4: does it transfer to another online problem?

\subsection{Tasks and Instance Sets}

The main task is online bin packing under RAISE's protocol~\cite{raise}, scored by the cell-weighted mean of
(\ref{eq:waste}); BestFit wastes 2.22\% on TEST. Table~\ref{tab:sets} lists the instance sets. Training follows RAISE
and uses five Weibull(45,3) instances. TEST covers five item families that do not occur in training. The selection
pool is drawn from the training family only, which models a deployment whose sizes and capacities are known but whose
item distribution is not; a pool at the training capacity alone delivers worse programs
(Section~\mbox{S4-B}), so part of what the pool repairs is the size and capacity range that the standard
training set lacks.

The later sets come in three designs: fresh draws of the TEST grid, size and capacity combinations outside TEST and
the pool with four new capacities, and two new item families. They differ in when programs were first run on them. TEST was in view
throughout development. FR1, FR2 and NF (540 instances in total), and a separate drift set ND, were first evaluated after an earlier configuration of the method was
fixed (the $K$ archived members, checkpoints after 100 and 400 items). The schedule of Section~\ref{sec:schedule}
was then chosen on the source instances and checked on a first round of further sets (FR3, FR4, NF2), and the
reference member was added with all of these results known, so these sets are
development sets, like TEST. FR5, FR6 and NF3 repeat the three designs with new seeds; no program was run on them until the
method and a decision rule for them had been written down, and a fourth confirmation set NF4 (180 instances) tests the frozen method on three held-out generator specifications (Section~\mbox{S1-D}).

\subsection{Compared Methods}

We compare four searches. EoH~\cite{eoh} selects on the five training instances of Table~\ref{tab:sets} by (\ref{eq:dtrain}). RAISE~\cite{raise} adds
adversarial instances in an $\varepsilon$-ball around the nominal ones; since no code is public, we re-implemented it
from its paper, and as the re-implementation does not reproduce its reported level at its training size, every
comparison with RAISE holds within our implementation (Section~\mbox{S1-B}1). EoH-S~\cite{eohs} is run from its public code on its 128 diverse training instances and delivers its
best set member. The pool-based search scores children on pool instances (the witness set of Section~\ref{sec:d2},
or a fixed random five in a control); the head-to-head uses the witness set, and per-archive tables and figures label its archives \emph{witness}. The four searches are matched in
generator and in LLM sample budget, not in instance evaluations, which Table~\ref{tab:h2h} reports.

Self-validation is applied after the search to the archives of
these runs. The classical baselines are BestFit, FirstFit, WorstFit, the Sum-of-Squares rule~\cite{sumofsquares}, and
classical rules under the same switching rule as self-validation. InstSpecHH~\cite{instspec}, MOSAIC~\cite{mosaic}, HeurAgenix~\cite{heuragenix} and DSevolve~\cite{dsevolve} modify search or rely on offline subclass features, known-instance rollouts or state-feature networks and are not run; feature-based selection is represented by a 64-instance 3-NN selector and a 1{,}008-instance multi-output Random Forest regressor evaluated once at 400 items (Section~\mbox{S5-J}) and at all five checkpoints (RQ1--RQ2).

\subsection{Implementation and Parameter Settings}

Table~S4 lists the settings. All searches except EoH-S keep EoH's prompts and operators; only the
training instances, the scoring of children and the delivery rule differ. RAISE's inner loop follows its paper, with
the choices it leaves open fixed before any run (Section~\mbox{S1-B}1). EoH-S
evaluates all 128 of its training instances, as its paper does, and delivers the set member with the best training
mean, as RAISE evaluated it. Its training shapes include Weibull shape~1, which is the Exponential TEST family; we keep
this published design, which favors EoH-S on that family.

\subsection{Performance Measures and Statistical Analysis}\label{sec:protocol}

We report the delivered TEST score, the archive oracle and the delivery gap~(\ref{eq:dog}), the number of
collapses, and the instance evaluations per program. A bin-packing run \emph{collapses} when its delivered waste
exceeds 5\%, more than twice BestFit's, which in practice marks a specialist of the training distribution. The \emph{selection lottery} of the introduction is a delivery gap that is large and varies across
runs. On the knapsack the score is the gap to the fractional optimum, also lower-is-better. An instance on which a
program raises an error or exceeds its CPU-time limit (120\,s on bin packing, 60\,s on the knapsack) is counted at the evaluator's value for a failed instance, on bin packing a
waste of 1{,}000\%; no self-validating program failed an instance on TEST or the confirmation sets.

Comparisons use exact one-sided permutation tests over
seeds, paired across archives where two deliveries come from the same archive, and 95\% percentile bootstrap intervals
of mean differences (the main ones are collected in Table~S7). The unit of
replication is the archive, so tests and intervals describe variation over searches on the given instance sets. The hypotheses of each pre-specified comparison, with their direction and margin, were fixed before the
comparison was run, which is why the tests are one-sided; a superiority comparison counts as supported when the mean difference
exceeds its margin (0.05 or 0.10 points on bin packing) and the test against no difference gives $p<0.05$, and non-inferiority requires the upper confidence bound to lie below its margin. For the confirmation sets, the decision rules and gated comparisons with Holm corrections (nine on FR5, FR6 and NF3; three on NF4) were documented by the authors before evaluation (RQ2), without independent registration timestamps; $p$ values on TEST and the development sets are descriptive. The supplement lists the hypotheses and their outcomes
(Section~\mbox{S1-C}) and gives the full experimental details (Section~S1).

\section{Results}\label{sec:results}

\subsection{How Much of the Held-Out Difference Comes from Delivery?}\label{sec:h2h}\label{sec:controls}

\begin{figure*}[t]
\centering
\includegraphics[width=\textwidth]{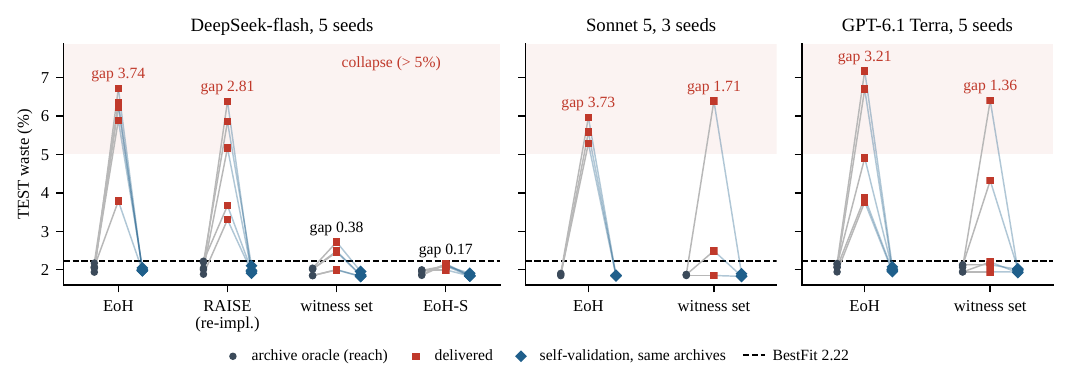}
\caption{Reach, delivery and self-validation on the unseen-family grid. Left: the matched head-to-head (DeepSeek-flash,
five seeds). Middle and right: the replications with Claude Sonnet~5 (three seeds) and GPT-6.1 Terra (five seeds). For each arm and seed, the archive oracle
(circle) is joined to the delivered program (square) and to self-validation applied to the same archive (diamond). Above each arm: its mean delivery gap. Shaded: collapse; dashed: BestFit.}
\label{fig:reach}
\end{figure*}

Under one generator and one sample budget, the four searches reach similar programs (Table~\ref{tab:h2h},
Fig.~\ref{fig:reach}): the mean archive oracles range from 1.93 to 2.07\%, and every run's archive contains a program whose mean waste over the five families is at or below BestFit's. Their delivered programs, however, differ widely. EoH delivers 5.79\% and collapses in four of five seeds, and our
re-implementation of RAISE inherits the failure (4.87\%): its adversarial instances lie within 0.0014--0.0022
of the nominal ones, while the TEST families lie at 0.0030--0.0076 under RAISE's histogram metric. The delivery gaps range from
0.17 to 3.74 points, so the methods that fail on TEST deliver the wrong program rather than failing to write a good
one. The pool-based search delivers 2.33\% and EoH-S, which trains on 128 diverse instances,
2.10\%, at similar reach (1.95 against 1.93\%; the held-out reach interval in Table~\ref{tab:reach} covers zero). The small delivered difference makes its delivery share unstable.

Applied to the same archives
(Fig.~\ref{fig:reach}), self-validation is below the archive oracle in 31 of 36 (1.93 against 1.99\% on average),
although the oracle program is one of its members in only eight of them, and below BestFit in 36 of 36
(Section~\ref{sec:sv}): by switching among members, the best archived one of which wastes 2.06\% on average, it delivers what no
choice of one archived program can.

Per family (Table~\ref{tab:h2h}), the programs delivered by EoH and RAISE match or
beat BestFit only on Lognormal items and waste 6--9\% on Uniform, Normal and Triangular ones: they are specialists of the training shape.

\begin{table*}[t]
\centering
\caption{Reach versus delivery for each pair of methods (waste points). Delivered: difference in mean delivered TEST
waste. In-sample: difference in mean archive oracle and the delivery share, the fraction of the delivered difference
that is delivery gap. Held-out: the same with the oracle chosen on a random half of TEST and scored on the other half
(200 splits per run; interval over seeds). Archive: mean number of distinct programs per run (first / second
method). In the third pair the delivered difference is small, so its share is not informative.}\label{tab:reach}
\footnotesize
\setlength{\tabcolsep}{4.5pt}
\begin{tabular}{@{}llccccccc@{}}
\toprule
 & & & \multicolumn{2}{c}{In-sample} & \multicolumn{3}{c}{Held-out} & \\
\cmidrule(lr){4-5}\cmidrule(lr){6-8}
Pair & Generator & Delivered & Reach & Share & Reach & 95\% interval & Share & Archive\\
\midrule
Pool-based $-$ EoH & DeepSeek & $-3.46$ & $-0.10$ & 0.970 & $-0.10$ & $[-0.20, +0.00]$ & 0.972 & 115 / 44\\
Pool-based $-$ RAISE & DeepSeek & $-2.54$ & $-0.12$ & 0.954 & $-0.11$ & $[-0.25, +0.03]$ & 0.957 & 115 / 115\\
Pool-based $-$ EoH-S & DeepSeek & $+0.24$ & $+0.02$ & 0.909 & $+0.03$ & $[-0.07, +0.12]$ & 0.882 & 115 / 158\\
EoH $-$ pool-based & Sonnet~5 & $+2.03$ & $+0.01$ & 0.995 & $+0.01$ & $[-0.02, +0.04]$ & 0.996 & 48 / 77\\
EoH $-$ pool-based & GPT-6.1 & $+1.89$ & $+0.04$ & 0.981 & $+0.03$ & $[-0.07, +0.13]$ & 0.982 & 38 / 88\\
\bottomrule
\end{tabular}
\end{table*}

Table~\ref{tab:reach} decomposes each pairwise difference by (\ref{eq:decomp}). In sample, at least 95\% of the
delivered difference is delivery gap in the four pairs with differences above one point, and no difference in reach among the five pairs exceeds 0.12 points. The archive oracle selects and scores on the same instances and is therefore optimistic;
chosen on half of TEST and scored on the other half, it rises by at most 0.013 points (0.003 on average), and every
share stays between 0.882 and 0.996. Resampling seeds for the DeepSeek and Sonnet~5 pairs, the 95\% intervals for the three pairs with large delivered differences stay between 0.89 and 1.03. This ratio does not establish the direction of the Sonnet difference. After subsampling the larger archives, all four shares lie between 0.93 and 1.00
(Section~\mbox{S3-D}).

\begin{figure}[t]
\centering
\includegraphics[width=252pt]{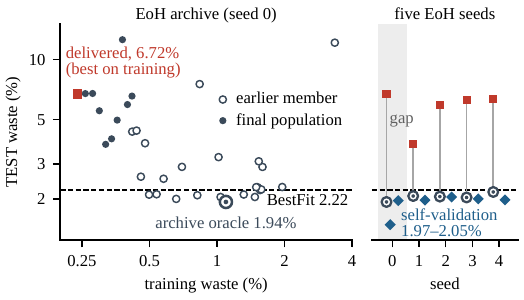}
\caption{The selection lottery. Left: the archived programs of one EoH run (the worst delivery of five seeds), by
training score and by waste on the held-out set (TEST). The standard rule delivers the program with the best training
score (square), although the archive holds programs below BestFit; the best of them is the archive oracle (ring).
Five early programs above 40\% lie outside the frame. Right: all five seeds (shaded: the run on the left), each archive oracle joined to the
delivered program, and self-validation on the same archives (diamonds, Section~\ref{sec:sv}), at 1.97 to 2.05\%.}\label{fig:lottery}
\end{figure}

The lottery arises because training scores track TEST performance poorly: over the 39 programs of the archive in Fig.~\ref{fig:lottery}, training and TEST scores are uncorrelated
(Kendall's $\tau=-0.04$), and across all five seeds $\tau$ lies in $[-0.16, +0.07]$ for EoH and $[-0.21, -0.01]$ for RAISE, versus $[+0.15, +0.49]$ for the pool-based search. Evolution improves on the observed mean reach of the LLM-written generation~0 (2.22\% for EoH and RAISE, 2.18\% for pool-based): EoH reaches 2.06\% by generation 10 and gains nothing thereafter, whereas pool-based search continues to 1.95\%. Over the full runs the archives contain means of 6.4 and 54.0 distinct below-BestFit programs, respectively. One RAISE oracle matches BestFit. EoH's archive oracles enter in generations 2 to 7 and agree with BestFit on 81 to 84\% of placements, where FirstFit agrees on 77\% (Section~\mbox{S3-C}). Delivery also dominates on an online job shop (share 0.89) and an online knapsack (share above 1, as pool-based search delivers 4.74 gap points better despite 1.01 points worse reach; Section~\mbox{S3-D}).

Two further generators show similar descriptive shares (Section~\mbox{S3-E}). With Claude
Sonnet~5 (three seeds per arm), EoH collapses in every seed although its archives reach 1.875\%, against 1.865\% for
the pool-based search; reach agrees within 0.04 points at 95\%, and 99.5\% of the delivered difference of 2.03 points is
delivery gap. With GPT-6.1 Terra (five seeds per arm), EoH delivers 5.28\% with two collapses and the pool-based search
3.40\% with one; the archives reach 2.07 and 2.04\%, and 98\% of the difference is delivery gap; the delivered differences themselves are not resolved at these seed counts ($p=0.20$ and $0.067$). One pool-based search per generator still
delivers a collapsing specialist that the Weibull pool ranks first, although its archive holds programs at
1.88--2.06\% (Sonnet~5) and 2.06\% (GPT-6.1) on TEST (RQ1). Under the shifts studied here, the held-out failure of the
standard protocol is thus a failure of delivery.

Selection on the pool removes most of this loss (Section~\mbox{S4-A}). Scoring children on pool instances
and delivering by the pooled target lowers EoH's 5.84\% to 2.31\% over ten seeds per arm ($-3.53$ points, 95\% interval $[-4.05, -2.92]$) and
removes its collapses in these ten seeds. One of two later pool-based runs collapsed under pool delivery. What matters is that the scoring instances come from the pool rather than how they are chosen:
under pool delivery, a fixed random five from the pool gives 2.28\% and the witness set 2.31\%. Pool delivery alone recovers most of
EoH's loss from its own archives (3.63\%), and the effect holds on FR1, FR2 and NF (Section~\mbox{S4-A}). Selection is bounded by what its instances cover, however: under
pool delivery, Normal and Uniform items remain the worst families (4.07\% and 3.56\%), because a training-family pool
cannot validate a program on a distribution it does not contain; this is the gap that runtime self-validation addresses.

\subsection{RQ1: Does Self-Validation Deliver Better Heuristics?}\label{sec:sv}

\begin{table}[t]
\centering
\caption{Runtime self-validation on the unseen-family grid (waste \%, mean over archives; BestFit 2.22, BestFit/Sum-of-Squares switch 1.99). Own: the
search's delivery; Pool: pool delivery; Fallback: the portfolio reduced to its first member and the reference rule;
Self-val.: the checkpoint form, followed by the number of its archives below BestFit; Cont.: the continuous form;
Ref.: the per-instance best member on TEST, never used to choose; bold: lowest delivered waste. EoH-S rows: Own,
EoH-S's delivered program, is the first member of a portfolio from EoH-S's final set of ten (EoH-S fallback is evaluated on the confirmation sets in Section~\mbox{S1-D}8).}\label{tab:sv}
\footnotesize
\setlength{\tabcolsep}{2pt}
\begin{tabular}{@{}lccccccc@{}}
\toprule
Archives & Own & Pool & Fallback & Self-val. & $<$BestFit & Cont. & Ref.\\
\midrule
DeepSeek witness (10) & 2.32 & 2.31 & 1.92 & 1.85 & 10/10 & \textbf{1.81} & 1.67\\
DeepSeek EoH (10) & 5.84 & 3.63 & 2.10 & 1.99 & 10/10 & \textbf{1.94} & 1.79\\
DeepSeek RAISE (5) & 4.87 & 4.21 & 2.08 & 1.98 & 5/5 & \textbf{1.92} & 1.78\\
Sonnet~5 witness (3) & 3.58 & 3.39 & 1.95 & 1.85 & 3/3 & \textbf{1.80} & 1.65\\
Sonnet~5 EoH (3) & 5.61 & 2.03 & 1.90 & 1.85 & 3/3 & \textbf{1.82} & 1.70\\
GPT-6.1 witness (5) & 3.40 & 3.40 & 2.06 & 1.98 & 5/5 & \textbf{1.92} & 1.76\\
GPT-6.1 EoH (5) & 5.28 & 3.15 & 2.09 & 2.00 & 5/5 & \textbf{1.95} & 1.79\\
\midrule
EoH-S, its pool (10) & 2.12 & -- & -- & 1.86 & 10/10 & \textbf{1.82} & 1.64\\
EoH-S, our pool (10) & 2.43 & -- & -- & 1.83 & 10/10 & \textbf{1.79} & 1.64\\
\bottomrule
\end{tabular}
\end{table}

\begin{figure*}[t]
\centering
\includegraphics[width=0.85\textwidth]{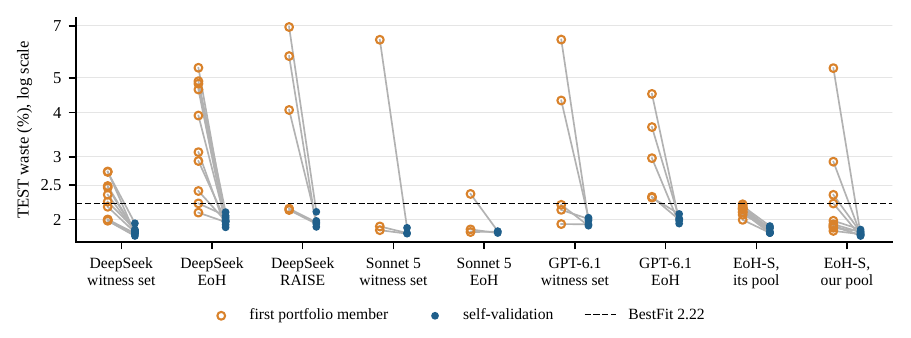}
\caption{Self-validation per archive on the unseen-family grid. For each of the 61 archives of Table~\ref{tab:sv}, the
first portfolio member (open circle: pool delivery, or EoH-S's own delivery for the EoH-S rows) is joined to the
self-validating program (filled); the dashed line marks BestFit. The vertical axis is logarithmic.}
\label{fig:svarchives}
\end{figure*}

Self-validation lowers the mean delivered waste in every group of archives we studied, and each of the 61 archives
lands below BestFit (Table~\ref{tab:sv}, Fig.~\ref{fig:svarchives}). On the ten DeepSeek archives
of the pool-based search, self-validation delivers 1.85\% against 2.31\% for pool delivery (paired $p=0.001$; 95\%
interval of the difference $[-0.62, -0.31]$), where only four of the ten pool deliveries were below BestFit. Over all
twelve archives of this arm, including two searches run later, self-validation lowers waste from 2.60 to
1.87\% ($p<0.001$; Section~\mbox{S5-H}).

Self-validation also repairs what selection could not: the Sonnet~5 search
whose pool delivery collapsed improves from 6.40 to 1.90\%, EoH's archives fall from 5.84 to 1.99\%, and RAISE's archives fall from 4.87\% own and 4.21\% pool delivery to 1.98\% ($p=0.031$, five of five below BestFit and four below their own archive oracle; Section~\mbox{S5-D}). On the ten GPT-6.1 Terra
archives, the first portfolio member delivers 3.27\% and self-validation 1.99\% (paired $p=0.001$), ten of ten below
BestFit.

\begin{table}[t]
\centering
\caption{Self-validation and alternatives that use the same information, on the ten DeepSeek archives (mean waste
\%). Upper block: the default, the continuous form (Section~\ref{sec:continuous}) and the default with a second
classical rule as a further fixed member. Middle block: the portfolio reduced to its first member and BestFit, classical
rules under the same switch (one program per set), and a selector on prefix features. Lower block: online-learning
rules with bandit feedback over the same members, tuned on the source
instances. $^*$: worse than the default; $^\dagger$: better than the default, each with paired
one-sided $p<0.05$; bold: best in each column.}\label{tab:alternatives}
\footnotesize
\setlength{\tabcolsep}{2.2pt}
\begin{tabular}{@{}lcccc@{}}
\toprule
Delivered program & TEST & FR1 & FR2 & NF\\
\midrule
Self-validation, checkpoints (default) & 1.85 & 1.96 & 1.58 & 11.73\\
Self-validation, continuous form & \textbf{1.81}$^\dagger$ & \textbf{1.92}$^\dagger$ & \textbf{1.52}$^\dagger$ & 11.68$^\dagger$\\
Self-validation with a Sum-of-Squares member & 1.83$^\dagger$ & \textbf{1.92}$^\dagger$ & \textbf{1.52}$^\dagger$ & \textbf{11.36}$^\dagger$\\
\midrule
First member + BestFit (fallback) & 1.92$^*$ & 2.03$^*$ & 1.68$^*$ & 12.12$^*$\\
BestFit + Sum-of-Squares, same switch & 1.99$^*$ & 2.09$^*$ & 1.72$^*$ & 11.45$^\dagger$\\
BestFit + Sum-of-Squares + FirstFit & 1.99$^*$ & 2.09$^*$ & 1.72$^*$ & 11.45$^\dagger$\\
Prefix-feature selector (3-NN) & 2.07$^*$ & 2.13$^*$ & 1.73$^*$ & 12.21$^*$\\
\midrule
UCB1, live feedback & 2.17$^*$ & 2.24$^*$ & 1.90$^*$ & 12.53$^*$\\
EXP3, live feedback & 2.16$^*$ & 2.23$^*$ & 1.87$^*$ & 13.65$^*$\\
\bottomrule
\end{tabular}
\end{table}

Table~\ref{tab:alternatives} compares self-validation with alternatives that use the
same information. Reduced to its first member and the reference rule, the portfolio is already strong (1.92\%), which
shows that validating on revealed items carries much of the gain: of the 0.46 points by which self-validation improves
on pool delivery, switching between the pool delivery and BestFit on the revealed items accounts for 0.39, and the
further archived members for 0.07 ($p=0.002$; interval $[-0.098, -0.038]$). The fallback uses $K=1$ and omits the CPU budget, which changes no TEST instance in this group. The confirmation sets compare the full, budgeted method with this same fallback.

Classical rules under the same switch stay behind on the
grid sets: BestFit
with the distribution-adaptive Sum-of-Squares rule~\cite{sumofsquares}, with or without FirstFit, delivers 1.99\% on
TEST and is worse than self-validation on TEST and both fresh sets ($p=0.001$), with 63 to 69\% of its gain over BestFit on the five grid sets (TEST, FR1, FR2, FR5 and FR6); on the new families the two rules
complement each other and the pair is lower (11.45 against 11.73\%). The margin over this classical switch depends on the archive (Table~\ref{tab:sv}): five groups (the DeepSeek and Sonnet~5 pool-based archives, the Sonnet~5 EoH archives and both EoH-S groups) deliver 1.83 to 1.86\%, 0.12 to 0.16 points below it, whereas the DeepSeek EoH, RAISE and GPT-6.1 archives deliver 1.98 to 2.00\%, within 0.02 points of it. In the latter groups self-validation brings the delivery to the level of a classical portfolio; in the former it goes below that level.

A per-instance 3-NN selector on seven features of the first 400 items trained on the same 64 source instances is worse on every set ($p\le 0.017$). Scaling feature selection up to a 14-feature multi-output Random Forest trained on 1{,}008 source instances and re-predicting at all five checkpoints (RF-5ck; evaluated on TEST and the confirmation sets, Section~\mbox{S5-J}) gives similar mean waste on the original grid (TEST 1.84\%, FR5 1.88\%), has higher mean waste on new capacities (FR6 1.65 against 1.59\%, raw $p=0.017$, Holm $p=0.066$), and has higher waste than self-validation on NF3 and NF4 (NF3 12.09 against 11.67\%, Holm $p=0.015$; NF4 5.29 against 4.89\%, $p=0.002$).

With Sum-of-Squares as a further fixed member, waste
falls by 0.03 to 0.06 points on the three grid sets and by 0.37 points on the new families (11.36\%); we keep one
reference rule, because a second would be chosen on these sets.

The continuous form of Section~\ref{sec:continuous} lowers waste further on these stationary benchmarks. Re-choosing the member with the fewest
bins every 100 items (Algorithm~S2 with $\eta=\infty$; both settings chosen on the source instances,
Section~\mbox{S5-K}), it is 0.03 to 0.06 points below the checkpoint form on every set of Table~\ref{tab:alternatives}, in every archive ($p=0.001$), at
$K+1$ extra placements per item and a median 5.1 times its CPU time. On the other archive groups of Table~\ref{tab:sv} it
lowers TEST waste by 0.03 to 0.06 points in all eight ($p\le 0.003$ for the three with ten archives;
Section~\mbox{S5-K}). With feedback from the active member alone, UCB1~\cite{auer2002finite} and EXP3~\cite{auer2002nonstochastic} (fixed random seed) over the same members deliver 2.17
and 2.16\% on TEST and are worse than the checkpoint form on every set ($p\le 0.001$). The checkpoint form remains the
default because the number of replayed placements is bounded whatever the instance length, at a loss of at most 0.06 points
against the continuous form on the sets of Tables~\ref{tab:sv} and~\ref{tab:alternatives}. Under drift within an instance (ND) the checkpoint form is also the better one on the ten main archives, 12.70 against 14.78\% ($p=0.002$; Section~\mbox{S5-H}).

Applied to EoH-S's final set of ten, with EoH-S's own delivery as the first member, self-validation improves
EoH-S's delivered heuristic on each confirmation set ($p=0.001$; Section~\ref{sec:rq4}).

\subsection{RQ2: Is It Confirmed on Instances Evaluated Afterwards?}\label{sec:rq4}

\begin{table}[t]
\centering
\caption{Confirmation on the sets first evaluated after the method and its decision rule were fixed (waste \%, mean over the
ten DeepSeek archives; no instance failed). Class.: BestFit and Sum-of-Squares under the same switch. Pool: pool delivery, the first member. Static: the archived program with
the lowest source objective, delivered alone. Earlier: the $K$ archived members with checkpoints 100 and 400.
Fallback: the first member and BestFit. Archive: the $K$ archived members without the reference rule. Fallback, Archive and Self-val. use the default schedule; bold: lowest in each row.}\label{tab:confirm}
\footnotesize
\setlength{\tabcolsep}{2.6pt}
\begin{tabular}{@{}lcccccccc@{}}
\toprule
Set & BestFit & Class. & Pool & Static & Earlier & Fallback & Archive & Self-val.\\
\midrule
FR5 & 2.26 & 2.01 & 2.30 & 2.11 & 2.03 & 1.94 & 1.91 & \textbf{1.88}\\
FR6 & 1.99 & 1.71 & 2.07 & 1.81 & 1.77 & 1.68 & 1.62 & \textbf{1.59}\\
NF3 & 12.08 & \textbf{11.48} & 20.04 & 13.05 & 11.88 & 12.08 & 11.74 & 11.67\\
NF4 & 5.15 & \textbf{4.85} & 8.56 & 6.22 & -- & 5.03 & 5.16 & 4.89\\
\bottomrule
\end{tabular}
\end{table}

These sets test new input streams for the existing archive cohorts. We fixed the method and its decision rule before any program ran on FR5, FR6 and NF3
(Section~\ref{sec:setup}). On the ten DeepSeek archives the rule required that, on FR5, self-validation be below the
fallback and below the earlier configuration by at least the margin of 0.05 points with $p<0.05$, and that on FR6
and NF3 it be no worse than either by more than the margin. All parts hold (Table~\ref{tab:confirm}): the differences
from the fallback are $-0.06$, $-0.09$ and $-0.40$ points (95\% intervals $[-0.09,-0.04]$, $[-0.14,-0.04]$ and $[-0.71,-0.15]$; Section~\mbox{S1-D}9). Nine comparisons, against pool delivery, against the fallback and, on EoH-S's archives, against EoH-S's delivery, each on the three sets, pass a Holm correction (adjusted $p\le 0.009$). Every archive is
below BestFit on FR5 and FR6 and eight of ten on NF3.

Because FR5, FR6 and NF3 reuse earlier generators with fresh seeds, we also confirmed the frozen method on NF4, 180 instances from three held-out item generators (Schwerin, trimodal and small-heavy; Section~\mbox{S1-D}). All three pre-specified primary comparisons pass after Holm correction (adjusted $p=0.003$ each): self-validation lowers waste from 8.56 to 4.89\% (below BestFit's 5.15\% in ten of ten archives), lowers EoH-S's delivery from 5.26 to 4.86\% (ten of ten below BestFit), and beats the two-member fallback (5.03\%, $-0.14$ points); it also beats static delivery (6.22\%, $p=0.001$), the archive portfolio alone (5.16\%, $p=0.023$), and RF-5ck (5.29\%, $p=0.002$). The classical switch averages 4.85\%. The difference remains unresolved (self-validation minus classical, 95\% archive-bootstrap interval $[-0.076,+0.130]$ points).

Table~\ref{tab:confirm} reports three follow-up comparisons on FR5, FR6 and NF3, specified after that confirmation and before scoring the new controls. Delivering once the archived program with the lowest source objective, a static use of the same
source instances, is below pool delivery on average but 0.22 to 1.37 points above self-validation on average and above it in every archive
of every set ($p=0.001$): the gain beyond a better single program comes from deciding on the instance. Fusing the
members' decisions at every item by a vote, a rank sum or a normalized score sum is above self-validation for each
rule on each set (adjusted $p\le 0.024$; Section~\mbox{S1-D}4); voting, the closest, gives 1.98\% on FR5.

A switch between two classical rules, BestFit and Sum-of-Squares, is 0.13 and 0.12 points above self-validation on FR5 and FR6 ($p=0.001$) and 0.19 below it on NF3 ($p=0.90$). All three tests use lower waste with self-validation as the one-sided alternative.

This comparison sets one classical rule in our portfolio against two. With Sum-of-Squares as a sixth member, in a contrast specified after the confirmations (Section~\mbox{S1-D}7), the portfolio delivers 1.84, 1.54, 11.33 and 4.81\% on FR5, FR6, NF3 and NF4. On FR5 and FR6 it is 0.165 and 0.176 points below the classical switch in every archive (Holm-adjusted $p=0.004$), so the archived programs add to a switch that already holds both rules. On NF3 and NF4 no addition is resolved ($-0.148$ and $-0.035$ points, adjusted $p\ge 0.32$; three of ten archives lower). Switching on the revealed items thus removes the collapse of pool delivery on every set, and the archived programs add beyond classical rules on the test families.

The confirmations above use the archives with which the method was fixed. We therefore ran the frozen method on the 41 archives of the other seven groups of Table~\ref{tab:sv}, none of whose programs had been evaluated on these sets, under comparisons specified before the run (Section~\mbox{S1-D}8). Pooled over the 41, it is below its first member by 1.21, 1.34, 18.78 and 4.41 points on FR5, FR6, NF3 and NF4 and below the fallback by 0.09, 0.10, 0.65 and 0.19 points (Holm-adjusted $p<0.001$ each), and it is below BestFit in 41, 41, 40 and 41 archives. Against the classical switch the groups differ: the EoH-S archives on our pool are 0.166 and 0.167 points below it on FR5 and FR6 and 0.248 and 0.115 above it on NF3 and NF4, and the two GPT-6.1 Terra groups are 0.855 and 1.270 points below it on NF3.

Switching between the
first member and BestFit on the revealed items recovers most of the loss of pool delivery. The full method lowers mean waste by a further 0.06 to 0.40 points relative to this fallback. Including the reference rule lowers mean waste relative to the archive-only portfolio by 0.03 to 0.07 points on FR5, FR6 and NF3 (0.28 on NF4). On NF3 every method remains far from $L_1$, because most bins hold only two items of the middle band (three fit only if their mean is at most $C/3$).

The development sets agree (Table~\ref{tab:alternatives}; Table~S32).

\subsection{RQ3: Where Does the Gain Come From?}\label{sec:rq5}

\begin{table}[t]
\centering
\caption{Per-family TEST waste (\%) of pool delivery and of the two forms of self-validation on the ten DeepSeek
archives of the pool-based search, and how often the checkpoint switch ends on the per-instance best portfolio member
(with its mean regret in points); bold: lowest waste in each column. Each family is compared with the classical rules in Table~S40.}\label{tab:family}
\footnotesize
\setlength{\tabcolsep}{3pt}
\begin{tabular}{@{}lcccccc@{}}
\toprule
 & Unif. & Norm. & Logn. & Expon. & Triang. & Mean\\
\midrule
Pool delivery & 3.56 & 4.07 & \textbf{0.99} & 0.58 & 2.37 & 2.31\\
Self-validation & \textbf{2.43} & \textbf{2.98} & 1.16 & 0.41 & 2.28 & 1.85\\
Continuous form & \textbf{2.43} & \textbf{2.98} & 1.07 & \textbf{0.39} & \textbf{2.18} & \textbf{1.81}\\
\midrule
Switch on best (\%) & 76 & 72 & 45 & 50 & 48 & --\\
Switch regret (pts.) & 0.04 & 0.05 & 0.16 & 0.06 & 0.21 & --\\
\bottomrule
\end{tabular}
\end{table}

The gain comes from the two families on which the Weibull-trained programs fail: self-validation removes most of pool
delivery's loss on Uniform and Normal items (Table~\ref{tab:family}). Per instance, the gain is broad there: self-validation wastes less than pool delivery on
90--94\% of the Uniform and Normal instance--archive pairs, and over all pairs the reductions in waste are 5.6 times the
increases (Fig.~S5). The program
switches at the first checkpoint in 91\% of the instances; 17\% end on the first member and 30\% on the reference rule.
On one Normal TEST instance, the program switches to the fourth member at item 100 and keeps it for the rest of the run (Fig.~S2).
The switch record is consistent with the trade-off of
Proposition~\ref{prop:switch}: the switch ends on the per-instance best member in 72--76\% of
Uniform and Normal instances, where pool delivery fails by whole points, and in 45--48\% of Lognormal and Triangular
ones, where the members are close and the mean regret is
0.16--0.21 points against 0.04--0.06 elsewhere. Lognormal items are the one family on which pool delivery, a
specialist of a similar shape, stays ahead (0.99 against 1.16\%); the continuous form, which re-selects every 100
items, narrows this to 1.07\%.

The gain also needs the search. A portfolio that the same rule builds from the LLM-written generation~0 alone delivers 2.21, 1.95, 11.96 and 5.10\% on FR5, FR6, NF3 and NF4, above the classical switch on every set. The method on the full archive is 0.330, 0.354 and 0.211 points lower on FR5, FR6 and NF4 (Holm-adjusted $p\le 0.041$) and 0.287 lower on NF3, where the difference is not resolved (adjusted $p=0.083$; Section~\mbox{S3-F}). With the programs of generations 0 to 10 the portfolio remains 0.170 and 0.197 points above the method on FR5 and FR6 and is not resolved from it on NF3 and NF4.

\begin{table}[t]
\centering
\caption{Ablations of self-validation on the ten DeepSeek archives (mean TEST waste \%; Diff.: difference from the
default; $p$: paired one-sided, that the ablation is worse). The sensitivity to $K$ and to the checkpoints is in
Table~S42.}\label{tab:variants}
\footnotesize
\setlength{\tabcolsep}{3pt}
\begin{tabular}{@{}lccc@{}}
\toprule
Variant & Waste & Diff. & $p$\\
\midrule
Default ($K{=}4$, reference rule, five checkpoints) & 1.852 & -- & --\\
\midrule
Random archived members instead of greedy & 1.888 & +0.036 & 0.001\\
Nominal pool only as sources & 1.878 & +0.025 & 0.088\\
Guard 0.20 instead of 0.10 & 1.867 & +0.015 & 0.088\\
No guard on the generated sources & 1.852 & $-$0.001 & 0.520\\
Without the reference member & 1.894 & +0.041 & 0.023\\
Checkpoints 100, 400; no reference member & 2.015 & +0.162 & 0.001\\
\bottomrule
\end{tabular}
\end{table}

Table~\ref{tab:variants} and the sensitivity analysis (Table~S42 and Fig.~S6) vary one design choice at a time on the ten DeepSeek archives, apart from the earlier configuration, which differs in two. The checkpoint schedule is the largest factor; the other components change the mean by less than the 0.05-point margin. Three random archived programs in place of the greedy choice give 1.89\% ($p=0.001$
that this is worse). Without the reference member the portfolio gives 1.89\% ($p=0.023$). With two checkpoints at 100
and 400 items and no reference member, the configuration we used before the schedule was chosen on the source
instances, it gives 2.01\%. The
portfolio is robust to the source instances: choosing on the nominal pool alone, with a stricter guard of 0.20 or
with no guard (Section~\mbox{S5-M}) changes the mean by at most 0.03 points. More members lower waste further (eight give 1.84\%). The result is sensitive
to stopping early, the trade-off of Proposition~\ref{prop:switch}: waste falls as the last checkpoint moves later, from 2.09\% with a single
checkpoint at 100 items and 2.01\% with two checkpoints to 1.85\% with the default, and a sixth checkpoint at 3{,}200
items changes it by 0.01 points (1.84\%). Every sensitivity variant stays below BestFit in all ten archives.

At run time, self-validation needs 1.45 CPU seconds per 10{,}000-item instance (median of per-archive medians), against 2.10 for
pool delivery and 0.15 for BestFit (Table~S30 and Section~\mbox{S5-M}). At the final checkpoint, replay takes 731\,ms of CPU time at the 95th percentile (Table~S43). The four searches use similar generator
budgets (Table~S5); self-validation adds no LLM call, and its
portfolio step evaluates on average 59.4 archived programs on the 64 source instances, 3{,}802 evaluations per
archive.

\subsection{RQ4: Does It Transfer to Another Online Problem?}\label{sec:rq6}

\begin{table}[t]
\centering
\caption{Online knapsack under item-class shift (gap to the fractional optimum, \%, mean over five seeds per arm,
DeepSeek-flash, 500+20 samples; EoH: five training instances; collapses, above 12\%, in parentheses). Self-val.:
the archive portfolio with the problem's reference rule, the Adaptive rule, as its fixed last member; Archive: the
archive portfolio alone; Fallback: the delivered
program and the Adaptive rule under the same switch; Arch. ref.: per-instance best archived member (without the Adaptive rule), never used to choose. Adaptive: a sample-based density
threshold; Greedy: accept what fits; bold: lowest delivered gap in each row.}\label{tab:okp}
\footnotesize
\setlength{\tabcolsep}{2pt}
\begin{tabular}{@{}lccccccc@{}}
\toprule
Arm & Delivered & Oracle & Gap & Self-val. & Archive & Fallback & Arch. ref.\\
\midrule
EoH & 12.48 (2) & 3.03 & 9.45 & 3.32 & 3.57 & \textbf{3.12} & 2.17\\
Pool-based & 7.74 (1) & 4.05 & 3.70 & 3.10 & 4.31 & \textbf{3.08} & 3.31\\
\midrule
Adaptive rule & 5.84 & -- & -- & -- & -- & -- & --\\
Greedy rule & 22.64 & -- & -- & -- & -- & -- & --\\
\bottomrule
\end{tabular}
\end{table}

Self-validation transfers to the online knapsack of Section~\ref{sec:instantiate} (Table~\ref{tab:okp}; per archive in Fig.~S7): over the ten archives it lowers the delivered gap from 10.11 to 3.21\% ($p=0.001$),
improving every one of them, and each ends below the problem's reference rule, a sample-based density threshold
(5.84\%). A pilot tested two early switches on one seventh of TEST. The source instances and schedule were then fixed before the searches. The Adaptive rule was added afterwards
(Section~\mbox{S6-B}).

The lottery recurs on the knapsack. EoH's archives reach 3.03\% but deliver 12.48\%, collapsing in two of five
seeds, and the pool-based search lowers this to 7.74\%. The reference member weighs more here than on bin packing:
the archive portfolio alone gives 3.94\%, and the portfolio reduced to the delivered program and the Adaptive rule
gives 3.10\%. The one-sided tests give $p=0.79$ for a lower gap with the full portfolio and $p=0.21$ for a lower gap with two members. Online switching between the evolved delivery and the Adaptive rule thus captures most of the gain over the Adaptive rule alone (5.84 to 3.10\%); on the bin-packing grids no single classical rule adapts as well, and the full method has lower mean waste than the fallback on every set (Table~\ref{tab:alternatives}).

\section{Discussion}\label{sec:discussion}

\subsection{Implications for Method Design and Evaluation}
Delivery is an inexpensive lever: pool selection removes most of the lottery (and swapping training pools changed mean waste in the two-method comparison, Section~\mbox{S4-C}), while online self-validation turns specialized archived programs into the low-level heuristics of a selection hyper-heuristic~\cite{hhsurvey,ross2002}; set-based searches~\cite{eohs,muevo} write complementary members directly. The results separate two layers of benefit: online prefix replay with a single reference rule removes collapse and captures most of the recovery over static delivery (including on knapsack, where two members already match the full portfolio), whereas greedy archive diversification extracts further specialist gains when strong rules are present, lowering waste below both the archive oracle (31 of 36) and the classical switch on test-family shifts (FR5/FR6) and beating the two-member fallback across all confirmation sets and external archive cohorts. Classical rules complement the archive: a second one lowered our portfolio's waste on every confirmation set. Because a single held-out score conflates reach and delivery, we recommend reporting the archive oracle and delivery gap alongside it over multiple seeds at a matched budget.

\subsection{Applicability to Other Online Problems}\label{sec:apply}
The wrapper assumes stateless members that can resume from the shared live state and replay a prefix from requests alone. Packing, knapsack and assignment permit such replay. Informative prefixes must also separate members early enough to guide later decisions. For bin packing, Proposition~\ref{prop:switch} additionally requires rate stability across handovers and replay interfaces, even with stationary arrivals.

\subsection{Limitations}\label{sec:limitations}
Four limitations affect these comparisons (Section~S7). First, replay needs informative prefixes. Under drift (ND), group means stay below BestFit and gains over the first member vary. On the online job shop (release thresholds of 5 and 10 jobs) self-validation improves EoH in 5/5 seeds. Pooled over 15 archives, it beats the fallback ($p=0.001$); the comparison with the originally delivered programs is unresolved in makespan ratio (1.684 against 1.687, $p=0.15$). Second, the full portfolio has no resolved advantage over the two-member switch on knapsack (3.21 against 3.10\%) or over the classical switch on NF3 and NF4, and Sum-of-Squares as a second reference rule lowered its mean on all eight bin-packing sets of Section~\mbox{S1-D}7. Third, the method was fixed with the ten main archives in view; the 720 confirmation instances (FR5, FR6, NF3, NF4) were new, and the test on the 41 other archives was specified after the confirmations of the main group. Knapsack has no comparable held-out-generator confirmation. Fourth, RAISE has no public code, so RAISE comparisons hold within our re-implementation.

\section{Conclusion}\label{sec:conclusion}
Runtime self-validation packages a search archive and a reference rule into an online heuristic. Fixed checkpoints limit the number of extra placements in bin packing. With no extra LLM call, it lowered mean TEST waste in every archive group, brought all 61 archives below BestFit and 31 of 36 below their own best single program, passed pre-specified confirmations on 540 new-seed instances and 180 instances from held-out generators, kept its gains there on 41 archives outside the main group, transferred to an online knapsack, and composed with set-based search. Its archived programs improved on a switch between two classical rules on new instances of the test families, and it was level with that switch on held-out generators. Separating reach and delivery explains why: on online bin packing, searches already retain programs matching or beating BestFit on average over unseen families, and delivery accounts for most of the observed difference between searches. Next steps include drift-aware validation, replay-free comparison for non-replayable states, and searches that directly target complementary portfolio members.

\section*{Reproducibility}
The code, generators, specifications, results and the ten main-group portfolios will be made public with the published article, together with the full search runs.

\section*{Acknowledgment}
The authors used Claude Opus~5.5 to assist development of the experiment and analysis scripts and \mbox{GPT-6.2}~Astra to assist manuscript checking and language polishing. The authors take responsibility for the manuscript.

\IEEEtriggeratref{43}
\bibliographystyle{IEEEtran}
\bibliography{refs}

\end{document}


\sloppy
\title{Supplementary Material for ``Self-Validating Heuristics: Reliable Delivery under Distribution Shift in
Language-Model-Driven Online Heuristic Design''}
\author{Tianyu Wang, Xi Vincent Wang, Lihui Wang, and Mian Li}
\maketitle

This supplement gives the experimental details, the per-seed results and the additional analyses behind the main
paper; each section opens with the part of the main paper it supports. Sections, tables, figures and algorithms numbered with the prefix S belong to this supplement;
those without it, and the propositions, refer to the main paper.

\section{Experimental Details}\label{xsec:design}

This section details the experimental design of Section~V.
Table~\ref{tab:names} collects the names used for arms, archive groups and quantities in the main text and here.

\begin{table}[ht]
\centering
\caption{Names used in the main text and the supplement.}\label{tab:names}
\footnotesize
\begin{tabular}{@{}>{\raggedright\arraybackslash}p{4.3cm}>{\raggedright\arraybackslash}p{11.4cm}@{}}
\toprule
Name & Meaning\\
\midrule
Pool-based search; ``witness'' & Our search that scores children on a witness set of the 24-instance pool
(Section~\ref{xsec:evaluators}). Per-archive tables and figures label its archives ``witness''.\\
Main group; ``the ten DeepSeek archives'' & The ten archives of the pool-based search written with DeepSeek, seeds 0 to
9. The head-to-head (Table~III) uses seeds 0 to 4 of them, so its five-seed means differ slightly from the
ten-seed means of Table~V. The alternatives, the confirmation and the ablations
(Tables~VI, VII and IX) are computed on this group.\\
Own; Delivered; Published & The program a search delivers by its own rule, (3) for EoH; the witness-set search returns its final-population winner on the last witness set (Algorithm~\ref{xalg:witness}).\\
Pool; pool delivery; first member & The archived program with the best score on the selection pool,
(6); the first member $h_1$ of the portfolio where the archive is scored on the pool (otherwise $h_1$ is
the search's own delivery, as for EoH-S's sets and on the knapsack).\\
Fallback & The first member and the reference rule under prefix replay, without the CPU safeguard.\\
Archive (portfolio) & The $K$ archived members under the switch, without the reference rule.\\
Oracle; archive oracle & The best single archived program on TEST, chosen in hindsight, (4); reach.\\
Ref. & The per-instance best member of the delivered portfolio on TEST (Tables~V, \ref{tab:svseeds},
\ref{tab:esseeds}). In Table~X, Arch. ref. is the per-instance best archived member, without the Adaptive rule, so
self-validation can be below it.\\
Continuous form & Algorithm~\ref{xalg:cont}; with the leader as its re-choice it is follow-the-leader on shadow copies,
a randomized re-choice is Hedge. Both rules receive full information.\\
Pool symbol & The main text writes $\mathcal{Q}$ for the selection pool and $\mathcal{P}$ for the portfolio;
Section~\ref{xsec:evaluators} and Algorithm~\ref{xalg:witness} write $P$ for the pool.\\
\bottomrule
\end{tabular}
\end{table}

\subsection{Tasks and Instance Sets}\label{sec:tasks}

Table~\ref{xtab:tasks} lists the tasks.

\begin{table}[ht]
\centering
\caption{Tasks, training sets, selection pools and held-out tests.}\label{xtab:tasks}
\footnotesize
\begin{tabular}{@{}>{\raggedright\arraybackslash}p{3.2cm}>{\raggedright\arraybackslash}p{3.3cm}>{\raggedright\arraybackslash}p{4.0cm}>{\raggedright\arraybackslash}p{4.6cm}@{}}
\toprule
Task & Published training set & Selection pool & TEST\\
\midrule
Unseen-family bin packing & 5 Weibull(45,3), $n{=}5$k, $C{=}200$ & 24 Weibull(45,3), $n\{1,2,5\}$k $\times$ $C\{100,\dots,400\}$ & 5 families $\times$ $n\{1,5,10\}$k $\times$ $C\{100,\dots,400\}$ $\times$ 5 = 300\\
Online job shop & 5 uniform, $M{=}10$, $J{=}20$ & 18 uniform, $M\{10,15,20\}\times J\{20,35,50\}$ & 5 families $\times$ $M\{10,20\}\times J\{20,50\}$ $\times$ 5 = 100\\
Online knapsack & 5 uncorrelated, $n{=}500$, $\kappa{=}0.1$ & 24 uncorrelated, $n\{200,500,1000\}\times\kappa\{0.05,0.1,0.2,0.4\}\times 2$ & 5 classes $\times$ $n$ $\times$ $\kappa$ $\times$ 5 = 300\\
\bottomrule
\end{tabular}
\end{table}

\subsubsection{Unseen-family bin packing}
The main task follows RAISE's protocol~\cite{raise}. TEST has five item families (Uniform, Normal, Lognormal,
Exponential, Triangular). The score is the cell-weighted mean waste $(\text{bins used}-L_1)/L_1$, with $L_1$ the lower
bound $\lceil\sum_i s_i/C\rceil$, in percent. The pool keeps the training family and varies only $n$ and $C$, which
models a deployment whose sizes and capacities are known but whose item distribution is not. The later sets come in
three designs, each drawn three times with different seeds: fresh draws of the TEST grid (FR1, FR3, FR5; 300
instances each), a new grid of 5 families $\times$ $n\in\{2\mathrm{k},20\mathrm{k}\}$ $\times$
$C\in\{50,150,500,1000\}$ $\times$ 3 (FR2, FR4, FR6; 120 each), and two new item families (NF, NF2, NF3; 120 each).
ND (drift, 60 instances) was drawn with NF; NF and ND are defined in Section~\ref{sec:newfam}. Which of these sets
were first evaluated after which step of the design is stated in Section~\ref{sec:history}; FR5, FR6, NF3 and the held-out generator set NF4 (180 instances; Section~\ref{sec:nf4}) are the
confirmation sets.
Table~\ref{tab:generators} defines the item-size generators. A generated source instance draws its capacity uniformly
from $\{100,200,300,400\}$, its length from $\{1{,}000, 2{,}000, 5{,}000\}$ and the parameters of its family from the
ranges of the table. The guard compares 20{,}000 rounded and clipped draws of a drawn distribution with 20{,}000 draws
of each TEST family at the same capacity by the two-sample Kolmogorov--Smirnov statistic; the distribution is kept if
every statistic is at least 0.10 and redrawn otherwise, until eight are kept per family.

\begin{table}[ht]
\centering
\caption{Item-size generators of online bin packing. Every size is rounded to an integer and clipped to $[1,C]$.
$U(a,b)$: uniform; $W(k)$: Weibull with shape $k$ and unit scale.}\label{tab:generators}
\footnotesize
\begin{tabular}{@{}>{\raggedright\arraybackslash}p{3.4cm}>{\raggedright\arraybackslash}p{12.3cm}@{}}
\toprule
Family & Item size\\
\midrule
Training and pool & $45\,W(3)$\\
\midrule
Uniform (TEST) & $U(1,C)$\\
Normal & Normal with mean $0.5C$ and standard deviation $0.2C$\\
Lognormal & $\exp(z)$, $z$ normal with mean $\ln(0.25C)$ and standard deviation 0.6\\
Exponential & $1+{}$exponential with mean $0.3C$\\
Triangular & Triangular on $[1,C]$ with mode $0.35C$\\
\midrule
Pareto (NF, NF2, NF3) & Pareto with minimum $0.05C$ and shape 1.5\\
Middle band (NF, NF2, NF3) & $U(0.30C, 0.45C)$\\
Schwerin (NF4) & $U(0.15C, 0.20C)$ (classical narrow-small class)\\
Trimodal (NF4) & Equal mixture of three normals centered at $0.18C$, $0.48C$ and $0.78C$ with standard deviation $0.04C$\\
Small-heavy (NF4) & With probability 0.85, $U(0.05C, 0.25C)$; otherwise $U(0.65C, 0.85C)$\\
Drift (ND) & The $i$th of $n$ items is normal with mean $0.15C+0.45C\,(i-1)/(n-1)$ and standard deviation $0.08C$\\
\midrule
Weibull (source) & $\sigma W(k)$, $k\sim U(1.5,6)$, $\sigma\sim U(0.1,0.6)\,C$\\
Bimodal (source) & With probability $w\sim U(0.2,0.8)$ the first of two Weibull components as above, whose scales differ by
at least $0.15C$\\
Beta (source) & $C$ times a Beta$(a,b)$ variable, $a,b\sim U(0.5,6)$\\
Gamma (source) & Gamma with shape $k\sim U(2,8)$ and mean $\mu\sim U(0.1,0.5)\,C$\\
Few sizes (source) & Two to five sizes drawn from $U(0.1,0.7)\,C$, with probabilities from a flat Dirichlet distribution\\
\bottomrule
\end{tabular}
\end{table}

\subsubsection{Online job shop}
The job shop follows RAISE's description. There are $J$ jobs and $M$ machines; each job has one operation per machine,
in a uniformly random machine order, with integer durations in $[1,99]$ from one of RAISE's five families (the
bin-packing generators with $C=99$). Release times have gaps that are zero with probability 0.35 and otherwise
exponential, rescaled so that the last release falls at $0.45H$, with $H$ twice the lower bound below; due dates follow
RAISE's description. At time $t$ the candidates are the next operations of released jobs whose previous operation has
finished and whose machine is idle. The program scores them through RAISE's interface (machine, duration, release time,
due date, remaining work, remaining operations), and the highest-scoring operation starts at $t$ (non-delay
dispatching). The score is the makespan divided by the lower bound $\mathrm{LB}=\max(\max_j\sum_m p_{jm}, \lceil\sum_{j,m} p_{jm}/M\rceil)$. Since RAISE's
code is not public, its absolute levels cannot be reproduced under our reading of its generator: at $M=J=20$, no
release-respecting schedule can score below the release-time floor $\max_j(r_j+\sum_m p_{jm})/\mathrm{LB}$, whose
minimum over 40 fresh instances is 1.63, while every method RAISE reports there scores at most 1.33. We therefore
compare only within our implementation. On TEST, RAISE's published heuristic scores 1.6919, MWKR (most work remaining)
1.695, the shortest current operation first 1.786 and least remaining work 1.977.

\subsubsection{Online knapsack}
In the online knapsack, $n$ items arrive in random order with integer weights and values, and the capacity
$C=\lceil\kappa\sum_i w_i\rceil$ and $n$ are known. The program sees the item, the remaining capacity, $C$, every earlier
item and $n$; the item is packed if and only if its score is positive and it fits. The score is one minus the packed
value divided by the fractional optimum. With $R=1000$, the item classes~\cite{pisinger2005} are Uncorrelated
($w,v\sim U[1,R]$; training), Weakly correlated ($v\in w\pm R/10$), Strongly correlated ($v=w+R/10$), Inverse strongly
correlated ($w=v+R/10$), Almost strongly correlated ($v\in w+R/10\pm R/500$) and Similar weights
($w\in[100R,100R+100]$, $v\sim U[1,R]$). Two baseline rules, which we wrote for this benchmark, serve for comparison; the stronger, Adaptive, is the knapsack's reference rule. Greedy accepts what fits. Adaptive accepts every item that fits among the first ten; after $k\ge 10$ items it sorts the items seen by descending value density, multiplies their weights by $(n-k)/k$, takes as threshold the density of the first item at which the cumulative scaled weight reaches the remaining capacity (the lowest observed density if the total falls short), and accepts an item whose density is at least that threshold.

\subsection{Searches, Baselines and Generators}\label{sec:searches}

All searches except EoH-S use EoH's loop; every search has population size 10. On bin packing they run 1{,}000 evolution samples plus 20 initial
ones, and on the job shop and the knapsack 500 plus 20. The delivered program of a search is the member with the best
objective in its final population, measured once on TEST. The generators are DeepSeek's
\texttt{deepseek-flash} through its API with reasoning disabled (head-to-head, controls, pool swap, job shop and
knapsack; runs from 30 September to 16 October 2026), Anthropic's \texttt{claude-sonnet-5} (replication; 5 October
2026) and OpenAI's \texttt{gpt-6.1-terra} through its API with reasoning disabled (replication; 30--31 October 2026). Every call
used the provider's default sampling (temperature 1.0), with at most 8{,}192 output tokens on the DeepSeek and OpenAI
APIs, and the responses are kept with the search runs (about seven of one interrupted Sonnet~5 generation were lost).

Table~\ref{tab:params} lists the parameter settings of the main experiments.

\begin{table}[ht]
\centering
\caption{Parameter settings.}\label{tab:params}
\footnotesize
\setlength{\tabcolsep}{3pt}
\begin{tabular}{@{}>{\raggedright\arraybackslash}p{0.33\columnwidth}>{\raggedright\arraybackslash}p{0.62\columnwidth}@{}}
\toprule
Setting & Value\\
\midrule
Generator & DeepSeek-flash, reasoning disabled; Claude Sonnet~5 and GPT-6.1 Terra, reasoning disabled (replications)\\
Search loop & EoH's prompts and operators (EoH-S: its own), population size 10\\
Samples per run & 1{,}000 plus 20 initial (bin packing); 500 plus 20 initial (job shop, knapsack)\\
Seeds per arm & 5 (head-to-head, knapsack, job shop, GPT-6.1 Terra, full-pool control); 10 (other selection controls, pool swap); 3 (Sonnet~5)\\
CPU limit per instance & 60\,s during the search (EoH-S: 480\,s per evaluation on its 128 instances); 120\,s on TEST and the later sets (60\,s on the knapsack)\\
Portfolio & $K=4$ archived members, including the pool delivery, and the reference rule (BestFit)\\
Checkpoints $\mathcal{C}$ & after 100, 200, 400, 800 and 1{,}600 items, chosen on the source instances\\
Runtime budget $B$ & 30\,s of CPU time, at most three triggers\\
Source instances $\mathcal{S}$ & 24 pool instances and $5\times 8$ generated ones at KS distance $\ge 0.10$ from TEST\\
\bottomrule
\end{tabular}
\end{table}

Table~\ref{tab:cost} gives the generator tokens and the instance evaluations per program of each search in the matched
head-to-head.

\begin{table}[ht]
\centering
\caption{Cost per run of the matched head-to-head (DeepSeek-flash, 1,000+20 samples): provider tokens (millions) and
instance evaluations per program.}\label{tab:cost}
\footnotesize
\setlength{\tabcolsep}{4pt}
\begin{tabular}{@{}lccc@{}}
\toprule
Search & Input & Output & Evals/prog.\\
\midrule
EoH & 0.79 & 0.41 & 5.0\\
RAISE (re-impl.) & 0.83 & 0.45 & 14.5\\
Pool-based (witness set) & 0.75 & 0.38 & 6.2\\
EoH-S & 0.96 & 0.64 & 128.0\\
\bottomrule
\end{tabular}
\end{table}

\subsubsection{RAISE}\label{sec:raise}
RAISE has no public code, and we re-implemented it with the settings its paper fixes: $\tau=5$ generations between inner
searches, an inner population of 8 over 4 generations, 18 genes, Gaussian mutation $N(0,0.12^2)$ with probability 0.35,
uniform crossover with probability 0.5, truncation to the top half, mean aggregation and $\varepsilon=0.002$. The
choices its paper leaves open were fixed before any run:
\begin{itemize}
\item a distribution is a probability vector over item sizes $1,\dots,C$ at the nominal $C=200$, the distance is the mean
absolute difference between vectors, and a nominal instance's vector is its size histogram;
\item $p_{\rm adv}=\mathrm{clip}(\bar p+\sum_i w_i\phi_i,0,1)$, renormalized, with $\bar p$ the mean nominal vector,
$w_i=g_i-0.5$ and nine bases $\phi_i$ (uniform, small and large Beta, center triangular, bimodal, Gaussian, periodic,
Poisson-like, peak), each evaluated at $q=\mathrm{size}/C$; $p_{\rm adv}$ is projected radially toward the nearest
nominal vector onto the $\varepsilon$-boundary;
\item an instance has $\mathrm{round}(5000\,(0.9+0.2g_{18}))$ items; each candidate is one sampled instance, evaluated
once; the appended instance is the worst for the current program among all 32 instances evaluated in the inner search,
the stronger of the two readings.
\end{itemize}
Against three programs, the appended instance raises the excess over the nominal mean as intended (BestFit 1.555 to
3.410; an EoH-delivered program 0.239 to 1.004; a witness-delivered program 0.299 to 2.008), at distance
0.0014--0.0022. The TEST families lie 0.0030 (Lognormal) to 0.0076 (Normal) from the nearest nominal instance, all
outside the $\varepsilon$-ball, as in RAISE's own setting. Our re-implementation delivers 4.87\% on TEST. RAISE reports
1.67\% on its $n=5{,}000$, $C=200$ cells, which we do not reproduce on those cells either, so every comparison is with
RAISE \emph{as re-implemented}.

\subsubsection{EoH-S}\label{sec:eohs}
EoH-S is run from its public implementation in the LLM4AD platform~\cite{llm4ad} with its settings (population 10,
complementary survival and its prompts) and the same generator calls as the other arms. It evaluates all 128 of its
training instances (Weibull shapes $\{1,3,5\}$ $\times$ scales 5--80, $C=100$), as its paper does, and delivers the set
member with the best training mean, as RAISE evaluated it. When fewer than two members of its population are valid,
its pair operator cannot apply, and we then apply mutation alone in that round; this happened in 2 of 20 runs (one
seed-0 run that stalled in this state before the rule existed was discarded and the seed rerun). EoH-S's
training shapes include shape~1, the exponential distribution, which is one of the TEST families; this is its
published design.

\subsection{Statistical Protocol and Pre-Specified Hypotheses}\label{sec:prereg}

The head-to-head uses five seeds per arm, its Sonnet~5 replication three and its GPT-6.1 Terra replication five, the
selection controls ten (five for the full
pool), the pool swap ten per cell, and the job shop and the knapsack five per arm. Tests are exact one-sided permutation
tests over seeds (252 relabelings for 5+5), using paired sign flips for two deliveries from the same archive (assuming sign exchangeability under the null), and
stratified by generator family where there are two. Intervals are 95\% percentile bootstrap intervals of mean
differences (10{,}000 resamples, paired where the comparison is paired). A superiority statement requires a difference
beyond the stated margin with $p<0.05$ (0.05 points on bin packing; on the job-shop makespan ratio, 0.010 for the search comparisons and 0.005 for prefix replay), and
non-inferiority is claimed only where the upper bound of the interval is below the margin. A supported comparison thus
combines a test against no difference with an observed mean difference beyond the margin; it is not a test that the
difference in the population exceeds the margin. With ten archives the smallest attainable value of the exact paired
test is $1/1024$, printed as 0.001. The archive is the unit of replication, and the instance sets are fixed, so the
tests are conditional on them. The confirmation sets reuse the development archive cohorts; new streams test the frozen design on those cohorts and, in Section~\ref{sec:cohortconfirm}, on the 41 archives of the other groups, which took no part in fixing it.

Before each experiment was run, we wrote down its hypotheses, their tests and margins, and how each outcome would be
read. Table~\ref{tab:prereg} lists the hypotheses of the experiments reported here with their outcomes. Where seeds were
added to an experiment, each addition was specified before it was run, and every intermediate result is reported
(Table~\ref{tab:looks}). Revisions of a specification after its experiment had started did not alter a test or its
outcome. Table~\ref{tab:intervals} collects the intervals of the main
comparisons.

\begingroup
\footnotesize
\setlength{\LTpre}{6pt}
\begin{longtable}{@{}>{\raggedright\arraybackslash}p{0.27\textwidth}>{\raggedright\arraybackslash}p{0.36\textwidth}>{\raggedright\arraybackslash}p{0.31\textwidth}@{}}
\caption{Pre-specified hypotheses of the reported experiments and their outcomes, grouped by experiment. $^\ast$: the hypothesis was written for the configuration of step~1 (Section~\ref{sec:history}); the outcome is
given for the method as presented and is descriptive, since that method was fixed with these sets in
view.}\label{tab:prereg}\\
\toprule
Experiment & Hypothesis & Outcome\\
\midrule
\endfirsthead
\multicolumn{3}{@{}l}{\emph{Table~\ref{tab:prereg}, continued}}\\
\toprule
Experiment & Hypothesis & Outcome\\
\midrule
\endhead
\bottomrule
\endlastfoot
Matched head-to-head & The pool-based search is below EoH by at least 0.10; is no worse than RAISE by more than 0.05; is no worse than EoH-S by more than 0.05 & Supported ($p=0.004$);
supported, and lower by 2.54 points ($p=0.004$); not supported\\
Pool swap & EoH-S's instances help the witness set; on them it is within 0.05 of EoH-S; EoH-S needs its instances &
Supported ($p=0.036$); point estimate met, interval inconclusive; point estimate met, not significant\\
Sonnet~5 replication & The lottery and the decomposition replicate & Supported; the witness set's repair is partial
(1 collapse in 3)\\
GPT-6.1 Terra replication & The lottery and the decomposition replicate; self-validation replicates$^\ast$ & Decomposition
supported (98\% delivery gap); the delivered difference misses significance ($p=0.07$); self-validation supported
(below the first member, $p=0.001$; 10 of 10 below BestFit)\\
Online job shop & The lottery recurs and is mostly delivery; the pool repairs it & Supported; a fixed five does as well
as the witness set\\
Selection controls & Pool-based search beats EoH; the choice of pool instances matters; the witness set matches the full
pool & Supported; no resolved difference; inconclusive\\
Selection controls, TSP with GLS & On fresh seeds, racing on pool instances is below EoH by at least 0.05 gap points
& Not supported (0.547 against 0.483, $p=0.65$; Section~\ref{sec:controls})\\
Runtime self-validation$^\ast$ & Beats pool delivery and stays below BestFit; replicates with Sonnet~5 and GPT-6.1 Terra; beats a BestFit
fallback; composes with EoH-S; the runtime budget costs nothing & Holds in each case\\
Later instances$^\ast$ & The gains hold on FR1 and FR2 & Holds on both sets\\
New item families$^\ast$ & The gains hold on NF & Holds against the delivered programs and against the fallback\\
Alternatives with the same information$^\ast$ & Classical switch portfolios and a prefix-feature selector do no
better & Holds for the selector on every set and for the classical portfolios on TEST and both fresh sets; on NF
the classical pair is lower (11.45 against 11.73\%)\\
Held-out reach & The decomposition holds out of sample & Supported (shares 0.88--0.996)\\
Job shop by prefix replay & Self-validation improves the delivered programs & Not supported overall; supported for EoH's
archives\\
Online knapsack & The lottery recurs; self-validation improves delivery; it beats an adaptive-rule fallback &
Supported; supported (archive portfolio, $p=0.002$; with the reference rule, $p=0.001$); not supported\\
A classical rule as a portfolio member (knapsack) & It improves on the archive portfolio by at least 0.10 and is no worse than the two-member portfolio by more than 0.05 & On
the fresh knapsack draw it improves on the archive portfolio ($p=0.001$) but is 0.17 points above the two-member portfolio, so the gate fails\\
Standard online learning$^\ast$ & Bandit rules over the same portfolio do worse than self-validation; a full-information
rule is not better by more than 0.05 & Holds for UCB1 and EXP3. Not met for the full-information rule: it is better by 0.03 to 0.06, more than 0.05 on FR2\\
Two further pool-based archives$^\ast$ & The ten-archive results hold over twelve archives (sensitivity) & Holds on TEST,
both fresh sets and NF; level with pool delivery under drift\\
Checkpoint schedule (step~2) & The schedule chosen on the source instances is better than \{100, 400\} on FR3 and no
worse on FR4 and NF2 & Supported ($-0.14$, $-0.13$ and $-0.13$ points)\\
Reference member (step~3) & The rule D1--D3 and the gated comparisons E1--E4 on FR5, FR6 and NF3
(Section~\ref{sec:history}) & Supported; all nine gated comparisons pass after a Holm correction\\
Static delivery from the source instances & Self-validation is below the single archived program with the lowest
source objective on FR5, FR6 and NF3 & Supported on all three ($-0.23$, $-0.22$ and $-1.37$ points; adjusted $p=0.003$)\\
Fusing the members' decisions & Self-validation is below the vote, the rank sum and the normalized score sum of the
same portfolio on FR5, FR6 and NF3 & Supported for the three rules on the three sets (adjusted $p\le 0.024$); 13 instances that failed for fused programs
on FR6 complete when evaluated again, and the result holds with them\\
Source instances drawn without the guard & A difference within 0.03 points of the method on TEST reads as no
measurable effect of the guard; FR5, FR6 and NF3 are reported & No measurable effect ($-0.001$ points on TEST; $-0.001$,
$-0.008$ and $+0.053$ on FR5, FR6 and NF3, none worse with $p<0.05$)\\
A switch between two classical rules on the confirmation sets & The archived members add to it on a set where
self-validation is lower by more than 0.05 points with $p<0.05$; reported otherwise & They add on FR5 and FR6 ($-0.13$ and $-0.12$ points, $p=0.001$); on NF3 the classical pair is lower (11.48 against 11.67\%)\\
Archived programs beyond two classical rules (FR5, FR6, NF3, NF4) & With Sum-of-Squares as a sixth member, the
portfolio is below the classical switch by more than 0.05 points with adjusted $p<0.05$ (Holm over the four sets) on a
set where the archived programs add; reported otherwise & They add on FR5 and FR6 ($-0.165$ and $-0.176$ points,
adjusted $p=0.004$, every archive); not resolved on NF3 and NF4 ($-0.148$ and $-0.035$, adjusted $p\ge 0.32$, three
of ten archives lower)\\
The frozen method on the 41 archives outside the main group (FR5, FR6, NF3, NF4) & Pooled over the 41 archives, the
method is below its first member (primary) and below the fallback (secondary) by more than 0.05 points with adjusted
$p<0.05$, Holm over the four sets & Both supported on the four sets ($-1.21$, $-1.34$, $-18.78$ and $-4.41$ points
against the first member; $-0.09$, $-0.10$, $-0.65$ and $-0.19$ against the fallback; adjusted $p<0.001$ each); 41, 41,
40 and 41 archives below BestFit\\
A portfolio from generation 0 of the search (FR5, FR6, NF3, NF4) & The method on the full archive is below the
portfolio that the same rule builds from generation 0 by more than 0.05 points with adjusted $p<0.05$ (Holm over the
four sets) on a set where the search adds; reported otherwise & The search adds on FR5, FR6 and NF4 ($-0.330$,
$-0.354$ and $-0.211$ points, adjusted $p\le 0.041$); not resolved on NF3 ($-0.287$, adjusted $p=0.083$)\\
Replay interface against a member's own run & If the counts are equal in every case, the replayed count is the member's own; otherwise the differences are reported & Equal in 96.3\% of 57{,}400 cases; three of 41 members differ, by at most 13 bins; 0.8\% of the decisions change\\
Delivery shares & Intervals over resampled seeds; reach after subsampling & Shares 0.89--1.03 where the delivered
difference is large; 0.93--1.00 at matched size\\
Pool coverage & The whole pool delivers better than its $C=200$ or $n=5{,}000$ part & Supported ($p\le 0.047$)\\
Constants of Proposition~2$^\ast$ & Size of the bound on the source instances (descriptive) & Holds in
all 640 cases; median 16.1 against 0.15 points\\
Continuous form on every archive group$^\ast$ & Lower waste than the checkpoint form on TEST; CPU time (descriptive) &
Lower in every group, by 0.03 to 0.06 points ($p\le 0.003$ for the four groups with ten archives); median 5.1
times the CPU time\\
Continuous form under drift (ND, ten main archives) & The checkpoint form is better where the continuous form is higher by more than 0.05 points with $p<0.05$, the continuous form under the mirrored rule; not resolved otherwise & The checkpoint form is better (12.704 against 14.779\%, $p=0.002$, nine of ten archives)\\
Continuous form on the knapsack & Lower gap than the checkpoint form on TEST and the fresh draw & Not supported: 4.21 against 3.94\% on TEST ($p=0.99$), 4.16 against 3.98\% on the fresh draw\\
Reach dynamics (cached data) & Gen-0, Gen-$\le 10$ and full-archive reach, below-BestFit counts, per-run Kendall's $\tau$ and multi-task decompositions (descriptive) & Reported in Sections~\ref{sec:oracles} and~\ref{sec:shares}\\
Self-validation on RAISE archives & Lower TEST waste than RAISE's own delivery and pool delivery ($p<0.05$, margin 0.05) and 5/5 below BestFit & Supported (1.98 against 4.87 and 4.21\%, $p=0.031$; 5/5 below BestFit; 4/5 below oracle)\\
Random Forest feature selector (1{,}008 sources) & Self-validation beats RF-400 and RF-5ck on FR5, FR6 and NF3 (Holm over 6 comparisons) & Not supported uniformly (2/6 pass, both on NF3: 11.67 against 12.42 and 12.09\%, Holm $p\le 0.015$); RF-5ck gives similar means on TEST and FR5 and has higher observed means than BestFit on NF3 and NF4\\
Held-out generators (NF4) & Primary gates N1 (vs.\ pool and BestFit), N2 (EoH-S) and N3 (vs.\ fallback) on 180 instances from three held-out generators (Holm over 3) & Supported: all three pass (adjusted $p=0.003$ each; 8.56 to 4.89\%, EoH-S 5.26 to 4.86\%, fallback 5.03\%)\\
\end{longtable}
\endgroup

\begingroup\footnotesize
\begin{longtable}{@{}p{0.55\textwidth}ccp{0.15\textwidth}@{}}
\caption{95\% bootstrap intervals of the main comparisons (waste points; negative favors the first arm).}\label{tab:intervals}\\
\toprule
Comparison & Difference & 95\% interval & Reading\\
\midrule
\endfirsthead
\multicolumn{4}{@{}l}{\emph{Table~\ref{tab:intervals}, continued}}\\
\toprule
Comparison & Difference & 95\% interval & Reading\\
\midrule
\endhead
Pool-based $-$ EoH (head-to-head, 5+5) & $-3.462$ & $[-4.236, -2.422]$ & \\
Pool-based $-$ RAISE re-implemented (5+5) & $-2.542$ & $[-3.603, -1.443]$ & \\
Pool-based $-$ EoH-S best member (5+5) & $+0.235$ & $[-0.019, +0.491]$ & inconclusive\\
Witness set $-$ EoH (controls, 10+10) & $-3.526$ & $[-4.051, -2.916]$ & \\
Fixed five $-$ EoH (10+10) & $-3.557$ & $[-4.092, -2.932]$ & \\
Witness set $-$ fixed five (10+10) & $+0.031$ & $[-0.232, +0.292]$ & \\
Witness set $-$ full pool (10+5) & $-0.321$ & $[-1.093, +0.272]$ & inconclusive\\
Witness on EoH-S's pool $-$ EoH-S (10+10) & $+0.018$ & $[-0.052, +0.087]$ & inconclusive\\
Witness on EoH-S's pool $-$ witness on ours (10+10) & $-0.179$ & $[-0.356, -0.010]$ & \\
EoH-S on our pool $-$ EoH-S (10+10) & $+0.308$ & $[-0.155, +1.013]$ & \\
Witness $-$ EoH-S, each on its own pool (10+10) & $+0.197$ & $[+0.033, +0.363]$ & EoH-S better\\
Self-validation $-$ pool delivery, TEST (paired 10) & $-0.462$ & $[-0.616, -0.314]$ & \\
Self-validation $-$ BestFit fallback, TEST (paired 10) & $-0.067$ & $[-0.098, -0.038]$ & \\
Self-validation on EoH-S's set $-$ EoH-S delivery, TEST (paired 10) & $-0.259$ & $[-0.299, -0.218]$ & \\
Self-validation $-$ pool delivery, FR1 (paired 10) & $-0.393$ & $[-0.537, -0.258]$ & \\
Self-validation $-$ BestFit fallback, FR1 (paired 10) & $-0.073$ & $[-0.104, -0.043]$ & \\
Self-validation on EoH-S's set $-$ EoH-S delivery, FR1 (paired 10) & $-0.264$ & $[-0.304, -0.218]$ & \\
Self-validation $-$ pool delivery, FR2 (paired 10) & $-0.447$ & $[-0.695, -0.217]$ & \\
Self-validation $-$ BestFit fallback, FR2 (paired 10) & $-0.094$ & $[-0.153, -0.038]$ & \\
Self-validation on EoH-S's set $-$ EoH-S delivery, FR2 (paired 10) & $-0.318$ & $[-0.370, -0.257]$ & \\
Self-validation $-$ pool delivery, NF (paired 10) & $-8.420$ & $[-17.109, -3.154]$ & \\
Self-validation $-$ BestFit fallback, NF (paired 10) & $-0.390$ & $[-0.684, -0.145]$ & \\
Self-validation on EoH-S's set $-$ EoH-S delivery, NF (paired 10) & $-0.998$ & $[-1.541, -0.529]$ & \\
\bottomrule
\end{longtable}
\endgroup

\subsection{Design History of the Method and Its Confirmation}\label{sec:history}

The method of the main text was fixed in three steps. Table~\ref{tab:history} lists, for each step, what was fixed,
which results were in view and which sets were first evaluated afterwards. Every rule quoted below was written down before
any program was run on the sets it names; the sets come from fixed seeds, and the specification documents accompany the code.

\begin{table}[ht]
\centering
\caption{Steps in which the method was fixed. Known: test-side results in view when the step was
taken.}\label{tab:history}
\footnotesize
\begin{tabular}{@{}>{\raggedright\arraybackslash}p{0.5cm}>{\raggedright\arraybackslash}p{5.4cm}>{\raggedright\arraybackslash}p{5.6cm}>{\raggedright\arraybackslash}p{3.0cm}@{}}
\toprule
Step & Fixed & Known & Evaluated afterwards\\
\midrule
1 & $K=4$ archived members chosen greedily on the source instances; checkpoints after 100 and 400 items, set a
priori; runtime budget, added after the initial unbudgeted run failed 24 long TEST instances & TEST, with the per-family results of pool delivery & FR1, FR2; then NF, ND\\
2 & Checkpoint schedule chosen on the source instances & TEST for step 1 and for five other schedules; FR1, FR2, NF
and ND for step 1 & FR3, FR4, NF2\\
3 & Reference rule as the fixed last member & All of the above; FR3, FR4 and NF2 for step 2 and for the method with the reference member & FR5, FR6, NF3\\
\bottomrule
\end{tabular}
\end{table}

\subsubsection{Step 2: the checkpoint schedule}
The menu, written before the computation, holds the geometric schedules that start at 100 items, double or
quadruple, and end at 1{,}600 items or earlier (the source instances have 1{,}000 to 5{,}000 items). The rule takes
the schedule with the lowest source objective of the switching program with the runtime budget, averaged over the ten
DeepSeek witness-set archives: \{100\} 0.850, \{100, 400\} 0.796, \{100, 200, 400\} 0.798, \{100, 400, 1600\} 0.765,
\{100, 200, 400, 800\} 0.763 and \{100, 200, 400, 800, 1600\} 0.749. The selected schedule is below \{100, 400\} in
each of the ten archives ($p=0.001$). Its adoption was conditional on sets evaluated afterwards: on FR3 it had to be
below \{100, 400\} by at least 0.05 points with $p<0.05$, and on FR4 and NF2 no worse by more than 0.05. This held,
with 1.94 against 2.07\% on FR3 ($p=0.001$), 1.62 against 1.75\% on FR4 and 11.78 against 11.92\% on NF2. Against
the two-member fallback under the same schedule, the difference was resolved on FR4 ($-0.06$ points, $p=0.003$) but
not on FR3 ($-0.03$, $p=0.10$) or NF2 ($-0.29$, $p=0.07$).

\subsubsection{Step 3: the reference member}
We therefore made the reference rule a fixed member of every portfolio, so that the method contains the two-member
fallback. With it, the method gave 1.899, 1.588 and 11.700\% on FR3, FR4 and NF2, below the fallback by 0.07, 0.09 and 0.38 points; these values were in view when the rule below was written. Because this step was taken with FR3, FR4 and NF2 in view, new sets were specified for it. The rule, written
before any program was run on FR5, FR6 and NF3 (their instances had been generated once, to test the generator), adopts the method if and only if, on the ten DeepSeek witness-set archives,
(D1) on FR5 it is below the fallback by at least 0.05 points with $p<0.05$, (D2) on FR5 it is below the configuration
of step~1 by at least 0.05 points with $p<0.05$, and (D3) on FR6 and on NF3 it is worse than neither by more than
0.05 points; if the rule fails, no further variant is tried on these sets. If it holds, nine gated comparisons are
evaluated with a Holm correction: (E1) on FR5 and FR6, the mean is at least 0.10 points below BestFit's and $p<0.05$
against the first member; (E2) on each of the three sets, the method is below the fallback by more than 0.05 points
with $p<0.05$; (E3) on each of the three sets, the method on EoH-S's archives is below EoH-S's delivery by at least
0.05 points with $p<0.05$; (E4) on NF3, as E1. Table~\ref{tab:confirm} gives the outcome: the rule holds, and all
nine gated comparisons pass after the correction. The full portfolio beats the fallback in 9/10 archives on FR5, 8/10 on FR6 and 9/10 on NF3. No instance failed, and no archive is worse than its first member
by more than 0.10 points on any of the three sets.

\begin{table}[ht]
\centering
\caption{Confirmation sets (waste \%, mean over ten archives). Upper block: DeepSeek witness-set archives; Earlier:
the configuration of step~1; Fallback and Archive under the selected schedule and Static delivery as in
Table~VII. Lower block: EoH-S's archives, with EoH-S's delivery as the first member. Middle: the
differences of the rule and of the gated comparisons, with the exact paired one-sided $p$; the Holm-adjusted $p$ of
each of the nine gated comparisons is 0.009.}\label{tab:confirm}
\footnotesize
\begin{tabular}{@{}lccc@{}}
\toprule
 & FR5 & FR6 & NF3\\
\midrule
BestFit & 2.256 & 1.993 & 12.078\\
First member (pool delivery) & 2.304 & 2.066 & 20.039\\
Earlier configuration & 2.032 & 1.767 & 11.882\\
Fallback & 1.940 & 1.683 & 12.077\\
Archive, without the reference rule & 1.910 & 1.619 & 11.743\\
Self-validation & 1.876 & 1.592 & 11.672\\
Static delivery & 2.108 & 1.815 & 13.046\\
BestFit + Sum-of-Squares, same switch & 2.007 & 1.714 & 11.482\\
\midrule
Self-validation $-$ fallback (D1, D3, E2) & $-0.064$ ($p=0.002$) & $-0.091$ ($p=0.006$) & $-0.405$ ($p=0.002$)\\
Self-validation $-$ earlier (D2, D3) & $-0.156$ ($p=0.001$) & $-0.175$ ($p=0.001$) & $-0.209$ ($p=0.001$)\\
Self-validation $-$ first member (E1, E4) & $-0.428$ ($p=0.001$) & $-0.474$ ($p=0.001$) & $-8.367$ ($p=0.001$)\\
Self-validation $-$ archive & $-0.035$ ($p=0.039$) & $-0.027$ ($p=0.035$) & $-0.071$ ($p=0.25$)\\
Self-validation $-$ static delivery (L1, L2) & $-0.232$ ($p=0.001$) & $-0.223$ ($p=0.001$) & $-1.373$ ($p=0.001$)\\
Self-validation $-$ classical switch & $-0.131$ ($p=0.001$) & $-0.122$ ($p=0.001$) & $+0.190$ ($p=0.899$)\\
Archives below BestFit & 10/10 & 10/10 & 8/10\\
\midrule
EoH-S's delivery & 2.154 & 1.887 & 12.522\\
Earlier configuration on EoH-S's archives & 2.056 & 1.782 & 12.068\\
Self-validation on EoH-S's archives & 1.883 & 1.584 & 11.530\\
Self-validation $-$ EoH-S's delivery (E3) & $-0.271$ ($p=0.001$) & $-0.303$ ($p=0.001$) & $-0.992$ ($p=0.001$)\\
\bottomrule
\end{tabular}
\end{table}

Before the subsequent NF4 confirmation, only FR5, FR6 and NF3 had been reserved for step~3. The preceding sets give descriptive results: TEST, FR1, FR2, NF and ND
were in view before step~2, and FR3, FR4 and NF2 before step~3. The confirmation sets use the generators of the
earlier sets with new seeds, so they confirm the method on new instances of the designs already studied.

\subsubsection{Static delivery from the source instances}
A simpler use of the 64 source instances is to deliver, once, the archived program with the lowest source objective as
a single program. This comparison was specified after the confirmation and before any of its values existed: the
method had to be below static delivery by at least 0.05 points with $p<0.05$ on FR5 (L1) and on FR6 and NF3 (L2),
with a Holm correction over the three. Static delivery gives 2.108\% on FR5, 1.815\% on FR6 and 13.046\% on NF3
(2.106\% on TEST), below pool delivery and above the fallback on each set; the method is lower by 0.232, 0.223 and
1.373 points, in all ten archives of each set ($p=0.001$ each; adjusted $p=0.003$). The static pick is never the pool delivery and is
one of the portfolio's archived members in three of ten archives. On EoH-S's archives static delivery gives
2.056, 1.780 and 13.631\%, against 1.883, 1.584 and 11.530\% for the method.

\subsubsection{Fusing the members' decisions}\label{sec:fusion}
Self-validation lets one member place each item. The other standard way to use several heuristics at once is an
ensemble that combines their decisions at every step~\cite{park2018}. This comparison was specified after the
confirmation and before any fused program was run on any instance. A fused program holds the method's portfolio of an
archive unchanged, the $K=4$ archived members and BestFit, and has no replay, no checkpoint and no runtime budget: at
every item each member scores the feasible bins, and one of three rules combines the answers. \emph{Vote}: each member
votes for the remaining capacity of the bin it scores highest, and the capacity with the most votes wins, a tie going
to the member that comes first in the portfolio. \emph{Rank sum}: a member ranks each bin by the number of bins it
scores strictly lower, and the bin with the highest sum of ranks wins. \emph{Normalized sum}: each member's scores are
mapped linearly to $[0,1]$, and the bin with the highest sum wins. The method had to be below each fused program by at
least 0.05 points with $p<0.05$ on FR5 (U1) and on FR6 and NF3 (U2), with a Holm correction over the nine comparisons.

\begin{table}[ht]
\centering
\caption{Fusion of the members' decisions against self-validation over the same portfolios (waste \%, mean over the ten
DeepSeek witness-set archives). Diff.: self-validation minus fused, with the exact paired one-sided $p$ and its Holm
adjustment over the nine comparisons on FR5, FR6 and NF3; TEST is descriptive. Lower: archives in which the fused
program is below self-validation; $<$BF: archives below BestFit; Failed: failed instances, counted at the evaluator's
worst value. $\dagger$: FR6 with the second evaluation of the 13 failed instances in place of the failures
(descriptive).}\label{tab:fusion}
\footnotesize
\begin{tabular}{@{}llcccccccc@{}}
\toprule
Rule & Set & Fused & Self-val. & Diff. & $p$ & Adj.\ $p$ & Lower & $<$BF & Failed\\
\midrule
Vote & FR5 & 1.975 & 1.876 & $-$0.099 & 0.004 & 0.012 & 1 & 10 & 0\\
Vote & FR6 & 4.213 & 1.592 & $-$2.621 & 0.004 & 0.012 & 2 & 7 & 3\\
Vote & FR6$^\dagger$ & 1.713 & 1.592 & $-$0.122 & 0.004 & -- & 2 & 9 & 0\\
Vote & NF3 & 19.480 & 11.672 & $-$7.808 & 0.001 & 0.009 & 0 & 1 & 0\\
Vote & TEST & 1.980 & 1.852 & $-$0.128 & 0.002 & -- & 1 & 10 & 0\\
\addlinespace
Rank sum & FR5 & 2.792 & 1.876 & $-$0.917 & 0.001 & 0.009 & 0 & 1 & 0\\
Rank sum & FR6 & 9.170 & 1.592 & $-$7.578 & 0.001 & 0.009 & 0 & 2 & 8\\
Rank sum & FR6$^\dagger$ & 2.506 & 1.592 & $-$0.914 & 0.001 & -- & 0 & 2 & 0\\
Rank sum & NF3 & 12.400 & 11.672 & $-$0.728 & 0.024 & 0.024 & 2 & 8 & 0\\
Rank sum & TEST & 2.779 & 1.852 & $-$0.927 & 0.001 & -- & 0 & 1 & 0\\
\addlinespace
Normalized sum & FR5 & 2.086 & 1.876 & $-$0.211 & 0.001 & 0.009 & 0 & 9 & 0\\
Normalized sum & FR6 & 3.489 & 1.592 & $-$1.897 & 0.001 & 0.009 & 0 & 7 & 2\\
Normalized sum & FR6$^\dagger$ & 1.823 & 1.592 & $-$0.231 & 0.001 & -- & 0 & 8 & 0\\
Normalized sum & NF3 & 14.497 & 11.672 & $-$2.825 & 0.001 & 0.009 & 0 & 1 & 0\\
Normalized sum & TEST & 2.077 & 1.852 & $-$0.225 & 0.001 & -- & 0 & 9 & 0\\
\bottomrule
\end{tabular}
\end{table}

All nine comparisons hold after the correction (Table~\ref{tab:fusion}; adjusted $p\le 0.024$). Voting comes closest:
it gives 1.975\% on FR5 and 1.980\% on TEST, below BestFit in every archive, against 1.876 and 1.852\% for the method,
and it is lower than the method in one archive of ten on each. The rank sum is above BestFit on FR5 and on TEST. On
NF3 voting and the normalized sum are far above BestFit (19.48 and 14.50\% against 12.08\%): on the middle-band
family, where the four archived members outnumber the reference rule, they waste 37.4 and 27.5\% against 22.2\% for
the method, which follows the member that packs the revealed items best.

On FR6 the first evaluation recorded 13 failed instances, all of 20{,}000 items, for fused programs of two
archives (3 for the vote, 8 for the rank sum and 2 for the normalized sum). They count at the evaluator's worst value in
the pre-specified comparison, which raises the three FR6 means to 4.21, 9.17 and 3.49\%. The failures did not
recur: evaluated a second time, each of the 13 instances completes, in 45 to 82 CPU~s against the limit of 120. A
fused program calls all five members at every item, so these are its slowest instances, and the first evaluation ran
on a heavily loaded machine; the evaluator recorded that they failed but not whether the CPU limit or the wall-clock
backstop of Section~\ref{sec:interface} ended them. The rows marked $\dagger$, a descriptive addition made after the failures were
seen, use these second evaluations in place of the failures: the fused programs then give 1.713, 2.506 and
1.823\% on FR6, and the method is lower by 0.122, 0.914 and 0.231 points ($p\le 0.004$), as on FR5 and on
TEST. The sizes of the differences on FR6 should be read from these rows.

\subsubsection{A switch between two classical rules}\label{sec:classicalconfirm}
Table~\ref{tab:confirm} also gives the switch between BestFit and Sum-of-Squares under the method's schedule and
budget, a portfolio that holds no archived program (Section~\ref{sec:classical}). It was specified for these sets
after the confirmation and before any of its values existed. On FR5 and FR6 it gives 2.007 and 1.714\%, 0.131 and 0.122
points above self-validation on average and above it in every archive ($p=0.001$), and obtains 0.65 and 0.69 of self-validation's gain over
BestFit. On NF3 it is lower than self-validation, 11.482 against 11.672\% ($p=0.10$ that it is better; self-validation is
lower in three of ten archives), as on NF. With FirstFit as a third rule the values are 2.005, 1.717 and 11.484\%. The
archived members therefore add to a classical switch on the grid sets, and on the two new families a classical pair
that includes a distribution-adaptive rule does better. Section~\ref{sec:archivecontrast} separates the contribution of the archived
members from that of Sum-of-Squares.

\subsubsection{Held-out generator confirmation (NF4)}\label{sec:nf4}
Because FR5, FR6 and NF3 reuse earlier generators with fresh seeds, we confirmed the frozen method on NF4, 180 instances from three held-out generators designed for this study (Table~\ref{tab:generators}): \emph{Schwerin} ($U(0.15C, 0.20C)$; minimum empirical KS distance 0.513 from TEST, 0.799 from NF and 0.226 from 2{,}000 source draws across all four capacities), \emph{trimodal} (0.138, 0.573 and 0.102) and \emph{small-heavy} (0.289, 0.437 and 0.108). Schwerin shifts the support of a uniform law used on earlier sets. The other generators use a three-component normal mixture and a two-component uniform mixture. Table~\ref{tab:nf4} reports the pre-specified methods; no instance failed. All three primary gates pass after Holm correction (adjusted $p=0.003$ each): on the ten DeepSeek witness-set archives self-validation lowers waste from 8.563 to 4.885\% (below BestFit's 5.153\% in 10 of 10 archives), lowers EoH-S's delivery from 5.255 to 4.860\% (10 of 10 below BestFit), and beats the two-member fallback (5.030\%, $-0.145$ points). It also beats static source delivery (6.216\%, $p=0.001$, 10/10 lower), the archive-only portfolio (5.163\%, $p=0.023$), and the 1{,}008-instance Random Forest selector RF-5ck (5.294\%, $p=0.002$, 9/10 lower). Against BestFit + Sum-of-Squares (4.846\%), self-validation has lower waste in three of ten archives. Its mean difference is $+0.039$ points (95\% archive-bootstrap interval $[-0.076,+0.130]$, $p=0.255$ for classical superiority). The trimodal regime accounts for 87\% of the mean improvement over pool delivery. Against the fallback, it improves mean waste on Schwerin and small-heavy items, while trimodal waste rises from 4.49 to 4.52\%.

\begin{table}[ht]
\centering
\caption{Confirmation on three held-out item generators (NF4, 180 instances; waste \%, mean over ten archives; no instance failed). Primary gates N1--N3 pass after Holm correction (adjusted $p=0.003$ each).}\label{tab:nf4}
\footnotesize
\begin{tabular}{@{}lccccc@{}}
\toprule
Method & Mean & Schwerin & Trimodal & Small-heavy & $<$BestFit\\
\midrule
BestFit & 5.153 & 9.45 & 4.41 & 1.60 & --\\
Sum-of-Squares & 7.386 & 13.39 & 8.43 & 0.34 & --\\
Classical switch (BestFit + SoS) & 4.846 & 9.40 & 4.41 & 0.74 & --\\
\midrule
Pool delivery (witness) & 8.563 & 10.61 & 14.11 & 0.97 & 0/10\\
Static source delivery & 6.216 & 9.80 & 7.60 & 1.25 & 0/10\\
RF-5ck (1{,}008 sources) & 5.294 & 9.27 & 5.57 & 1.04 & 7/10\\
Archive without reference rule & 5.163 & 9.25 & 5.37 & 0.86 & 8/10\\
Fallback (first + BestFit) & 5.030 & 9.52 & 4.49 & 1.08 & 10/10\\
Self-validation (witness) & 4.885 & 9.26 & 4.52 & 0.88 & 10/10\\
\midrule
EoH-S delivery & 5.255 & 9.57 & 4.73 & 1.47 & 0/10\\
Self-validation on EoH-S's sets & 4.860 & 9.22 & 4.47 & 0.89 & 10/10\\
\bottomrule
\end{tabular}
\end{table}

\subsubsection{What the archived programs add to two classical rules}\label{sec:archivecontrast}
The comparisons above set the method, whose portfolio holds one classical rule, against a switch that holds two. They
do not separate what Sum-of-Squares adds as a member from what the archived programs add. This contrast holds the two
classical rules fixed and varies the archived members. It was specified after the confirmations and before either of
its programs had been run on FR5, FR6, NF3 or NF4. For each of the ten DeepSeek witness-set archives, under the
method's schedule and budget, \emph{members + SoS} is the method's portfolio with Sum-of-Squares as a sixth member, and
\emph{first + SoS} holds the first member, BestFit and Sum-of-Squares. The primary comparison sets members + SoS
against the classical switch on the four confirmation sets, with a Holm correction over the four: the archived
programs add on a set where the portfolio is lower by more than 0.05 points with adjusted $p<0.05$. The other
comparisons are descriptive and unadjusted. No instance failed (Table~\ref{tab:archivecontrast}).

\begin{table}[ht]
\centering
\caption{The archived programs beyond two classical rules (waste \%, mean over the ten DeepSeek witness-set archives).
Class.: BestFit and Sum-of-Squares under the same switch. First + SoS: the first member, BestFit and Sum-of-Squares.
Members + SoS: the method's portfolio with Sum-of-Squares as a sixth member. Differences in points with, in
parentheses, the archives of ten in which the first program is lower. $p$: exact paired one-sided, that members + SoS
is below the classical switch; Holm-adjusted over the four confirmation sets (upper block), unadjusted on the
development sets (lower block).}\label{tab:archivecontrast}
\footnotesize
\setlength{\tabcolsep}{3.6pt}
\begin{tabular}{@{}lcccccccccc@{}}
\toprule
 & & & First & Members & \multicolumn{2}{c}{Members + SoS} & First + SoS & Members + SoS & Members + SoS\\
Set & Class. & Self-val. & + SoS & + SoS & \multicolumn{2}{c}{$-$ class.\quad $p$} & $-$ class. & $-$ first + SoS & $-$ self-val.\\
\midrule
FR5 & 2.007 & 1.876 & 1.886 & 1.842 & $-0.165$ (10) & 0.004 & $-0.121$ (10) & $-0.044$ (9) & $-0.034$ (10)\\
FR6 & 1.714 & 1.592 & 1.593 & 1.538 & $-0.176$ (10) & 0.004 & $-0.121$ (10) & $-0.055$ (8) & $-0.054$ (10)\\
NF3 & 11.482 & 11.672 & 11.541 & 11.335 & $-0.148$ (3) & 0.322 & $+0.059$ (1) & $-0.206$ (4) & $-0.337$ (10)\\
NF4 & 4.846 & 4.885 & 4.880 & 4.811 & $-0.035$ (3) & 0.327 & $+0.034$ (0) & $-0.069$ (4) & $-0.074$ (10)\\
\midrule
TEST & 1.986 & 1.852 & 1.877 & 1.825 & $-0.161$ (10) & 0.001 & $-0.109$ (10) & $-0.052$ (9) & $-0.027$ (10)\\
FR1 & 2.087 & 1.955 & 1.978 & 1.923 & $-0.164$ (10) & 0.001 & $-0.109$ (10) & $-0.055$ (10) & $-0.032$ (10)\\
FR2 & 1.721 & 1.584 & 1.584 & 1.520 & $-0.201$ (10) & 0.001 & $-0.137$ (10) & $-0.063$ (7) & $-0.063$ (10)\\
NF & 11.446 & 11.733 & 11.528 & 11.359 & $-0.087$ (3) & 0.318 & $+0.082$ (1) & $-0.169$ (3) & $-0.374$ (10)\\
\bottomrule
\end{tabular}
\end{table}

On FR5 and FR6 the archived programs add to a switch that already holds both classical rules: members + SoS is 0.165
and 0.176 points below the classical switch, in every archive (adjusted $p=0.004$). The development grids agree
(0.161 to 0.201 points, every archive). The first member carries about two thirds of the addition (0.121 points on
each set) and the three greedy additions the rest (0.044 and 0.055 points, in nine and eight archives). By family the
addition lies on Triangular (2.25 against 3.01\% on FR5, 1.96 against 2.53\% on FR6) and on Lognormal (1.04 against
1.10\%, 0.79 against 1.09\%); on Uniform, Normal and Exponential the two portfolios differ by less than 0.04 points.

On NF3 and NF4 no addition is resolved. The differences are $-0.148$ and $-0.035$ points (adjusted $p=0.32$ and
$0.33$), and members + SoS is below the classical switch in three archives of ten on each set, as on NF. On NF3 three
archives are lower by 0.40 to 1.22 points and the other seven are higher by 0.02 to 0.13. With the first member as the
only archived program, the portfolio is slightly above the classical switch on the new families, by 0.059 points on
NF3, 0.034 on NF4 and 0.082 on NF, in nine, ten and nine archives.

Sum-of-Squares as a second fixed member lowers the method's waste in every archive on each of the four confirmation
sets (0.034, 0.054, 0.337 and 0.074 points; $p=0.001$ each). The method keeps its single reference rule, as fixed
before these sets were evaluated. The two effects of self-validation thus differ in reach. The switch on the revealed
items removes the collapse of pool delivery on every set, including the new families, where it brings the delivery to
the level of the classical rules. The archived programs lower waste beyond the classical rules on the families of
TEST, with new seeds, instance sizes and capacities.

\subsubsection{The archives outside the main group on the confirmation sets}\label{sec:cohortconfirm}
The schedule and the reference member were fixed with the ten DeepSeek witness-set archives in view, and the
confirmations above use those archives and the ten of EoH-S on its own instances. The other 41 archives of
Table~V of the main paper, in seven groups from three language models, took no part in fixing the method,
and none of their programs had a value on FR5, FR6, NF3 or NF4. We evaluated the frozen method on these sets for the
41 archives, under a specification written after the confirmations of the main group and before any of these programs
ran on the sets. Each portfolio is the one saved for the TEST table (four archived members and BestFit), with its
first member alone as pool delivery and its first member with BestFit as the fallback. The primary comparison sets
the method against its first member, pooled over the 41 archives, on each set, with a Holm correction over the four;
the secondary one sets it against the fallback in the same way. Each is supported on a set where the method is lower
by more than 0.05 points with adjusted $p<0.05$. The archives below BestFit and the comparison with the classical
switch by group are descriptive and unadjusted; a group of five or more archives is read as below or above the
classical switch where its mean differs by more than 0.05 points with $p<0.05$. No instance failed
(Table~\ref{tab:cohortconfirm}).

\begin{table}[ht]
\centering
\caption{The frozen method on the confirmation sets for the 41 archives outside the main group (waste \%, mean over
the archives of a group). Pool: the first member alone. Fallback: the first member and BestFit. Differences are
self-validation minus the named program, in points, with, in parentheses, the archives in which self-validation is
below the classical switch. $p$: one-sided, that self-validation is below and that it is above the classical switch
(exact paired sign flips within a group; $10^6$ random sign flips for the 41 archives). BestFit and the classical
switch give 2.256 and 2.007\% on FR5, 1.993 and 1.714\% on FR6, 12.078 and 11.482\% on NF3, and 5.153 and 4.846\% on
NF4.}\label{tab:cohortconfirm}
\footnotesize
\setlength{\tabcolsep}{4pt}
\begin{tabular}{@{}llccccccccc@{}}
\toprule
 & & & & & Self-val. & Self-val. & Self-val. & \multicolumn{2}{c}{$p$ against class.} & \\
Set & Archives & Pool & Fallback & Self-val. & $-$ pool & $-$ fallback & $-$ class. & below & above & $<$BestFit\\
\midrule
FR5 & DeepSeek EoH (10) & 3.606 & 2.123 & 2.023 & $-1.583$ & $-0.100$ & $+0.016$ (3) & 0.812 & 0.188 & 10/10\\
 & EoH-S, our pool (10) & 2.418 & 1.917 & 1.841 & $-0.576$ & $-0.076$ & $-0.166$ (10) & 0.001 & 1.000 & 10/10\\
 & Sonnet~5 witness (3) & 3.349 & 1.966 & 1.866 & $-1.483$ & $-0.099$ & $-0.140$ (3) & 0.125 & 1.000 & 3/3\\
 & Sonnet~5 EoH (3) & 2.030 & 1.922 & 1.876 & $-0.154$ & $-0.046$ & $-0.131$ (3) & 0.125 & 1.000 & 3/3\\
 & GPT-6.1 witness (5) & 3.367 & 2.081 & 1.999 & $-1.368$ & $-0.082$ & $-0.007$ (2) & 0.375 & 0.656 & 5/5\\
 & GPT-6.1 EoH (5) & 3.140 & 2.108 & 2.021 & $-1.119$ & $-0.087$ & $+0.015$ (2) & 0.719 & 0.312 & 5/5\\
 & DeepSeek RAISE (5) & 4.146 & 2.093 & 1.997 & $-2.149$ & $-0.096$ & $-0.010$ (4) & 0.344 & 0.688 & 5/5\\
 & \emph{All 41} & 3.162 & 2.036 & 1.950 & $-1.212$ & $-0.086$ & $-0.057$ (27) & $<$0.001 & 1.000 & 41/41\\
\midrule
FR6 & DeepSeek EoH (10) & 3.363 & 1.848 & 1.737 & $-1.625$ & $-0.111$ & $+0.023$ (3) & 0.906 & 0.095 & 10/10\\
 & EoH-S, our pool (10) & 2.064 & 1.641 & 1.547 & $-0.517$ & $-0.094$ & $-0.167$ (10) & 0.001 & 1.000 & 10/10\\
 & Sonnet~5 witness (3) & 3.061 & 1.649 & 1.550 & $-1.512$ & $-0.099$ & $-0.164$ (3) & 0.125 & 1.000 & 3/3\\
 & Sonnet~5 EoH (3) & 2.367 & 1.722 & 1.624 & $-0.742$ & $-0.097$ & $-0.090$ (3) & 0.125 & 1.000 & 3/3\\
 & GPT-6.1 witness (5) & 3.111 & 1.794 & 1.701 & $-1.410$ & $-0.093$ & $-0.013$ (3) & 0.344 & 0.688 & 5/5\\
 & GPT-6.1 EoH (5) & 2.831 & 1.845 & 1.734 & $-1.097$ & $-0.111$ & $+0.020$ (2) & 0.719 & 0.312 & 5/5\\
 & DeepSeek RAISE (5) & 4.612 & 1.823 & 1.734 & $-2.878$ & $-0.088$ & $+0.020$ (2) & 0.688 & 0.344 & 5/5\\
 & \emph{All 41} & 3.008 & 1.764 & 1.664 & $-1.344$ & $-0.100$ & $-0.050$ (26) & 0.001 & 0.999 & 41/41\\
\midrule
NF3 & DeepSeek EoH (10) & 28.429 & 11.960 & 11.268 & $-17.162$ & $-0.693$ & $-0.215$ (5) & 0.148 & 0.853 & 10/10\\
 & EoH-S, our pool (10) & 29.190 & 11.882 & 11.730 & $-17.459$ & $-0.152$ & $+0.248$ (1) & 0.999 & 0.002 & 10/10\\
 & Sonnet~5 witness (3) & 19.106 & 11.970 & 11.550 & $-7.556$ & $-0.420$ & $+0.067$ (1) & 0.625 & 0.500 & 2/3\\
 & Sonnet~5 EoH (3) & 17.952 & 11.994 & 11.641 & $-6.311$ & $-0.353$ & $+0.159$ (0) & 1.000 & 0.125 & 3/3\\
 & GPT-6.1 witness (5) & 28.188 & 11.661 & 10.627 & $-17.561$ & $-1.034$ & $-0.855$ (5) & 0.031 & 1.000 & 5/5\\
 & GPT-6.1 EoH (5) & 27.941 & 11.437 & 10.212 & $-17.729$ & $-1.225$ & $-1.270$ (5) & 0.031 & 1.000 & 5/5\\
 & DeepSeek RAISE (5) & 51.843 & 11.680 & 10.735 & $-41.108$ & $-0.945$ & $-0.748$ (4) & 0.094 & 0.938 & 5/5\\
 & \emph{All 41} & 29.932 & 11.810 & 11.157 & $-18.776$ & $-0.654$ & $-0.326$ (21) & 0.004 & 0.996 & 40/41\\
\midrule
NF4 & DeepSeek EoH (10) & 9.853 & 5.058 & 4.829 & $-5.024$ & $-0.230$ & $-0.018$ (3) & 0.408 & 0.593 & 10/10\\
 & EoH-S, our pool (10) & 8.459 & 4.988 & 4.961 & $-3.497$ & $-0.026$ & $+0.115$ (0) & 1.000 & 0.001 & 10/10\\
 & Sonnet~5 witness (3) & 8.193 & 5.020 & 4.863 & $-3.330$ & $-0.157$ & $+0.017$ (1) & 0.625 & 0.500 & 3/3\\
 & Sonnet~5 EoH (3) & 6.832 & 4.999 & 4.939 & $-1.893$ & $-0.061$ & $+0.092$ (0) & 1.000 & 0.125 & 3/3\\
 & GPT-6.1 witness (5) & 9.228 & 5.054 & 4.799 & $-4.429$ & $-0.255$ & $-0.047$ (2) & 0.375 & 0.656 & 5/5\\
 & GPT-6.1 EoH (5) & 8.591 & 4.875 & 4.511 & $-4.080$ & $-0.364$ & $-0.335$ (4) & 0.062 & 0.969 & 5/5\\
 & DeepSeek RAISE (5) & 12.249 & 5.083 & 4.790 & $-7.459$ & $-0.293$ & $-0.057$ (3) & 0.312 & 0.719 & 5/5\\
 & \emph{All 41} & 9.232 & 5.014 & 4.825 & $-4.408$ & $-0.190$ & $-0.022$ (13) & 0.262 & 0.738 & 41/41\\
\bottomrule
\end{tabular}
\end{table}

Both comparisons are supported on the four sets. Pooled over the 41 archives, the method is below its first member by
1.212, 1.344, 18.776 and 4.408 points on FR5, FR6, NF3 and NF4 (adjusted $p<0.001$ each; lower in 37, 37, 41 and 41
archives), and below the fallback by 0.086, 0.100, 0.654 and 0.190 points (adjusted $p<0.001$ each; lower in 39, 40, 39
and 37 archives). In no archive on any set is it worse than its first member by more than 0.10 points. All 41 archives
are below BestFit on FR5, FR6 and NF4, and 40 on NF3; the exception is one Sonnet~5 witness-set archive (12.126 against
12.078\%, with its first member at 16.196\%). The gains over pool delivery and over the fallback therefore hold on
archives that had no part in the design, and the method's mean is below both in every group on every set.

Against the classical switch the groups differ. On FR5 and FR6 the EoH-S archives on our pool are below it by 0.166
and 0.167 points in every archive ($p=0.001$), as the main group is. The two Sonnet~5 groups have means 0.09 to 0.16
points below it and are lower in every archive, which three archives cannot resolve, and the DeepSeek EoH, RAISE and
GPT-6.1 Terra group means are within 0.03 points of it, as on TEST. On NF3 the two GPT-6.1 Terra groups are below it
by 0.855 and 1.270 points in every archive ($p=0.031$), the EoH-S archives on our pool are above it by 0.248 points
($p=0.002$; nine of ten archives), and the DeepSeek EoH ($-0.215$), RAISE ($-0.748$, $p=0.094$) and Sonnet~5 groups are
not resolved. On NF4 the EoH-S archives on our pool are above it by 0.115 points in every archive ($p=0.001$) and the
other groups are not resolved. Pooled, the method is 0.057, 0.050, 0.326 and 0.022 points below the classical switch
($p<0.001$, $0.001$, $0.004$ and $0.26$), lower in 27, 26, 21 and 13 archives; the 41 archives come from seven searches
and are not a sample from one population, so the pooled values describe this cohort. Whether the archived programs
add to two classical rules on a new family thus depends on the archive, and the gain over the archive's own delivery
does not.

\subsubsection{Intervals of the confirmation comparisons}\label{sec:confirmintervals}
A supported comparison combines a test against no difference with an observed mean difference beyond the margin
(Section~\ref{sec:prereg}). Table~\ref{tab:confirmintervals} adds, for self-validation against pool delivery, against
the fallback and, on EoH-S's archives, against EoH-S's delivery on the four confirmation sets, the 95\% bootstrap interval of the mean difference over archives
and a one-sided sign-flip test against a difference of exactly the margin of 0.05 points; both were computed after the
confirmations from the saved values and are descriptive. Of the twenty comparisons, eighteen have an interval that lies
wholly beyond the margin. The two exceptions are the main group against the fallback on FR5 and FR6: the differences
of $-0.064$ and $-0.091$ points are resolved from zero ($p\le 0.006$) but not from the margin ($p=0.18$ and $0.080$;
intervals $[-0.092,-0.037]$ and $[-0.141,-0.041]$). Over the 41 other archives the same comparison is resolved from
the margin on both sets ($p\le 0.002$).

\begin{table}[ht]
\centering
\caption{Intervals of the confirmation comparisons (self-validation minus the named delivery, points of waste; mean
over archives). Interval: 95\% percentile bootstrap over archives (10{,}000 resamples). Lower: archives in which
self-validation is lower. $p_0$: one-sided sign-flip test against no difference; $p_m$: against a difference of
exactly the margin of 0.05 points (exact for ten archives; $10^6$ random sign flips for 41).}\label{tab:confirmintervals}
\footnotesize
\begin{tabular}{@{}lllccccc@{}}
\toprule
Set & Archives & Against & Difference & 95\% interval & Lower & $p_0$ & $p_m$\\
\midrule
FR5 & Main group (10) & pool delivery & $-0.428$ & [$-0.581$, $-0.286$] & 10/10 & 0.001 & 0.001\\
 & Main group (10) & fallback & $-0.064$ & [$-0.092$, $-0.037$] & 9/10 & 0.002 & 0.177\\
 & EoH-S, its pool (10) & EoH-S's delivery & $-0.271$ & [$-0.311$, $-0.228$] & 10/10 & 0.001 & 0.001\\
 & Other groups (41) & pool delivery & $-1.212$ & [$-1.667$, $-0.796$] & 37/41 & $<$0.001 & $<$0.001\\
 & Other groups (41) & fallback & $-0.086$ & [$-0.109$, $-0.064$] & 39/41 & $<$0.001 & 0.002\\
\midrule
FR6 & Main group (10) & pool delivery & $-0.474$ & [$-0.730$, $-0.238$] & 10/10 & 0.001 & 0.002\\
 & Main group (10) & fallback & $-0.091$ & [$-0.141$, $-0.041$] & 8/10 & 0.006 & 0.080\\
 & EoH-S, its pool (10) & EoH-S's delivery & $-0.303$ & [$-0.358$, $-0.242$] & 10/10 & 0.001 & 0.001\\
 & Other groups (41) & pool delivery & $-1.344$ & [$-1.942$, $-0.834$] & 37/41 & $<$0.001 & $<$0.001\\
 & Other groups (41) & fallback & $-0.100$ & [$-0.126$, $-0.076$] & 40/41 & $<$0.001 & $<$0.001\\
\midrule
NF3 & Main group (10) & pool delivery & $-8.367$ & [$-16.918$, $-3.188$] & 10/10 & 0.001 & 0.001\\
 & Main group (10) & fallback & $-0.405$ & [$-0.711$, $-0.150$] & 9/10 & 0.002 & 0.014\\
 & EoH-S, its pool (10) & EoH-S's delivery & $-0.992$ & [$-1.518$, $-0.541$] & 10/10 & 0.001 & 0.002\\
 & Other groups (41) & pool delivery & $-18.776$ & [$-24.950$, $-12.976$] & 41/41 & $<$0.001 & $<$0.001\\
 & Other groups (41) & fallback & $-0.654$ & [$-0.872$, $-0.459$] & 39/41 & $<$0.001 & $<$0.001\\
\midrule
NF4 & Main group (10) & pool delivery & $-3.678$ & [$-4.185$, $-3.178$] & 10/10 & 0.001 & 0.001\\
 & Main group (10) & fallback & $-0.145$ & [$-0.269$, $-0.060$] & 10/10 & 0.001 & 0.032\\
 & EoH-S, its pool (10) & EoH-S's delivery & $-0.396$ & [$-0.540$, $-0.269$] & 10/10 & 0.001 & 0.001\\
 & Other groups (41) & pool delivery & $-4.408$ & [$-5.322$, $-3.549$] & 41/41 & $<$0.001 & $<$0.001\\
 & Other groups (41) & fallback & $-0.190$ & [$-0.266$, $-0.121$] & 37/41 & $<$0.001 & $<$0.001\\
\bottomrule
\end{tabular}
\end{table}

\section{Pool-Based Scoring inside the Search}\label{xsec:evaluators}

This section details the pool-based searches of Section~\mbox{IV-A}. The searches differ in how they score children. Besides the published protocol (a fixed set of $b$ instances) and the
full pool, the witness-set evaluator completes members on the pool and thereby supplies the values that pool delivery
needs.

A witness set $W$ of $b$ instances starts as the protocol's published training set and is re-chosen from the pool $P$ at
every refresh; each child's objective is its mean $v$ over $W$. Every $R$ generations, the evaluator completes every population member on $P$, evaluating only the
instances that member has not yet seen. The members completed within the last $\Lambda$ refreshes form a \emph{band}, and $W$
is then re-chosen by forward greedy selection: each step adds the instance whose inclusion most increases Kendall's
$\tau$ between the mean over the chosen instances and the pooled target~\cite{kendall}, computed over the band. Finally,
every member's objective is rebased to its mean over the new $W$ (Algorithm~\ref{xalg:witness}). We use $b=5$, $R=10$
and $\Lambda=3$ throughout. The greedy choice spends evaluations where members of the current population disagree in ways
that change the pooled ranking; children still cost $b$ evaluations each, and refreshes are amortized over a
generation.

\begin{algorithm}[ht]
\caption{Search with a witness-set evaluator}\label{xalg:witness}
\begin{algorithmic}[1]
\Require pool $P$ with cells; published set $W_0$, $|W_0|=b$; refresh period $R$; band length $\Lambda$
\State $W\gets W_0$
\For{generation $t=1,2,\dots$}
  \For{each child $c$ written by the LLM operators}
    \State $\mathrm{obj}(c)\gets \frac{1}{b}\sum_{w\in W} v(c,w)$ \Comment{$b$ evaluations}
  \EndFor
  \State keep the best members by $\mathrm{obj}$
  \If{$t \bmod R = 0$}
    \State complete every member on $P$ (missing instances only)
    \State band $\gets$ members completed in the last $\Lambda$ refreshes
    \State $W\gets$ greedy $b$-subset of $P$ maximizing $\tau(\overline{v}_W,\ \text{pooled target})$ on band
    \State rebase $\mathrm{obj}(m)$ of every member $m$ to its mean over $W$
  \EndIf
\EndFor
\State \Return the member of the final population with the best mean over $W$
\end{algorithmic}
\end{algorithm}

The evaluator neither searches adversarially nor uses a TEST instance, and on the unseen-family benchmark the selection pool
is the training family only. Self-validation adds generated source instances to choose its portfolio; the guard that
keeps them away from the test families reads only the definitions of those families.

\section{Reach and Delivery}\label{sec:reachsupp}

This section adds the per-run detail, the uncertainty, the replications and the mechanism behind the reach and
delivery results of Section~\mbox{VI-A}.

\subsection{Head-to-Head}

The mean archive oracles are 1.93--2.07\%, and every run's archive holds a program at or below BestFit (the best program
of RAISE seed 3 equals it); the delivery gaps range from 0.17 to 3.74. The re-implemented RAISE inherits EoH's failure
because its $\varepsilon$-ball ($d\le 0.002$ for the generating distribution) never reaches the TEST families ($d=0.0030$--$0.0076$ under the same
metric): it delivers by the mean over the nominal instances plus near-nominal adversarial ones. EoH-S's edge over
the pool-based search is mostly a delivery edge. Their reach is similar (1.93 against 1.95\%; 95\% interval of the
in-sample difference $[-0.07, +0.11]$; held out, $[-0.07, +0.12]$), but EoH-S delivers closer to its oracle (0.17 against 0.38). The pool-based search is better
on Lognormal and Triangular items and worse on Uniform and Normal ones. EoH-S's whole-set score, with the best member
chosen per TEST instance offline, is 1.58\%; it is not an online single heuristic. The archives hold 44 (EoH), 115
(RAISE and pool-based) and 158 (EoH-S) distinct programs per run on average, 48 (EoH) and 77 (pool-based) with
Sonnet~5, and 38 and 88 with GPT-6.1 Terra.

\subsection{Held-Out Reach}\label{sec:heldout}

Every distinct population member of the 36 head-to-head, Sonnet~5 and GPT-6.1 Terra runs (3{,}163 programs) was
evaluated on all 300 TEST instances, 10\,s per instance. The in-sample oracle recomputed from these values equals every run's recorded
archive oracle. For each run and each of 200 splits, TEST is split within each cell into halves; the member best on one
half is scored on the other, and so is the delivered program (Table~IV).

\subsection{What the Archive Oracles Are}\label{sec:oracles}

Table~\ref{tab:oracles} describes the archive oracle of each of the 20 head-to-head runs: the generation in which it
entered the population, whether it is in the final population, and its agreement with BestFit. Agreement is measured
on the 100 TEST instances with 1{,}000 items: BestFit packs the instance, at every item the program is called on the
bins BestFit has at that moment, and the two agree if the bin the program selects has the same remaining capacity as
the bin BestFit selects. FirstFit agrees with BestFit on 77.1\% of the decisions. The description was specified before
it was computed.

The oracles of EoH and of the re-implemented RAISE enter the population early, in generations 2 to 7 and 0 to 27 of
100, and none is in the final population. EoH's oracles agree with BestFit on 81.2 to 83.6\% of the decisions, and the
programs EoH delivers on 62.5 to 64.5\%. In the run of Fig.~4 of the main text (EoH, seed 0), the ten final members score 0.24 to 0.42\% in training but 3.76 to 12.53\% on TEST, and the rule delivers
the best in training (6.72\% on TEST); eight programs lie below BestFit, the best at 1.94\% (the archive oracle,
written in generation 3). One RAISE oracle is a program of the initial population that decides exactly
as BestFit; the other four agree on 77.4 to 94.5\%. The pool-based search writes three of its five oracles in
generation 60 or later and keeps two in its final population. EoH-S's archive is every distinct member its sets held during the run (142 to 185 programs); one of its five oracles is in the final set of ten, and in the other four runs the best member of the final set is 0.04 to 0.15 points above the oracle. Apart from that RAISE oracle, the archive oracles are therefore programs distinct from the reference rule, which the standard
protocol writes early and then loses. Across the 15 evolutionary head-to-head runs (cached TEST values, no new evaluations), generation-0 reach is pinned near BestFit (mean 2.219\% for EoH, 2.220\% for RAISE and 2.180\% for the witness set). By generation 10, EoH reaches its full-archive oracle of 2.056\% and gains nothing thereafter, RAISE reaches 2.138\% on its way to 2.069\%, and the witness set reaches 2.071\% and continues to 1.953\%. The full archives contain means of 6.4, 7.8 and 54.0 distinct programs below BestFit, respectively. Kendall's $\tau$ between first-entry search objective and TEST waste spans $-0.161$ to $+0.068$ across the five EoH runs (median $-0.036$), $-0.207$ to $-0.012$ across the five RAISE runs (negative in all five), and $+0.146$ to $+0.490$ across the five witness-set runs (positive in all five).

Table~\ref{tab:oracles} also gives the waste of each oracle per TEST family; these columns were added to the
description afterwards and read the same TEST values. The oracles are balanced programs: in no family is an oracle
more than 0.44 points above BestFit, whereas the programs that EoH and RAISE deliver waste 4.2 to 12.2\% on Uniform,
Normal and Triangular items. Their advantage over BestFit lies in two families. Of the 20 oracles, 19 are below
BestFit on Triangular items and 18 on Lognormal items; on Uniform, Normal and Exponential items at most four are, by
less than 0.06 points, and no oracle is below BestFit in all five families. The best single program of an archive thus
pays a small loss on three families for its gains on the other two. Self-validation largely avoids that loss: on the pool-based
archives it is at BestFit's level on Uniform, Normal and Exponential items and below it on Lognormal and Triangular
ones (Table~VIII of the main text), which is how a heuristic that switches among archived programs
and BestFit can be below the archive oracle (Section~\ref{sec:perarchive}).

\begin{table}[ht]
\centering
\caption{The archive oracle of each head-to-head run. Oracle and Delivered: TEST waste (\%); Unif.\ to Triang.: the
oracle's waste per TEST family; Gen.: the generation in which the oracle entered the population (of 100; not defined
for EoH-S, whose sets are not generations); Final: whether it is in the final population (for EoH-S, the final set of ten); Agr.: agreement with
BestFit (\% of placement decisions). First row: BestFit.}\label{tab:oracles}
\footnotesize
\setlength{\tabcolsep}{4pt}
\begin{tabular}{@{}lcccccccccccc@{}}
\toprule
 & & \multicolumn{9}{c}{Archive oracle} & \multicolumn{2}{c}{Delivered program}\\
\cmidrule(lr){3-11}\cmidrule(l){12-13}
Arm & Seed & Oracle & Unif. & Norm. & Logn. & Expon. & Triang. & Gen. & Final & Agr. & Delivered & Agr.\\
\midrule
BestFit & -- & 2.22 & 2.45 & 2.95 & 2.01 & 0.40 & 3.29 & -- & -- & 100.0 & -- & --\\
\midrule
EoH & 0 & 1.94 & 2.51 & 3.00 & 1.34 & 0.54 & 2.29 & 3 & no & 81.6 & 6.72 & 64.5\\
EoH & 1 & 2.07 & 2.61 & 3.17 & 1.59 & 0.52 & 2.48 & 7 & no & 82.8 & 3.79 & 64.0\\
EoH & 2 & 2.06 & 2.54 & 3.10 & 1.67 & 0.50 & 2.49 & 2 & no & 83.4 & 5.89 & 62.5\\
EoH & 3 & 2.04 & 2.49 & 3.08 & 1.62 & 0.54 & 2.47 & 4 & no & 83.6 & 6.23 & 63.9\\
EoH & 4 & 2.17 & 2.88 & 3.39 & 1.57 & 0.48 & 2.53 & 6 & no & 81.2 & 6.35 & 64.2\\
RAISE (re-impl.) & 0 & 2.20 & 2.39 & 2.96 & 2.05 & 0.42 & 3.15 & 5 & no & 94.5 & 5.85 & 63.7\\
RAISE (re-impl.) & 1 & 2.00 & 2.61 & 3.13 & 1.46 & 0.59 & 2.23 & 11 & no & 77.4 & 5.17 & 62.8\\
RAISE (re-impl.) & 2 & 1.88 & 2.83 & 3.28 & 0.88 & 0.49 & 1.93 & 27 & no & 79.4 & 3.30 & 66.9\\
RAISE (re-impl.) & 3 & 2.22 & 2.45 & 2.95 & 2.01 & 0.40 & 3.29 & 0 & no & 100.0 & 3.67 & 64.6\\
RAISE (re-impl.) & 4 & 2.04 & 2.51 & 3.08 & 1.71 & 0.45 & 2.46 & 5 & no & 88.5 & 6.38 & 63.4\\
Witness set & 0 & 1.85 & 2.58 & 3.09 & 1.14 & 0.47 & 1.97 & 77 & no & 83.2 & 1.99 & 77.8\\
Witness set & 1 & 2.04 & 2.40 & 2.92 & 1.97 & 0.45 & 2.45 & 0 & no & 94.5 & 2.72 & 78.7\\
Witness set & 2 & 1.84 & 2.63 & 3.14 & 1.09 & 0.44 & 1.91 & 60 & yes & 83.4 & 2.00 & 78.9\\
Witness set & 3 & 2.02 & 2.56 & 3.08 & 1.73 & 0.51 & 2.20 & 24 & no & 91.9 & 2.48 & 80.3\\
Witness set & 4 & 2.01 & 2.43 & 3.01 & 1.83 & 0.38 & 2.40 & 78 & yes & 92.4 & 2.46 & 84.7\\
EoH-S & 0 & 2.00 & 2.40 & 2.98 & 1.56 & 0.40 & 2.64 & -- & yes & 91.0 & 2.00 & 91.0\\
EoH-S & 1 & 1.98 & 2.76 & 3.22 & 1.21 & 0.59 & 2.13 & -- & no & 79.0 & 2.10 & 87.3\\
EoH-S & 2 & 1.87 & 2.50 & 3.06 & 1.37 & 0.42 & 2.02 & -- & no & 86.9 & 2.15 & 96.3\\
EoH-S & 3 & 1.95 & 2.67 & 3.07 & 1.38 & 0.48 & 2.14 & -- & no & 85.2 & 2.10 & 94.6\\
EoH-S & 4 & 1.85 & 2.60 & 3.11 & 1.13 & 0.45 & 1.96 & -- & no & 84.5 & 2.14 & 94.9\\
\bottomrule
\end{tabular}
\end{table}

\subsection{Uncertainty of the Delivery Shares and Archive Size}\label{sec:shares}

Table~\ref{tab:shares} gives 95\% percentile intervals of the delivery shares of the DeepSeek-flash and Sonnet~5 pairs of Table~IV, with the seeds
of each arm resampled with replacement (10{,}000 resamples). For the three pairs whose observed delivered difference exceeds one point,
the share lies between 0.89 and 1.03 in sample and out of sample. For the pool-based search against EoH-S the delivered
difference itself is small (0.24 points; Table~\ref{tab:intervals}), and in 6.7\% of the resamples it is below 0.05
points. The Sonnet and GPT share estimates also have uncertain denominators at three and five seeds per arm, respectively (main Table~IV). For the small EoH-S difference the ratio is uninformative; the reach of the two methods is similar (Section~\ref{sec:reachsupp}).

The archive oracle is optimistic, more so for larger archives. To assess sensitivity to archive size, each run of the
arm with the larger mean archive that exceeds the other arm's mean size is subsampled to that size (200 random subsets per run) and the
oracle is recomputed on each subset. The reach differences change by at most 0.012 points, and the shares at matched
size are 0.93 to 1.00 (Table~\ref{tab:shares}; held out, 0.91 to 1.00). On the two further tasks (Section~\ref{sec:ojsp} and Section~\ref{sec:okp}), delivery likewise dominates: on the online job shop, witness minus EoH has delivered difference $-0.0201$, reach difference $-0.0022$ and delivery share 0.893 (fixed five minus EoH: share 0.967); on the online knapsack, witness minus EoH has delivered difference $-4.739$ and reach difference $+1.013$ (delivery share 1.214, because the pool-based search delivers better despite worse reach).

\begin{table}[ht]
\centering
\caption{Delivery shares of the DeepSeek-flash and Sonnet~5 pairs of Table~IV with 95\% intervals over resampled seeds, and the reach difference
and in-sample share with the larger archive subsampled to the other arm's mean size.}\label{tab:shares}
\footnotesize
\setlength{\tabcolsep}{4pt}
\begin{tabular}{@{}llccccccc@{}}
\toprule
 & & \multicolumn{2}{c}{In-sample share} & \multicolumn{2}{c}{Held-out share} & \multicolumn{3}{c}{Matched archive size}\\
\cmidrule(lr){3-4}\cmidrule(lr){5-6}\cmidrule(l){7-9}
Pair & Generator & Share & 95\% interval & Share & 95\% interval & Subsampled & Reach & Share\\
\midrule
Pool-based $-$ EoH & DeepSeek & 0.970 & $[0.94, 1.00]$ & 0.972 & $[0.94, 1.00]$ & pool-based to 44 & $-0.09$ & 0.973\\
Pool-based $-$ RAISE & DeepSeek & 0.954 & $[0.89, 1.01]$ & 0.957 & $[0.89, 1.01]$ & pool-based to 115 & $-0.12$ & 0.954\\
Pool-based $-$ EoH-S & DeepSeek & 0.909 & $[-0.14, 2.33]$ & 0.882 & $[-0.10, 2.22]$ & EoH-S to 115 & $+0.02$ & 0.934\\
EoH $-$ pool-based & Sonnet~5 & 0.995 & $[0.97, 1.03]$ & 0.996 & $[0.97, 1.03]$ & pool-based to 48 & $+0.00$ & 1.000\\
\bottomrule
\end{tabular}
\end{table}

\subsection{Replications with Claude Sonnet~5 and GPT-6.1 Terra}\label{sec:sonnet}

EoH and the witness set were repeated with Claude Sonnet~5, three seeds per arm, with everything else as in the
head-to-head (Table~\ref{tab:sonnet}). EoH collapses in all three seeds.

\begin{table}[ht]
\centering
\caption{Replication with Claude Sonnet~5 (TEST waste \%; gap $=$ delivered $-$ archive oracle). The DeepSeek-flash rows
are the five-seed head-to-head, for reference.}\label{tab:sonnet}
\footnotesize
\begin{tabular}{@{}llrrrc@{}}
\toprule
Arm & Seed & Delivered & Archive oracle (reach) & Delivery gap & Collapse\\
\midrule
EoH & 0 & 5.966 & 1.904 & 4.063 & yes\\
EoH & 1 & 5.578 & 1.845 & 3.733 & yes\\
EoH & 2 & 5.286 & 1.877 & 3.409 & yes\\
witness & 0 & 2.491 & 1.870 & 0.621 & no\\
witness & 1 & 6.396 & 1.876 & 4.519 & yes\\
witness & 2 & 1.849 & 1.849 & 0.000 & no\\
\midrule
EoH & mean & 5.610 & 1.875 & 3.735 & 3/3\\
witness & mean & 3.578 & 1.865 & 1.713 & 1/3\\
\midrule
EoH, DeepSeek-flash & mean of 5 & 5.79 & 2.06 & 3.74 & 4/5\\
witness, DeepSeek-flash & mean of 5 & 2.33 & 1.95 & 0.38 & 0/5\\
\bottomrule
\end{tabular}
\end{table}

The witness set delivers 3.58\% against EoH's 5.61\% ($-2.03$; exact $p=0.20$ that it is better, where 0.05 is the
smallest attainable value at 3+3 seeds). Reach is similar, 1.865 against 1.875 (difference 0.010, 95\% interval
$[-0.020, +0.039]$), and 99.5\% of the delivered difference is delivery gap. Per family (Uniform, Normal, Lognormal,
Exponential, Triangular), EoH wastes 7.26, 8.62, 1.51, 2.93 and 7.73\%, and the witness set 5.15, 5.74, 1.26, 2.21 and
3.54\%.

The witness set's one collapse is a coverage failure of the pool, not a selection error within it. In the final
population of seed 1, the program with the best mean over the full 24-instance pool (0.836) is the collapsing one
(6.40\% on TEST), so full-pool selection delivers it too, while the same population held programs at 1.88--2.06\% that
the Weibull-only pool ranks lower. The delivered program fails on Uniform (8.95), Normal (9.58), Exponential (5.45) and
Triangular (6.16) items. This run resumed at generation 94. Reconstructing the witness band without the interruption selects the same final program (6.40\% TEST waste). Runtime self-validation repairs this case (Section~\mbox{VI-B}).

\paragraph{GPT-6.1 Terra} EoH and the witness set were repeated with a third generator, OpenAI's GPT-6.1 Terra (reasoning
disabled), five seeds per arm, with everything else as in the head-to-head, and self-validation was applied unchanged
to the ten archives (Table~\ref{tab:gpt}). The hypotheses and their reading were fixed before any call. EoH delivers
5.285\% and collapses in two of five seeds; the witness set delivers 3.399\% with one collapse. The delivered
difference (1.89 points) meets the 0.10-point margin pre-specified for this replication but misses the pre-specified level (exact $p=0.067$), so with
five seeds per arm the size of the lottery is not resolved for this generator. Its decomposition is: the archives
reach 2.073 (EoH) and 2.036\% (witness set), a difference of 0.037 points (95\% interval $[-0.06, +0.13]$), and 98.1\%
of the delivered difference is delivery gap. Per family (Uniform, Normal, Lognormal, Exponential, Triangular), EoH
wastes 6.62, 7.83, 1.65, 3.09 and 7.24\%, and the witness set 4.43, 5.00, 1.84, 2.26 and 3.47\%. As with Sonnet~5,
the witness set's collapse (seed 4) is a coverage failure of the pool: the pool ranks the collapsing program first
while the archive holds a program at 2.06\%.

Self-validation, with the portfolio rule, the checkpoints and the runtime budget of Section~\mbox{IV-B}
unchanged, delivers 1.990\% over the ten archives against 3.274\% for their first portfolio member (pool delivery;
paired $p=0.001$), and ten of ten archives land below BestFit; none of the ten is above its first member. The
two-member fallback of pool delivery and BestFit delivers 2.074\% (self-validation lower in ten of ten,
$p=0.001$). The runtime budget changed no TEST instance. In the configuration of step~1 (Section~\ref{sec:history}), fixed when this replication was specified, self-validation delivered 2.115\% (paired $p=0.009$ against the first member; nine of ten below BestFit, and below the fallback, 2.162\%, in seven of ten, $p=0.068$). With the DeepSeek-flash and Sonnet~5 archives, this is the
third generator family on which self-validation delivers below BestFit from archives whose standard delivery collapses.

\begin{table}[ht]
\centering
\caption{Replication with GPT-6.1 Terra (TEST waste \%). Oracle: the archive oracle (reach); gap $=$ delivered $-$
oracle; collapse: delivered above 5\%. Then self-validation on the same archive: Pool: pool delivery, the first
portfolio member; Fallback: pool delivery and BestFit under the switching rule; SV: self-validation; Ref.: the
per-instance best member, never used to choose.}\label{tab:gpt}
\footnotesize
\setlength{\tabcolsep}{3.5pt}
\begin{tabular}{@{}llrrrcrrrr@{}}
\toprule
Arm & Seed & Delivered & Oracle & Gap & Collapse & Pool & Fallback & SV & Ref.\\
\midrule
EoH & 0 & 3.876 & 2.063 & 1.813 & no & 4.51 & 2.08 & 1.98 & 1.78\\
EoH & 1 & 6.699 & 2.065 & 4.634 & yes & 2.32 & 2.03 & 2.00 & 1.75\\
EoH & 2 & 7.176 & 2.162 & 5.014 & yes & 2.30 & 2.12 & 2.07 & 1.91\\
EoH & 3 & 3.764 & 1.942 & 1.822 & no & 2.97 & 2.13 & 1.95 & 1.75\\
EoH & 4 & 4.909 & 2.132 & 2.777 & no & 3.64 & 2.11 & 2.02 & 1.78\\
EoH & mean & 5.285 & 2.073 & 3.212 & 2/5 & 3.15 & 2.09 & 2.00 & 1.79\\
\midrule
witness & 0 & 2.129 & 2.129 & 0.000 & no & 2.13 & 2.05 & 2.01 & 1.81\\
witness & 1 & 2.200 & 1.940 & 0.260 & no & 2.20 & 1.97 & 1.92 & 1.70\\
witness & 2 & 4.320 & 2.106 & 2.214 & no & 4.32 & 2.10 & 2.02 & 1.79\\
witness & 3 & 1.943 & 1.943 & 0.000 & no & 1.94 & 1.96 & 1.94 & 1.72\\
witness & 4 & 6.404 & 2.063 & 4.341 & yes & 6.40 & 2.20 & 1.99 & 1.78\\
witness & mean & 3.399 & 2.036 & 1.363 & 1/5 & 3.40 & 2.06 & 1.98 & 1.76\\
\bottomrule
\end{tabular}
\end{table}

\subsection{A Portfolio from the First Generations}\label{sec:earlyarchive}
The archive oracle of the pool-based search is already near BestFit at generation 0 (Section~\mbox{VI-A} of the
main paper), and the searches differ in reach by about as much as the method gains. This control asks how much of the
method's result needs the search. For each of the ten DeepSeek witness-set archives it builds the portfolio by the
method's rule without change (first member by the pooled target, three greedy additions on the source instances,
BestFit as the last member, the same schedule and budget) from the programs completed on the pool by generation 0 (4 to
8 candidates per archive) and by generation 10 (11 to 16), against 47 to 75 for the full archive. It was specified
before any early portfolio had been run on any set. The primary comparison sets the method on the full archive against
the generation-0 portfolio on FR5, FR6, NF3 and NF4, with a Holm correction over the four: the search adds to the
portfolio on a set where the method is lower by more than 0.05 points with adjusted $p<0.05$. The other comparisons are
descriptive and unadjusted. No instance failed (Table~\ref{tab:earlyarchive}).

\begin{table}[ht]
\centering
\caption{The method with a portfolio drawn from the first generations of the search (waste \%, mean over the ten
DeepSeek witness-set archives). First: the first member of the early portfolio alone. Differences in points with, in
parentheses, the archives of ten in which the first program is lower. $p$: exact paired one-sided, that the method is
below and that it is above the early portfolio; the first is Holm-adjusted over the four confirmation sets for
generation 0 and unadjusted otherwise. Class.: the BestFit/Sum-of-Squares switch.}\label{tab:earlyarchive}
\footnotesize
\setlength{\tabcolsep}{4pt}
\begin{tabular}{@{}llcccccccc@{}}
\toprule
 & Portfolio & & Early & & Method $-$ & \multicolumn{2}{c}{$p$, method} & Early portfolio & \\
Set & from & First & portfolio & Method & early portfolio & below & above & $-$ class. & $<$BestFit\\
\midrule
FR5 & generation 0 & 2.429 & 2.206 & 1.876 & $-0.330$ (10) & 0.004 & 1.000 & $+0.199$ (0) & 8/10\\
 & generations 0--10 & 2.418 & 2.046 & 1.876 & $-0.170$ (9) & 0.002 & 0.999 & $+0.039$ (3) & 10/10\\
FR6 & generation 0 & 2.208 & 1.945 & 1.592 & $-0.354$ (10) & 0.004 & 1.000 & $+0.231$ (0) & 8/10\\
 & generations 0--10 & 2.213 & 1.788 & 1.592 & $-0.197$ (10) & 0.001 & 1.000 & $+0.074$ (2) & 10/10\\
NF3 & generation 0 & 12.622 & 11.959 & 11.672 & $-0.287$ (7) & 0.083 & 0.918 & $+0.477$ (1) & 4/10\\
 & generations 0--10 & 13.806 & 11.325 & 11.672 & $+0.347$ (3) & 0.909 & 0.092 & $-0.157$ (6) & 7/10\\
NF4 & generation 0 & 5.916 & 5.097 & 4.885 & $-0.211$ (9) & 0.041 & 0.980 & $+0.250$ (1) & 3/10\\
 & generations 0--10 & 6.534 & 4.833 & 4.885 & $+0.052$ (5) & 0.728 & 0.273 & $-0.013$ (6) & 9/10\\
\midrule
TEST & generation 0 & 2.402 & 2.179 & 1.852 & $-0.326$ (10) & 0.001 & 1.000 & $+0.192$ (0) & 7/10\\
 & generations 0--10 & 2.402 & 2.019 & 1.852 & $-0.167$ (10) & 0.001 & 1.000 & $+0.033$ (3) & 10/10\\
\bottomrule
\end{tabular}
\end{table}

The search adds to the portfolio on FR5, FR6 and NF4: the method on the full archive is 0.330, 0.354 and 0.211 points
below the generation-0 portfolio (adjusted $p=0.004$, $0.004$ and $0.041$; lower in ten, ten and nine archives). On
NF3 the difference of 0.287 points is not resolved (adjusted $p=0.083$; seven archives). The generation-0 portfolio
delivers at the level of BestFit (2.206 against 2.256\% on FR5, 1.945 against 1.993\% on FR6) and is above the classical
switch on every set, by 0.192 to 0.477 points, so the switch on the revealed items does not by itself produce the
method's result from the initial programs. It shares one member with the method's portfolio in two archives and none in
the other eight.

Ten generations supply part of the gain. On FR5 and FR6 the portfolio of generations 0 to 10 lies between the two
(2.046 and 1.788\%), 0.170 and 0.197 points above the method ($p=0.002$ and $0.001$), as on TEST (0.167 points). On NF3
and NF4 it is not resolved from the method (11.325 against 11.672\% and 4.833 against 4.885\%; $p=0.092$ and $0.27$
that it is lower). The later generations therefore add on the families of TEST, where the archived programs also add
to the classical rules (Section~\ref{sec:archivecontrast}), and are not shown to add on the new families.

\section{Selection on a Training Pool}\label{sec:core}

This section supports the pool-delivery results of Section~\mbox{VI-A} with controls, pool coverage and a pool
swap, and adds the job-shop lottery.

\subsection{Selection Controls}\label{sec:controls}

Three further arms ran on the same grid with the same generator and budget: a \emph{fixed five}, five pool instances
from five random cells fixed per seed; a \emph{full pool}, which scores every child on all 24 instances; and EoH seeds
5--9. The own delivery of the witness set equals its pool delivery in
nine of ten seeds and that of the full pool in every seed; all arms are reported with both (Tables~\ref{tab:controls-means} and~\ref{tab:controls-seeds}).

\begin{table}[ht]
\centering
\caption{Selection on the unseen-family grid (DeepSeek-flash, 1,000+20 samples; waste \%, mean over seeds,
collapses in parentheses; evaluations per program).}\label{tab:controls-means}
\footnotesize
\setlength{\tabcolsep}{4pt}
\begin{tabular}{@{}lcccc@{}}
\toprule
Arm & Seeds & Own delivery & Pool delivery & Evals\\
\midrule
EoH (published five) & 10 & 5.84 (8) & 3.63 (1) & 5.0\\
Fixed five from pool & 10 & 2.42 (0) & 2.28 (0) & 5.0\\
Witness set & 10 & 2.32 (0) & 2.31 (0) & 6.2\\
Full pool & 5 & 2.64 (0) & 2.64 (0) & 24\\
\bottomrule
\end{tabular}
\end{table}

\begin{table}[ht]
\centering
\caption{Selection controls, delivered TEST waste (\%) per seed (DeepSeek-flash, 1,000+20 samples). The witness set's own
delivery equals its pool delivery except in seed 6 (2.05\%); the full pool's does in every seed.}\label{tab:controls-seeds}
\footnotesize
\begin{tabular}{@{}ccccccc@{}}
\toprule
Seed & EoH & EoH, pool & Fixed five & Fixed five, pool & Witness set, pool & Full pool\\
\midrule
0 & 6.72 & 2.09 & 2.06 & 2.06 & 1.99 & 4.11\\
1 & 3.79 & 3.92 & 1.91 & 1.86 & 2.72 & 2.62\\
2 & 5.89 & 2.22 & 2.76 & 2.76 & 2.00 & 2.22\\
3 & 6.23 & 5.34 & 2.06 & 2.06 & 2.48 & 1.85\\
4 & 6.35 & 2.92 & 3.02 & 2.65 & 2.46 & 2.38\\
5 & 5.30 & 4.81 & 2.13 & 2.58 & 2.25 & --\\
6 & 6.40 & 3.09 & 2.02 & 2.21 & 1.98 & --\\
7 & 6.15 & 4.64 & 2.79 & 2.69 & 2.73 & --\\
8 & 4.88 & 2.41 & 3.01 & 1.89 & 2.35 & --\\
9 & 6.71 & 4.89 & 2.47 & 2.06 & 2.17 & --\\
\bottomrule
\end{tabular}
\end{table}

At ten seeds, the witness set is better than EoH by 3.53 points ($p<10^{-5}$), and EoH collapses in 8 of 10 seeds
against none for the witness set. Selection on the pool alone accounts for this: the fixed five are better than EoH by
3.56 points ($p<10^{-5}$), and the witness set and the fixed five do not differ ($+0.031$; $p=0.41$ that the fixed five
are better; with each arm's own delivery $-0.10$, $p=0.26$). The witness set is not worse than the full pool on the
point estimate ($-0.32$, ten against five seeds) at 6.2 against 24 instance evaluations per program, but the interval
$[-1.09, +0.27]$ leaves this comparison inconclusive.

Pool delivery recovers 2.21 of EoH's 3.53 points from EoH's own archives (paired $p=0.002$), but one archive still
collapses; ranking on pool instances inside the loop recovers the rest. Two further witness-set searches, run alongside the new
arms a week after the first ten, are analyzed in Section~\ref{sec:extra}. Applied to archives that already existed, pool delivery changed the delivered program in 7 of 10
seeds on EoH-S's pool, 1 of 10 on ours, 2 of 3 Sonnet~5 witness runs, 0 of 5 GPT-6.1 Terra witness runs and 2 of 5
job-shop runs, and never made a set worse.

The delivered programs of the controls, unchanged, were also scored on the later sets (Table~\ref{tab:selfresh}). The
lottery result holds on all three: the witness set delivers 2.35\% against EoH's 5.82\% on FR1, 2.03 against 5.59\% on
FR2 and 20.15 against 68.34\% on NF. The fixed five hold on FR1 and NF; on FR2 one fixed-five program exceeds the CPU
limit on 19 of the 60 instances with 20{,}000 items, while the other nine seeds deliver 1.52--2.65\%. The choice of pool
instances stays unresolved on every set, and on NF the full pool is better by 1.91 points.

\begin{table}[ht]
\centering
\caption{Selection controls on later instances (waste \%, mean over seeds; collapses in parentheses; on NF every program
exceeds 5\%, because BestFit itself wastes 12\% there). D0: own delivery; D2: pool delivery (the labels of the original specification).}\label{tab:selfresh}
\footnotesize
\begin{tabular}{@{}lcccccc@{}}
\toprule
Set & BestFit & EoH (D0) & EoH (D2) & Witness (D2) & Fixed five (D2) & Full pool (D2)\\
\midrule
FR1 & 2.31 & 5.82 (8) & 3.65 & 2.35 (0) & 2.34 (0) & 2.65\\
FR2 & 2.00 & 5.59 (7) & 3.34 & 2.03 (0) & 17.77 (1) & 2.34\\
NF & 12.11 & 68.34 (10) & 28.61 & 20.15 (10) & 28.44 (10) & 18.24\\
\bottomrule
\end{tabular}
\end{table}

The specification of these controls also tested pool-based evaluation on a second task: guided local search (GLS) for
the traveling salesman problem, as in EoH, where the program sets the edge penalties of GLS and the value is the
optimality gap on 32 random 100-node TEST instances, drawn from the same distribution as the pool. Four earlier seeds per arm had favored
racing each child against the population on 16 pool instances over EoH's three published instances. On six fresh seeds
per arm with 200 generated programs each, racing delivers 0.547 against EoH's 0.483 gap points ($p=0.65$ that racing
is better); pooled with the four earlier seeds, the difference is $-0.024$ ($p=0.40$). Pool-based evaluation is
therefore not confirmed on this task, which has no distribution shift between pool and TEST, and no result of the
paper uses it.

\subsection{Pool Coverage}\label{sec:poolcover}

The selection pool covers three sizes (1{,}000, 2{,}000 and 5{,}000 items) and the four capacities of TEST with two
training-family instances each; TEST also has 10{,}000-item instances.
Restricted to the six pool instances at the training capacity $C=200$, pool delivery gives 3.19\% on the witness-set
archives and 4.62\% on EoH's, against 2.31 and 3.63\% with the whole pool; restricted to the eight instances with
$n=5{,}000$, it gives 2.81 and 4.37\% (Table~\ref{tab:poolcover}). Pool delivery therefore relies on covering the sizes
and capacities of the deployment, as the setting assumes, while it cannot cover an item distribution it does not
contain (Section~\mbox{VI-A}).

\begin{table}[ht]
\centering
\caption{Pool delivery on the whole pool and on two parts of it (TEST waste \%, mean over ten archives; $p$: paired
one-sided, that the whole pool is better; same: archives in which the part delivers the same program).}\label{tab:poolcover}
\footnotesize
\begin{tabular}{@{}lccccccc@{}}
\toprule
 & Whole pool & \multicolumn{3}{c}{$C=200$ only (6)} & \multicolumn{3}{c}{$n=5{,}000$ only (8)}\\
\cmidrule(lr){3-5}\cmidrule(l){6-8}
Archives & (24) & Waste & $p$ & Same & Waste & $p$ & Same\\
\midrule
Witness set & 2.31 & 3.19 & 0.010 & 0/10 & 2.81 & 0.047 & 4/10\\
EoH & 3.63 & 4.62 & 0.033 & 1/10 & 4.37 & 0.031 & 4/10\\
\bottomrule
\end{tabular}
\end{table}

\subsection{Pool Swap}\label{sec:poolswap}

A $2\times2$ design crosses the method (witness set, EoH-S) with the selection instances (our 24 Weibull(45,3) instances,
EoH-S's 128 training instances), with ten seeds per cell (Tables~\ref{tab:poolswap} and~\ref{tab:poolswap-seeds}). Seeds
0--4 were run first, and seeds 5--9 were added in two specified steps; Table~\ref{tab:looks} reports every intermediate
result.

\begin{figure}[ht]
\centering
\includegraphics[width=252pt]{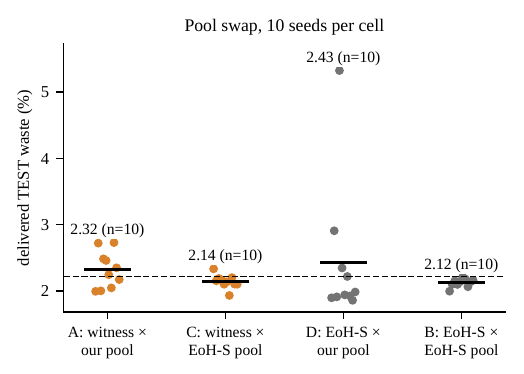}
\caption{Pool swap: delivered TEST waste per seed, ten seeds per cell (black bars: means; dashed: BestFit). Rows of
Table~\ref{tab:poolswap}: A and D on our 24-instance pool, C and B on EoH-S's 128 instances.}
\label{xfig:poolswap}
\end{figure}

The swap changes both pool size and composition. EoH-S differs from the pool-based search in both its search
and its training instances, and swapping the two (Table~\ref{tab:poolswap}, Fig.~\ref{xfig:poolswap}) separates these
factors. With each method on its own instances, EoH-S delivers better at ten seeds (2.12 against 2.32\%, $p=0.020$).
On EoH-S's 128 instances, the pool-based search improves from 2.32 to 2.14\% ($p=0.036$) and lands within 0.02 of
EoH-S itself, using 13.6 instance evaluations per program instead of 128, and its per-family profile moves onto
EoH-S's. Averaged over the two pools, the pool effect is $+0.24$ points
against the narrow pool and the method effect $-0.05$. These descriptive differences include one collapse on the narrow pool in cell D. The 128 instances include a Weibull shape that is the
exponential distribution, one of the TEST families.

\begin{table}[ht]
\centering
\caption{Pool swap at ten seeds per cell: TEST waste (\%), collapses, instance evaluations per program and per-family
means. Cells A and C use the final witness-set winner (Own).}\label{tab:poolswap}
\footnotesize
\begin{tabular}{@{}llrcrrrrrr@{}}
\toprule
Cell & Method $\times$ instances & Mean & Collapses & Evals/program & Uniform & Normal & Lognormal & Exponential &
Triangular\\
\midrule
A & witness $\times$ ours & 2.32 & 0/10 & 6.2 & 3.57 & 4.08 & 0.99 & 0.58 & 2.37\\
B & EoH-S $\times$ its 128 & 2.12 & 0/10 & 128 & 2.46 & 3.03 & 1.86 & 0.40 & 2.87\\
C & witness $\times$ EoH-S's 128 & 2.14 & 0/10 & 13.6 & 2.63 & 3.17 & 1.83 & 0.42 & 2.65\\
D & EoH-S $\times$ ours & 2.43 & 1/10 & 24 & 3.63 & 4.06 & 1.03 & 1.02 & 2.41\\
\bottomrule
\end{tabular}
\end{table}

\begin{table}[ht]
\centering
\caption{Pool swap per seed (TEST waste, \%; seeds 0--9). Cells as in Table~\ref{tab:poolswap}: A and C, the witness
set on our 24 and on EoH-S's 128 instances; D and B, EoH-S on our 24 and on its own 128 instances.}\label{tab:poolswap-seeds}
\footnotesize
\begin{tabular}{@{}lrrrrrrrrrr@{}}
\toprule
Cell & 0 & 1 & 2 & 3 & 4 & 5 & 6 & 7 & 8 & 9\\
\midrule
A & 1.994 & 2.721 & 2.002 & 2.484 & 2.459 & 2.245 & 2.046 & 2.729 & 2.349 & 2.172\\
B & 1.996 & 2.098 & 2.153 & 2.098 & 2.139 & 2.208 & 2.182 & 2.063 & 2.136 & 2.159\\
C & 2.333 & 2.153 & 2.189 & 2.166 & 2.100 & 2.137 & 1.932 & 2.201 & 2.103 & 2.101\\
D & 1.897 & 2.907 & 1.911 & 5.324 & 2.347 & 1.941 & 2.218 & 1.925 & 1.859 & 1.985\\
\bottomrule
\end{tabular}
\end{table}

\begin{table}[ht]
\centering
\caption{Pool-swap comparisons as seeds were added (difference of means and its one-sided $p$; ``10/5'': A and C at
ten seeds, B and D at five).}\label{tab:looks}
\footnotesize
\begin{tabular}{@{}lllll@{}}
\toprule
Comparison & $p$ that & 5 seeds per cell & 10/5 & 10 seeds per cell\\
\midrule
C $-$ B (margin $+0.05$) & B is better & $+0.091$, 0.028 & $+0.045$, 0.19 & $+0.018$, 0.32\\
C $-$ A (margin $-0.10$) & C is better & $-0.144$, 0.18 & $-0.179$, 0.036 & $-0.179$, 0.036\\
D $-$ B (margin $+0.10$) & B is better & $+0.78$, 0.14 & (as 5 seeds) & $+0.308$, 0.26\\
A $-$ B (margin $+0.05$) & B is better & $+0.235$, 0.079 & $+0.223$, 0.047 & $+0.197$, 0.020\\
A $-$ D & A is better & $-0.545$, 0.32 & $-0.557$, 0.20 & $-0.111$, 0.46\\
\midrule
Effects: pool, method, interaction & & $+0.46$, $-0.23$, $-0.32$ & $+0.48$, $-0.26$, $-0.30$ & $+0.24$, $-0.05$,
$-0.06$\\
\bottomrule
\end{tabular}
\end{table}

The effects are defined as pool $=\frac12[(A-C)+(D-B)]$, positive when our instances are worse; method
$=\frac12[(A-D)+(C-B)]$, negative when the witness set is better; and interaction $=\frac12[(A-C)-(D-B)]$. At ten seeds
per cell, the gap between the methods is due to the selection instances. On EoH-S's instances the two methods are within
0.02 (the interval $[-0.052, +0.087]$ reaches past the margin, so non-inferiority is not established), and on ours the
witness set's mean is 0.11 lower, not significantly, while EoH-S's median is better (1.96 against 2.30). The instances also set the per-family profile: on EoH-S's,
the witness set moves onto EoH-S's profile (Uniform 3.57 to 2.63, Normal 4.08 to 3.17) and loses its Lognormal advantage (0.99 to 1.83). On our narrow instances only a difference in the
tail remains: D's single collapse is seed 3 (5.32), and its other nine seeds average 2.110.

\subsection{Online Job Shop: The Lottery and Its Repair}\label{sec:ojsp}

The lottery also recurs on a second problem. On the online job shop (Table~\ref{tab:ojsp}), EoH's delivered programs
are worse on TEST than RAISE's published heuristic in three of five seeds, although its archives reach 1.674.
The witness-set search delivers 1.680 against EoH's 1.700 ($p=0.008$) at similar reach (1.672 against 1.674), so 89\% of
the delivered difference is delivery gap. As in bin packing, a fixed random five from the pool does as well as the
witness set (1.682).

\begin{table}[ht]
\centering
\caption{Online job shop (DeepSeek-flash, 500 samples, five fresh seeds per arm): delivered TEST makespan ratio
(lower is better), archive oracle, delivery gap, seeds below RAISE's published heuristic (1.6919; one EoH seed at 1.6916
and one fixed-five seed at 1.6918 are near-ties), and instance
evaluations per program. The fixed five are five pool instances from five random cells, fixed per seed.}\label{tab:ojsp}
\footnotesize
\begin{tabular}{@{}lccccc@{}}
\toprule
Arm & TEST & Oracle & Gap & $<$1.6919 & Evals\\
\midrule
EoH (published five) & 1.700 & 1.674 & 0.026 & 2/5 & 5.0\\
Witness set & \textbf{1.680} & 1.672 & 0.008 & 5/5 & 6.2\\
Fixed five from pool & 1.682 & 1.673 & 0.008 & 5/5 & 5.0\\
\bottomrule
\end{tabular}
\end{table}

In the matched runs (seeds 2--6), the delivered TEST values are 1.699, 1.710, 1.6916, 1.686 and 1.713 for EoH; 1.671,
1.680, 1.686, 1.673 and 1.689 for the witness set; and 1.682, 1.675, 1.680, 1.680 and 1.6918 for the fixed five. Per
family (EoH, witness set, fixed five), the values are: Exponential 1.757, 1.733, 1.736; Lognormal 1.700, 1.678, 1.680;
Normal 1.677, 1.657, 1.663; Triangular 1.684, 1.676, 1.672; Uniform 1.681, 1.656, 1.657. On the four shifted families
alone, the witness set is 0.019 better than EoH and the fixed five 0.017 (both $p=0.012$). The fixed five do not
resolvably differ from the witness set ($p=0.34$) and beat EoH by themselves ($p=0.012$), so the pool carries the repair.

\section{Runtime Self-Validation}\label{sec:svsupp}

This section expands Sections~\mbox{IV-B} and~\mbox{VI-B}--\mbox{VI-D} with the construction, a
worked example, the per-archive results and further analyses.

\subsection{Proof of Proposition~1}\label{sec:proofgreedy}

For each source instance $I$, adding $\mathcal{R}$ to $\{h_1\}$ lowers the best cost by
$\max\{0,\max_{h\in\mathcal{R}}\Delta_h\}$ with $\Delta_h=f(h_1,I)-f(h,I)$, a facility-location function with a
single client, which is nonnegative, monotone and submodular in $\mathcal{R}$. The function $g$ is a combination of these functions with positive weights
$1/(|\Phi|\,|\mathcal{S}_\phi|\,\beta_\phi)$ and therefore has the same properties. The bound is the classical
guarantee of greedy maximization of such a function under a cardinality constraint~\cite{nemhauser1978}.

\subsection{Construction}

For a pool-based archive, the candidates are the programs completed on the pool at a refresh (for EoH, the members of every
tenth generation, completed after the run; for EoH-S, its final set of ten; Table~\ref{tab:progsets}), and their values on the 64 source instances are computed once. The
portfolio starts from the pool delivery (for EoH-S's sets, EoH-S's own delivery), adds three archived members greedily and ends with the reference rule,
BestFit (Section~\mbox{IV-B}). The
self-validating program is an ordinary online program, scored by the same evaluator as every other program.

\subsubsection{Program sets}
Table~\ref{tab:progsets} lists, per search, the set over which each quantity is taken. The archive oracle ranges over
the whole archive, which is larger than the set any delivery rule chooses from, so comparing a delivery with the
oracle is conservative for the delivery. TEST values are computed with 120~CPU~s per instance; the held-out oracle of
Section~\ref{sec:heldout} uses 10~CPU~s, and the oracle recomputed under that limit is the recorded one in all 36
runs. Self-validation on the five re-implemented RAISE archives uses the same candidate rule as EoH (every tenth generation completed on the pool, 63.4 candidates per run on average).

\begin{table}[ht]
\centering
\caption{Program sets per search on online bin packing (programs per run, mean).}\label{tab:progsets}
\footnotesize
\begin{tabular}{@{}>{\raggedright\arraybackslash}p{2.2cm}>{\raggedright\arraybackslash}p{4.6cm}>{\raggedright\arraybackslash}p{3.6cm}>{\raggedright\arraybackslash}p{4.9cm}@{}}
\toprule
Search & Archive (oracle, held-out oracle) & Own delivery & Candidates of pool delivery and of the portfolio\\
\midrule
EoH & Every distinct population member (44) & Best training score in the final population & Members of every tenth
generation, completed on the pool after the run (27.8)\\
RAISE (re-impl.) & Every distinct population member (115) & Its own rule (Section~\ref{sec:raise}) & Members of every tenth generation, completed on the pool after the run (63.4)\\
Pool-based & Every distinct population member (115) & Its own rule, the pool delivery in nine of ten runs & Programs completed on the pool at a refresh
(59.4)\\
EoH-S & Every distinct member of its sets (158) & Its delivered member & Its final set of ten\\
\bottomrule
\end{tabular}
\end{table}

\subsubsection{Interface, state and clock}
A program is a function of the arriving item and of the remaining capacities of the bins that can hold it. The
evaluator offers one bin per item of the instance, so bins not yet opened appear at full capacity. The delivered
program has the same interface. It keeps the items it has been shown and its active member in a state of its own,
which the evaluator clears at the start of every instance, as for any stateful program; it reads the capacity from its
first call, in which every bin offered is empty. At a checkpoint after $m$ items it packs these items with each
member in turn, from $m$ empty bins, inside the call for the $m$th item, and that item is then placed by the member
chosen. Members are compiled once and shared between replays and live calls, which assumes members that keep no state between calls. \label{sec:interface}A member that runs alone on an instance of $n$ items is offered $n$ empty bins, not $m$, and its scores may read that number, so the replayed count need not be the count of the member's own run after $m$ items. We measured both, under a rule fixed beforehand, for the 41 members of the ten portfolios of the main group on every prefix of TEST that a checkpoint reaches (1{,}400 prefixes, 57{,}400 counts per interface). The two counts are equal in 96.3\% of the cases (95.9 to 96.6\% per checkpoint). All differences come from three archived programs, in three archives, whose counts differ by a median of 1 to 2 bins and at most 13, at counts of about 236 to 249 bins; the other 38 members, BestFit among them, have identical counts. Followed through the checkpoints with either set of counts, the method's rule chooses a different active member in 118 of 14{,}000 decisions (0.8\%). The replay is therefore an evaluation of each member alone on the revealed items under the replay interface: it equals the member's own prefix count for most programs and is close to it for the rest. The shadow copies of the continuous form offer $n$ bins and have no such difference. On the knapsack the replay is of a rescaled problem by construction (Section~\ref{sec:okp}).

The runtime budget is used on bin packing only. The program reads the CPU time of its process from its first call of
an instance, replays included. Before every placement, after any scheduled replay, each time the clock has reached $B$, $2B$
or $3B$ the active member is excluded for the rest of the instance and the remaining member with the fewest bins at
the latest checkpoint with any successful replay takes over. If none of the remaining members has a count there, the lowest index takes over. The budget acts between calls: a slow replay of another member can also bring the
clock past a threshold, and a single call that overruns the remaining limit is not interrupted. It is an empirical
safeguard against slow members, and the bound of 15{,}500 replayed placements counts work, not time. The evaluator
limits each instance by process CPU time (120~s on bin packing and the job shop, 60~s on the knapsack), with a
wall-clock backstop at eight times that limit; an instance that exceeds either counts as failed. All experiments ran
in Python~3.10 with NumPy~2.2 on one 24-core workstation (Intel Core Ultra~9 285K) that also ran other jobs. The
outcomes that depend on CPU time are the 77 TEST instances changed by the budget (Section~\ref{sec:budget}), the
failures of Section~\ref{sec:fusion} and one seed of the fixed-five control on FR2 (Section~\ref{sec:controls}).

\subsubsection{The reference rule}
The reference rule is an input of the construction: a classical rule of the problem, fixed before the portfolio is
built and never chosen on a test-side set. On bin packing it is BestFit, the benchmark's comparison rule,
which normalizes the source objective. On the knapsack it is the Adaptive rule of Section~\ref{sec:tasks}, the
stronger of the two baseline rules we wrote and the one with the better target on the training pool. On the job shop the portfolio has no fixed reference member, and RAISE's published heuristic, the reference rule
best on the pool, forms the fallback with the delivered program (Section~\ref{sec:ojspreplay}). These choices do not follow one criterion: by the job-shop criterion the choice on bin packing would
be Sum-of-Squares, the classical rule with the best pooled target on the training pool, and
Table~VI shows what a Sum-of-Squares member changes. A user needs one rule that is safe across
the distributions of interest; the method does not select it.

\subsection{A Worked Example}\label{sec:worked}

\begin{figure}[ht]
\centering
\includegraphics[width=252pt]{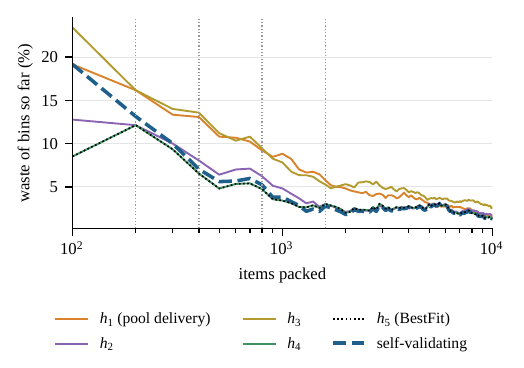}
\caption{A worked example: waste of the bins opened so far while one Normal TEST instance ($n=10{,}000$, $C=200$) is
packed by each member of one portfolio alone and by the self-validating program (dashed). Dotted lines: the
checkpoints after 200 to 1{,}600 items; the first checkpoint, at 100 items, is the left edge. The archive is the one whose pool delivery is worst among the
ten DeepSeek witness-set archives. On this instance $h_4$ decides as BestFit ($h_5$, black dotted), so their curves coincide.}
\label{xfig:trace}
\end{figure}

Fig.~\ref{xfig:trace} illustrates the mechanism on one instance, chosen by a fixed rule: the first Normal TEST instance
with $10{,}000$ items and capacity 200, packed with the portfolio of the archive whose pool delivery is worst. After 100
items, $h_4$ has used the fewest bins and the program switches to it; at the four later checkpoints no member uses
fewer, so it stays.
Packed alone, the members end at 1.54, 1.66, 2.61, 1.30 and 1.30\% waste (the last is BestFit), whereas the self-validating program ends at
1.26\%, against 1.54\% for the pool delivery it starts from. The pool delivery's disadvantage on this distribution
already shows within 100 items.

\subsubsection{Two worked examples of evolved heuristics}\label{sec:qualitative}
Table~\ref{tab:qualitative} compares two programs from the same EoH archive and the five members of the worked-example portfolio. Write $x$ for the current item, $b$ for a bin's remaining capacity before placement and $r=b-x$ for its residual after placement. The formulas omit numerical stabilizers of order $10^{-12}$.

\emph{EoH seed 0 (Fig.~4).} The delivered program first appeared at generation 26. It scores a feasible bin by multiplying a sigmoid factor $5/(1+\exp(6r/b-3))$ by a residual term equal to 1 at exact fit, $(r/x)^{1.5}$ for $0<r<x$, and $1+0.7\ln(1+(r-x)/x)$ for $r\ge x$. It adds $1.4\ln(1+4x/b)$ and subtracts $1.8/(1+r/x)$ for $0<r<x$. Training waste on the Weibull instances was 0.24\%, but TEST waste reached 6.72\%, including 12.19\% on Triangular. The archive oracle combines an exact-fit peak $8\exp(-250(r/x)^2)$ with a residual term damped by $\exp(-1.5r/b)$. For $r\ge x$ this term, before damping, is $0.60+0.40\exp(-4((r-x)/x)^2)$ and peaks at one item's worth of free space. The oracle agreed with BestFit on 81.6\% of the measured placements, against 64.5\% for the delivered program (Table~\ref{tab:oracles}). Its training waste was higher (1.10\%), yet its TEST waste was 1.94\%. The population snapshots contain the oracle in generations 3 through 5 only.

\emph{Witness seed 7 (Fig.~\ref{xfig:trace}).} The pool delivery $h_1$ scores exact fits and residuals near $0.5x$, $x$, $2x$ and $3x$ with five exponential terms. It has the lowest Lognormal waste of the five members (1.02\%). The first greedy addition $h_2$ combines six Gaussian terms with an exact-fit bonus and a residual penalty. It has the lowest overall TEST waste of any single member (1.94\%). The next addition $h_3$ uses only three terms, $1{,}000\,\mathbf{1}_{r=0}+10\,\mathbf{1}_{r\ge x}-20\,\mathbf{1}_{0<r<x}\,r/x$. The last addition $h_4$ scores exact fits highest and otherwise uses $(r+1)^{-1}-0.001b$. For fixed $x$ this decreases with $b$, so $h_4$ and BestFit ($h_5$) make the same placements. On the illustrated Normal instance, the only switch was to $h_4$ at item 100. Across TEST, self-validation gave 1.83\% waste, below each member alone. In the separate timing pass for this example, median CPU time on the 20 timed 10{,}000-item instances was 1.96\,s, compared with 3.21\,s for $h_1$ and 3.96\,s for $h_2$.

\begin{table}[ht]
\centering
\caption{Two worked examples of evolved heuristics: TEST waste (\%) overall and per family, and median CPU seconds per 10{,}000-item TEST instance (20 instances, single process, Python~3.10 with NumPy~2.2). Top: EoH seed 0 delivered program against its discarded archive oracle (Fig.~4). Bottom: the five portfolio members of witness seed 7 (Fig.~\ref{xfig:trace}) and the resulting self-validating program.}\label{tab:qualitative}
\footnotesize
\setlength{\tabcolsep}{4pt}
\begin{tabular}{@{}lccccccc@{}}
\toprule
Program / role & Mean & Unif. & Norm. & Logn. & Expon. & Triang. & CPU (s)\\
\midrule
EoH s0 delivered (gen 26, train 0.24\%) & 6.72 & 7.39 & 9.30 & 1.73 & 2.98 & 12.19 & 2.07\\
EoH s0 archive oracle (gen 3, train 1.10\%) & 1.94 & 2.51 & 3.00 & 1.34 & 0.54 & 2.29 & 1.50\\
\midrule
Witness s7 $h_1$ (pool delivery, item-chain) & 2.73 & 4.24 & 4.91 & 1.02 & 0.71 & 2.77 & 3.21\\
Witness s7 $h_2$ (1st greedy, Gaussian mix) & 1.94 & 2.90 & 3.30 & 1.03 & 0.47 & 1.97 & 3.96\\
Witness s7 $h_3$ (2nd greedy, 3-term rule) & 3.37 & 5.01 & 5.66 & 1.28 & 1.13 & 3.80 & 0.44\\
Witness s7 $h_4$ (3rd greedy, BestFit equiv.) & 2.22 & 2.45 & 2.95 & 2.01 & 0.40 & 3.29 & 0.33\\
Witness s7 $h_5$ (BestFit reference rule) & 2.22 & 2.45 & 2.95 & 2.01 & 0.40 & 3.29 & 0.17\\
Witness s7 self-validation & \textbf{1.83} & 2.43 & 2.96 & 1.18 & 0.40 & 2.19 & 1.96\\
\bottomrule
\end{tabular}
\end{table}

\subsection{Results per Archive on TEST}\label{sec:perarchive}

Table~\ref{tab:svseeds} gives the results per archive. On the DeepSeek witness-set archives, self-validation lies between
1.799 and 1.953\% in every seed, at least 0.17 points below pool delivery, and it closes 72\% of the gap between
pool delivery and the per-instance oracle (84 to 89\% on the DeepSeek EoH, Sonnet~5 witness-set and GPT-6.1 Terra
archives). In the 61 archives of Table~V, self-validation is above its first member once, by 0.004
points, on a Sonnet~5 EoH archive whose pool delivery is already at 1.85\%. Applied to the five re-implemented RAISE archives with the method unchanged, self-validation lowers TEST waste from 4.874\% (own delivery) and 4.207\% (pool delivery) to 1.980\% (paired $p=0.031$ against each; fallback 2.083\%, $p=0.094$; continuous form 1.918\%, $p=0.031$; per-seed SV: 2.10, 1.96, 1.94, 1.98, 1.91\% against pool deliveries 6.95, 2.15, 2.13, 4.06, 5.75\% and oracles 2.20, 2.00, 1.88, 2.22, 2.04\%), bringing five of five below BestFit and four of five below their own archive oracle. In all 36 archives with a measured archive oracle (the head-to-head and replication runs), self-validation is below the oracle, the best single archived program chosen in
hindsight on TEST, in 31 (1.930 against 1.995\% on average), although the oracle program is one of the portfolio's
archived members in only eight; the best archived member of a portfolio wastes 2.063\% on average. The delivered
heuristic is therefore not a selection of one archived program: no such selection can be below the archive oracle.

\begin{table}[ht]
\centering
\caption{Self-validation per archive on TEST (waste \%). Pool: pool delivery, the first portfolio member; Fallback: pool
delivery and BestFit under the same switching rule; SV: self-validation; Ref.: per-instance best portfolio member, as in Table~V (not the archive oracle);
CPU: median CPU seconds per 10{,}000-item TEST instance (20 instances, single process), SV / first member; Published:
EoH's own delivery. Sonnet~5 has three seeds.}\label{tab:svseeds}
\footnotesize
\setlength{\tabcolsep}{3.5pt}
\begin{tabular}{@{}lccccccccccccc@{}}
\toprule
 & \multicolumn{5}{c}{DeepSeek-flash, witness set} & \multicolumn{2}{c}{DeepSeek-flash, EoH} & \multicolumn{2}{c}{Sonnet~5, witness set} & \multicolumn{3}{c}{Sonnet~5, EoH}\\
\cmidrule(lr){2-6}\cmidrule(lr){7-8}\cmidrule(lr){9-10}\cmidrule(l){11-13}
Seed & Pool & Fallback & SV & Ref. & CPU & Pool & SV & Pool & SV & Published & Pool & SV\\
\midrule
0 & 1.99 & 1.83 & 1.82 & 1.64 & 2.30 / 2.41 & 2.09 & 1.97 & 1.91 & 1.83 & 5.97 & 2.36 & 1.86\\
1 & 2.72 & 2.01 & 1.95 & 1.76 & 0.47 / 1.10 & 3.92 & 1.98 & 6.40 & 1.90 & 5.58 & 1.85 & 1.85\\
2 & 2.00 & 1.82 & 1.83 & 1.65 & 1.26 / 1.48 & 2.22 & 2.05 & 1.87 & 1.83 & 5.29 & 1.88 & 1.83\\
3 & 2.48 & 1.95 & 1.86 & 1.65 & 0.98 / 2.05 & 5.34 & 2.01 & -- & -- & -- & -- & --\\
4 & 2.46 & 2.01 & 1.85 & 1.69 & 1.46 / 1.83 & 2.92 & 1.98 & -- & -- & -- & -- & --\\
5 & 2.25 & 1.94 & 1.88 & 1.67 & 2.16 / 2.55 & 4.81 & 2.03 & -- & -- & -- & -- & --\\
6 & 1.98 & 1.83 & 1.80 & 1.64 & 1.25 / 2.86 & 3.09 & 1.90 & -- & -- & -- & -- & --\\
7 & 2.73 & 1.98 & 1.83 & 1.68 & 1.43 / 2.15 & 4.64 & 1.93 & -- & -- & -- & -- & --\\
8 & 2.35 & 1.93 & 1.85 & 1.65 & 3.04 / 5.87 & 2.41 & 1.98 & -- & -- & -- & -- & --\\
9 & 2.17 & 1.89 & 1.84 & 1.68 & 1.53 / 1.47 & 4.89 & 2.10 & -- & -- & -- & -- & --\\
\bottomrule
\end{tabular}
\end{table}

The two-member fallback of pool delivery and BestFit is better than pool delivery alone ($p=0.001$), and self-validation
is better than the fallback in nine of ten seeds (paired $p=0.002$). On the other archive sets, the fallback and
self-validation deliver 2.103 against 1.993\% on the DeepSeek EoH archives, 1.950
against 1.852\% on the Sonnet~5 witness-set archives and 1.897 against 1.846\% on the Sonnet~5 EoH archives. The
two are level on Normal and Uniform items (2.94 and 2.41\% for the fallback, against 2.98 and 2.43\%), and the archived
members help on Lognormal
(1.16 against 1.25\%) and Triangular items (2.28 against 2.58\%). On the DeepSeek witness-set archives, 91\% of TEST
instances switch at the first checkpoint and 22 to 31\% at each later one; the first member is still active at the end in 17\%
and the reference rule in 30\%. On the
DeepSeek EoH archives the first-checkpoint share is 87\%, the later ones 17 to 25\%, and the end shares 14\% and 27\%.

\subsection{Composition with EoH-S}

When self-validation is applied to EoH-S, the candidates are the ten members of each run's final set, and the first
member is EoH-S's delivered program (Table~\ref{tab:esseeds}). On TEST, self-validation improves EoH-S's delivered
heuristic from 2.123 to 1.864\% in 10 of 10 seeds ($p=0.001$). The gain is on Lognormal (1.86 to 1.20\%) and Triangular
items (2.87 to 2.24\%); on Normal and Uniform items the two are level (3.03 against 3.03\%, 2.45 against 2.46\%). With
EoH-S searching on our pool, self-validation delivers 1.829 against 2.431\% ($p=0.001$), and the collapsed seed improves
from 5.32 to 1.82\%. For the witness set searching on EoH-S's instances it improves the delivery from 2.123 to 1.947\%
($p=0.001$). Under self-validation, EoH-S's sets are therefore at least as good a portfolio source as the witness-set
archives.

\begin{table}[ht]
\centering
\caption{Self-validation on EoH-S's final sets, per seed (waste \%). Own: EoH-S's delivered program, the first member;
SV: self-validation with $K=4$; All ten: self-validation with the ten archived members, BestFit and the runtime budget; Ref.:
per-instance best member of the five (the four archived members and BestFit). The last two column pairs are the pool-swap cells D (EoH-S on our pool; first member: EoH-S's delivery) and C
(witness set on EoH-S's instances; first member: pool delivery).}\label{tab:esseeds}
\footnotesize
\setlength{\tabcolsep}{3.5pt}
\begin{tabular}{@{}lcccccccccccc@{}}
\toprule
 & \multicolumn{8}{c}{EoH-S on its 128 instances} & \multicolumn{2}{c}{EoH-S, our pool} & \multicolumn{2}{c}{Witness, EoH-S's pool}\\
\cmidrule(lr){2-9}\cmidrule(lr){10-11}\cmidrule(l){12-13}
 & \multicolumn{4}{c}{TEST} & \multicolumn{2}{c}{FR1} & \multicolumn{2}{c}{FR2} & \multicolumn{2}{c}{TEST} & \multicolumn{2}{c}{TEST}\\
\cmidrule(lr){2-5}\cmidrule(lr){6-7}\cmidrule(lr){8-9}\cmidrule(lr){10-11}\cmidrule(l){12-13}
Seed & Own & SV & Ref. & All ten & Own & SV & Own & SV & Own & SV & Pool & SV\\
\midrule
0 & 2.00 & 1.84 & 1.62 & 1.84 & 2.08 & 1.92 & 1.75 & 1.54 & 1.90 & 1.86 & 2.32 & 1.89\\
1 & 2.10 & 1.91 & 1.68 & 1.89 & 2.18 & 2.03 & 1.79 & 1.65 & 2.91 & 1.82 & 2.17 & 1.99\\
2 & 2.15 & 1.85 & 1.62 & 1.84 & 2.23 & 1.93 & 1.92 & 1.53 & 1.91 & 1.81 & 2.15 & 2.09\\
3 & 2.10 & 1.83 & 1.60 & 1.81 & 2.18 & 1.91 & 1.85 & 1.57 & 5.32 & 1.82 & 2.08 & 1.85\\
4 & 2.14 & 1.83 & 1.60 & 1.82 & 2.23 & 1.92 & 1.91 & 1.51 & 2.35 & 1.84 & 2.16 & 2.00\\
5 & 2.21 & 1.83 & 1.63 & 1.85 & 2.29 & 1.94 & 1.98 & 1.58 & 1.94 & 1.84 & 2.14 & 1.93\\
6 & 2.18 & 1.92 & 1.66 & 1.90 & 2.28 & 1.99 & 1.97 & 1.59 & 2.22 & 1.80 & 1.93 & 1.84\\
7 & 2.06 & 1.90 & 1.67 & 1.89 & 2.16 & 1.98 & 1.82 & 1.59 & 1.92 & 1.80 & 2.09 & 1.97\\
8 & 2.14 & 1.84 & 1.61 & 1.83 & 2.22 & 1.93 & 1.91 & 1.55 & 1.86 & 1.82 & 2.10 & 1.95\\
9 & 2.16 & 1.89 & 1.66 & 1.86 & 2.27 & 1.97 & 1.95 & 1.57 & 1.98 & 1.88 & 2.10 & 1.98\\
\bottomrule
\end{tabular}
\end{table}

\subsection{The Runtime Budget}\label{sec:budget}

The switch compares bins, not time. With all ten members of EoH-S's set in the portfolio and no budget, one seed
switches to a member that packs well but is slow: on long TEST instances it exceeds the 120\,s CPU limit, each such
instance is counted at the evaluator's value for a failed instance, a waste of 1{,}000\%, and the seed averages
71.8\%, a penalized score rather than a measured waste. That member completed all source instances, which are
shorter. The initial run recorded 24 timeouts and 81.9\% penalized waste; the comparison reported here recorded 21 timeouts on the same seed. The four-member portfolio had left it out for its waste, not for its runtime. With the budget of
Section~\mbox{IV-B}, no portfolio fails a TEST instance: the failing seed goes from 71.8 to 1.891\%, and the
budget changes 77 TEST instances, all of them in portfolios built from EoH-S's sets (55 with all ten members, 19 and 3
with four); every other portfolio is unchanged on every instance. With all
ten members, self-validation delivers 1.854\% against EoH-S's 2.123\% (Table~\ref{tab:esseeds}).

\subsection{Development Sets Beyond TEST}

\begin{figure*}[ht]
\centering
\includegraphics[width=\textwidth]{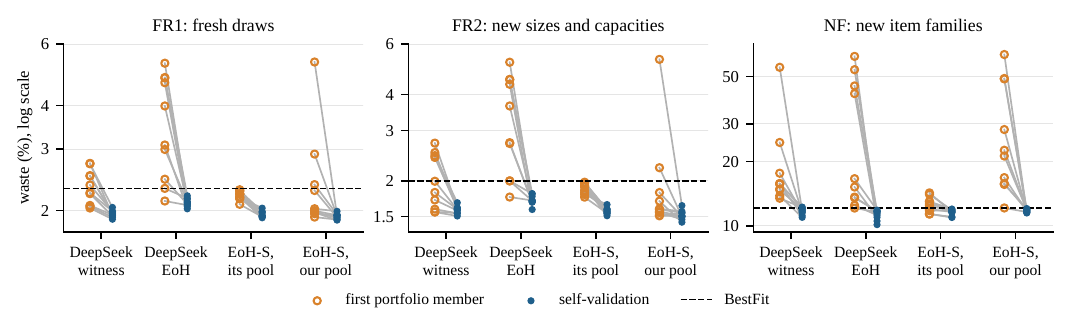}
\caption{Self-validation on FR1, FR2 and NF: per set and archive group, the first portfolio member (pool delivery, or
EoH-S's delivery) joined to the self-validating program, one line per archive (log scale; dashed: BestFit on that
set).}
\label{xfig:later}
\end{figure*}

Table~\ref{tab:fresh} gives the means of self-validation and the baselines on TEST and on the later sets that were in
view when the method was fixed, including the drift set ND, and Fig.~\ref{xfig:later} shows FR1, FR2 and NF per archive. For the
method as presented these values are descriptive (Section~\ref{sec:history}); the confirmation sets are in
Table~\ref{tab:confirm}.

\begin{table*}[ht]
\centering
\caption{Self-validation and baselines on TEST and the development sets (waste \%, mean over ten archives). FR1: 300 fresh draws of the
TEST grid; FR2: 120 instances on a new grid of sizes and capacities; NF: 120 instances of two new item
families; ND: 60 instances whose item sizes drift within the instance. First: the archive's first portfolio member (pool
delivery, or EoH-S's delivery). SV: self-validation. Fallback: the first member and BestFit under the same rule. Classical
portfolio: BestFit, FirstFit and WorstFit under the same rule. On TEST, First and SV equal the Pool (EoH-S rows: Own) and Self-val.\ columns of the main text's
Table~V.}\label{tab:fresh}
\footnotesize
\setlength{\tabcolsep}{3.5pt}
\begin{tabular}{@{}lccccccccccccc@{}}
\toprule
 & & & Classical & \multicolumn{3}{c}{DeepSeek witness} & \multicolumn{2}{c}{EoH-S, its pool} & \multicolumn{2}{c}{DeepSeek EoH} & \multicolumn{2}{c}{EoH-S, our pool}\\
\cmidrule(lr){5-7}\cmidrule(lr){8-9}\cmidrule(lr){10-11}\cmidrule(l){12-13}
Set & BestFit & Sum-of-Squares & portfolio & First & Fallback & SV & First & SV & First & SV & First & SV\\
\midrule
TEST & 2.22 & 3.21 & 2.22 & 2.31 & 1.92 & 1.85 & 2.12 & 1.86 & 3.63 & 1.99 & 2.43 & 1.83\\
FR1 & 2.31 & 3.24 & 2.31 & 2.35 & 2.03 & 1.96 & 2.21 & 1.95 & 3.65 & 2.11 & 2.47 & 1.92\\
FR2 & 2.00 & 2.97 & 2.00 & 2.03 & 1.68 & 1.58 & 1.89 & 1.57 & 3.34 & 1.71 & 2.04 & 1.52\\
NF & 12.11 & 12.29 & 12.14 & 20.15 & 12.12 & 11.73 & 12.59 & 11.60 & 28.61 & 11.29 & 29.33 & 11.76\\
ND & 15.37 & 13.83 & 15.40 & 12.80 & 13.63 & 12.70 & 14.89 & 11.58 & 13.73 & 12.65 & 10.86 & 11.86\\
\bottomrule
\end{tabular}
\end{table*}

Table~\ref{tab:laterseeds} gives the results per archive on these sets. Against pool delivery, self-validation
delivers 1.955 against 2.348\% on FR1 ($p=0.001$) and 1.584 against 2.031\% on FR2 ($p=0.001$), below BestFit and
below its pool delivery in every
seed of both sets. Against the fallback it is lower by 0.073 points on FR1 ($p=0.001$) and by 0.094 on FR2
($p=0.009$), and it
improves EoH-S's delivery by 0.264 on FR1 and 0.318 on FR2 ($p=0.001$ each).

\begin{table}[ht]
\centering
\caption{Self-validation on the development sets, per DeepSeek-flash witness-set archive (waste \%). Pool: pool delivery;
Fallback: pool delivery and BestFit under the same rule; SV: self-validation. BestFit wastes 2.31\% on FR1, 2.00\% on
FR2, 12.11\% on NF and 15.37\% on ND.}\label{tab:laterseeds}
\footnotesize
\setlength{\tabcolsep}{4pt}
\begin{tabular}{@{}lcccccccccc@{}}
\toprule
 & \multicolumn{3}{c}{FR1} & \multicolumn{3}{c}{FR2} & \multicolumn{2}{c}{NF} & \multicolumn{2}{c}{ND}\\
\cmidrule(lr){2-4}\cmidrule(lr){5-7}\cmidrule(lr){8-9}\cmidrule(l){10-11}
Seed & Pool & Fallback & SV & Pool & Fallback & SV & Pool & SV & Pool & SV\\
\midrule
0 & 2.05 & 1.93 & 1.91 & 1.56 & 1.53 & 1.54 & 17.64 & 11.53 & 12.25 & 12.46\\
1 & 2.72 & 2.13 & 2.04 & 2.45 & 1.81 & 1.68 & 13.83 & 10.96 & 15.60 & 14.18\\
2 & 2.07 & 1.94 & 1.94 & 1.59 & 1.52 & 1.54 & 14.88 & 11.85 & 14.35 & 11.58\\
3 & 2.51 & 2.05 & 1.96 & 2.51 & 1.78 & 1.60 & 15.71 & 12.24 & 13.47 & 13.22\\
4 & 2.52 & 2.12 & 1.97 & 2.41 & 1.87 & 1.60 & 13.47 & 12.17 & 14.97 & 14.93\\
5 & 2.25 & 2.04 & 1.99 & 1.72 & 1.69 & 1.57 & 55.18 & 11.73 & 5.80 & 8.60\\
6 & 2.03 & 1.93 & 1.89 & 1.56 & 1.52 & 1.51 & 15.78 & 12.09 & 12.90 & 12.46\\
7 & 2.73 & 2.09 & 1.94 & 2.71 & 1.81 & 1.61 & 15.74 & 11.17 & 13.79 & 13.11\\
8 & 2.37 & 2.08 & 1.99 & 1.82 & 1.61 & 1.59 & 24.56 & 11.61 & 9.75 & 12.12\\
9 & 2.23 & 1.96 & 1.93 & 1.99 & 1.65 & 1.59 & 14.75 & 11.96 & 15.06 & 14.38\\
\bottomrule
\end{tabular}
\end{table}

\subsection{Two Further Pool-Based Archives}\label{sec:extra}

Two further witness-set searches were run a week after the first ten, alongside the selection controls
(Section~\ref{sec:controls}); pool delivery gives 1.86 and 6.20\% on TEST. The ten-archive analyses were specified
before these two existed, and self-validation was later applied to them unchanged: their portfolios were built exactly
as for the first ten. Table~\ref{tab:extra} gives every set. On seed 10, whose pool delivery is lower than that of any of the first ten, self-validation costs 0.01 points on TEST and 0.01--0.03 on the fresh sets, and it lowers that
delivery's 46.9\% on NF to 11.4\%; under drift (ND) it is worse (7.9 against 5.0\%). On seed 11, whose pool
delivery collapses, it repairs the delivery on every set (6.20 to 2.02\% on TEST). Over all twelve archives,
self-validation lowers waste from 2.60 to 1.87\% on TEST ($p=0.0005$), from 2.63 to 1.97\% on FR1 ($p=0.0005$), from 2.31
to 1.59\% on FR2 ($p=0.0005$) and from 22.0 to 11.7\% on NF ($p=0.0002$); it beats the fallback on TEST and both
fresh sets ($p\le 0.0022$) and is below BestFit in 12 of 12 archives on TEST. Under drift the twelve archives are level
with pool delivery (12.36 against 12.40\%, $p=0.48$). Over the twelve archives, the continuous form remains better than the checkpoint form on TEST, both fresh sets and NF ($p\le 0.001$). Under drift the continuous form is the worse of the two. On ND it gives 14.779\% on the ten main archives against 12.704\% for the checkpoint form (2.075 points higher, in nine of ten archives, $p=0.002$; specified before the run, no instance failed), above pool delivery (12.796\%) and below BestFit (15.372\%) in every archive; on seeds 10 and 11 it is worse on both (14.61 versus 7.87\% and 14.81 versus 13.47\%).

\begin{table}[ht]
\centering
\caption{The two further pool-based archives (seeds 10 and 11; waste \%) and the means over all twelve. Pool: pool
delivery; SV: self-validation; Fb.: the BestFit fallback; Cont.: the continuous form; $p$: paired one-sided over the
twelve archives, that self-validation is better than pool delivery and than the fallback.}\label{tab:extra}
\footnotesize
\setlength{\tabcolsep}{3pt}
\begin{tabular}{@{}lcccccccccccccc@{}}
\toprule
 & \multicolumn{4}{c}{Seed 10} & \multicolumn{4}{c}{Seed 11} & \multicolumn{4}{c}{Twelve archives} & \multicolumn{2}{c}{$p$}\\
\cmidrule(lr){2-5}\cmidrule(lr){6-9}\cmidrule(lr){10-13}\cmidrule(l){14-15}
Set & Pool & SV & Fb. & Cont. & Pool & SV & Fb. & Cont. & Pool & SV & Fb. & Cont. & Pool & Fb.\\
\midrule
TEST & 1.86 & 1.87 & 1.89 & 1.80 & 6.20 & 2.02 & 2.16 & 1.91 & 2.60 & 1.87 & 1.94 & 1.82 & 0.0005 & 0.0005\\
FR1 & 1.93 & 1.96 & 1.98 & 1.92 & 6.14 & 2.12 & 2.26 & 2.02 & 2.63 & 1.97 & 2.04 & 1.93 & 0.0005 & 0.0002\\
FR2 & 1.60 & 1.61 & 1.65 & 1.56 & 5.78 & 1.69 & 1.81 & 1.60 & 2.31 & 1.59 & 1.69 & 1.53 & 0.0005 & 0.0022\\
NF & 46.89 & 11.42 & 11.56 & 11.42 & 16.10 & 11.22 & 11.64 & 11.21 & 22.04 & 11.66 & 12.04 & 11.62 & 0.0002 & 0.0002\\
ND & 4.98 & 7.87 & 8.31 & 14.61 & 15.82 & 13.47 & 14.65 & 14.81 & 12.40 & 12.36 & 13.27 & -- & 0.4783 & 0.0007\\
\bottomrule
\end{tabular}
\end{table}

\subsection{New Item Families and Drift}\label{sec:newfam}

New families were chosen to differ from the TEST families and the source generator, each at an empirical
Kolmogorov--Smirnov statistic of at least 0.10 from both. Of the candidates, a heavy-tailed Pareto family (nearest source
distribution 0.12--0.16) and a narrow band of middle-sized items, $0.30C$ to $0.45C$ (0.16--0.18), met this condition;
log-uniform (0.07--0.10), half-normal (0.07--0.08) and reflected exponential (0.01--0.04) did not. NF has 120 instances
of the two families; ND has 60 instances whose item sizes drift upward within each instance.

On NF, the gain over pool delivery (11.733\% against 20.153\%, all ten seeds, $p=0.001$) comes from the middle band,
where pool delivery wastes 38.8\% and self-validation 22.3\%. On EoH-S's sets, self-validation improves EoH-S's delivery
from 12.593 to 11.595\% ($p=0.002$). Against the fallback, waste is 0.390 points lower ($p=0.001$). Under
drift, self-validation is level with pool delivery (12.704 against 12.796\%, $p=0.43$; three of ten seeds worse by more than 0.10),
because the early items misrepresent the later ones; it stays below the fallback (13.628\%) and below BestFit there.
On the other archive groups under drift it is lower than its first member on EoH-S's archives (11.58 against
14.89\%) and on EoH's (12.65 against 13.73\%), and higher on EoH-S's archives with our pool (11.86 against
10.86\%).

With a Holm correction over the nine comparisons on FR1, FR2 and NF (against pool delivery, the fallback and EoH-S's
delivery), all nine remain significant (adjusted $p=0.009$ each), and over the twelve comparisons including
TEST, all 12 remain significant; as stated above, these comparisons are descriptive for the method as presented.

\subsection{Classical Rules and Alternatives with the Same Information}\label{sec:classical}

FirstFit, WorstFit (the fitting open bin with the most remaining capacity) and Sum-of-Squares~\cite{sumofsquares} are run as single rules,
and the classical portfolio consists of BestFit, FirstFit and WorstFit under the self-validation rule
(Table~\ref{tab:classical}). Inside a switch portfolio, Sum-of-Squares keeps the gap histogram of the actual packing and
a fresh one for each prefix simulation; with Sum-of-Squares as its only member, the program reproduces standalone
Sum-of-Squares on every TEST instance. Per family on TEST (Uniform, Normal, Lognormal, Exponential, Triangular), BestFit
with Sum-of-Squares and FirstFit under the switch wastes 2.45, 2.95, 1.10, 0.38 and 3.06\%: with five checkpoints the
switch moves to Sum-of-Squares on the families where that rule is strong. Self-validation with Sum-of-Squares as a
further fixed member wastes 2.43, 2.98, 1.04, 0.39 and
2.28\%.

\begin{table}[ht]
\centering
\caption{Self-validation (DeepSeek witness-set archives) and classical rules (waste \%).}\label{tab:classical}
\footnotesize
\begin{tabular}{@{}lcccccc@{}}
\toprule
Set & Self-validation & BestFit & FirstFit & WorstFit & Sum-of-Squares & Classical portfolio\\
\midrule
TEST & 1.852 & 2.220 & 2.937 & 14.429 & 3.210 & 2.223\\
FR1 & 1.955 & 2.314 & 3.021 & 14.447 & 3.242 & 2.314\\
FR2 & 1.584 & 2.000 & 2.604 & 14.272 & 2.973 & 2.000\\
NF & 11.733 & 12.114 & 12.125 & 13.102 & 12.289 & 12.137\\
ND & 12.704 & 15.372 & 15.831 & 21.513 & 13.833 & 15.397\\
\bottomrule
\end{tabular}
\end{table}

\begin{figure*}[ht]
\centering
\includegraphics[width=\textwidth]{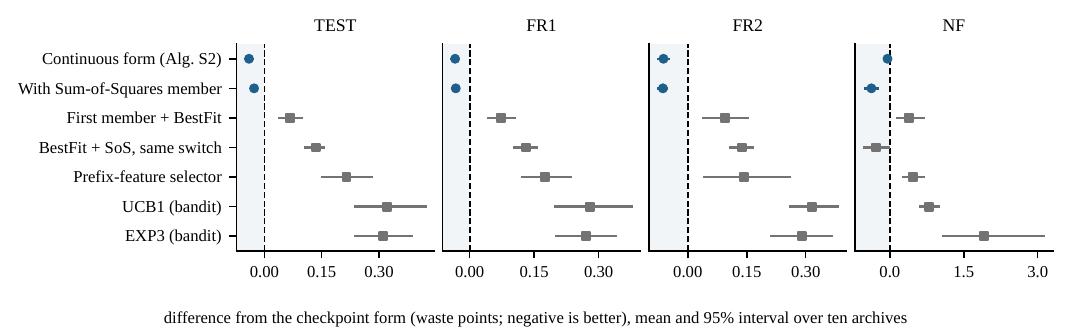}
\caption{Self-validation against the alternatives of Table~VI: per set, the mean paired difference from
the checkpoint form over the ten DeepSeek archives, with its 95\% percentile bootstrap interval (negative, shaded:
better than the checkpoint form). Blue: forms of self-validation; gray: alternatives. A classical program has one value per set, so
its interval reflects the spread of the checkpoint form over the archives. The NF panel has a scale ten times wider than the others.}
\label{xfig:alternatives}
\end{figure*}

Fig.~\ref{xfig:alternatives} shows the paired differences of the alternatives from the checkpoint form with their
intervals.

The prefix-feature selector uses the mean, standard deviation, skewness, the 10th, 50th and 90th percentiles and the
share above one half of the first 400 item sizes, divided by the capacity and standardized on the 64 source instances.
Its label is the member with the lowest waste on the whole source instance, and a three-nearest-neighbor vote (ties:
the nearest neighbor) picks the member for the rest of the instance. Per family on TEST it wastes 2.91, 3.53, 1.14,
0.57 and 2.18\%.

To test a stronger learned selector with matched decision opportunities, we trained a multi-output Random Forest regressor (100 trees, max depth 8, min leaf 3) per archive on 1{,}008 source instances (168 per each of the six source groups under the KS $\ge 0.10$ guard, fresh seed 902300) using 14 prefix features (mean, standard deviation, skewness, excess kurtosis, 5th/10th/25th/50th/75th/90th/95th percentiles of $x/C$, shares above $0.5$ and in $(1/3,1/2]$, and $\log_{10} C$), predicting each member's full-instance waste and carrying the same 30\,s runtime budget: RF-400 predicts once at 400 items and RF-5ck re-predicts at all five checkpoints (Table~\ref{tab:rf}). On the original grid (TEST and FR5), RF-5ck gives similar mean waste to self-validation (TEST 1.841 against 1.852\%, $p=0.746$; FR5 1.877 against 1.876\%, $p=0.452$). On new capacities and lengths (FR6) RF-5ck begins to trail (1.650 against 1.592\%, raw $p=0.017$, Holm $p=0.066$). On NF3 both selectors have higher mean waste than BestFit and self-validation (RF-400 12.421\%, RF-5ck 12.087\%, self-validation 11.672\%, Holm $p=0.006$ and $0.015$, respectively, against self-validation). On NF4 we evaluated RF-5ck alone (5.294\% against 4.885\%, $p=0.002$).

\begin{table}[ht]
\centering
\caption{Stronger learned feature selector (1{,}008 source instances, 14 prefix features, multi-output Random Forest) against self-validation on the ten DeepSeek witness-set archives (waste \%; no instance failed). Holm $p$ adjusts over the six primary comparisons on FR5, FR6 and NF3; TEST and NF4 are unadjusted.}\label{tab:rf}
\footnotesize
\begin{tabular}{@{}lcccccc@{}}
\toprule
Set & BestFit & Self-val. & RF-400 & $p$ (Holm) & RF-5ck & $p$ (Holm)\\
\midrule
TEST & 2.220 & 1.852 & 1.887 & 0.053 (--) & 1.841 & 0.746 (--)\\
FR5 & 2.256 & 1.876 & 1.917 & 0.029 (0.088) & 1.877 & 0.452 (0.452)\\
FR6 & 1.993 & 1.592 & 1.630 & 0.167 (0.334) & 1.650 & 0.017 (0.066)\\
NF3 & 12.078 & 11.672 & 12.421 & 0.001 (0.006) & 12.087 & 0.003 (0.015)\\
NF4 & 5.153 & 4.885 & -- & -- & 5.294 & 0.002 (--)\\
\bottomrule
\end{tabular}
\end{table}

Adding to each portfolio, beside BestFit, the classical rule with the best pooled target on the training pool (Sum-of-Squares, 0.68\% on
the Weibull pool) gives 1.825\% on TEST and 1.923, 1.520 and 11.359\% on FR1, FR2 and NF, against self-validation's
1.852, 1.955, 1.584 and 11.733\%. The differences on TEST and FR1 are within the margin of 0.05 points; we keep the
single reference rule, because the choice of a second rule would be made on these sets.

\subsection{Standard Online-Learning Rules}\label{sec:online}

Algorithm~\ref{xalg:cont} states the continuous form of Section~\mbox{IV-B}5; with Hedge or
follow-the-leader it is the full-information rule of this section.

\begin{algorithm}[ht]
\caption{The continuous form}\label{xalg:cont}
\begin{algorithmic}[1]
\Require portfolio $h_1,\dots,h_{K+1}$; segment length $L$; rate $\eta$; CPU budget $B$
\State $a\gets 1$, $j\gets 1$; for $k=1,\dots,K+1$: copy $S_k\gets$ empty, $u_k\gets 0$
\For{each arriving item $x$, the $m$-th}
  \If{copies are updated and $(m-1)\bmod L=0$} draw $a$ among the members not excluded, member $k$ with probability $\propto e^{-\eta u_k}$
  (if all copies failed, keep $a$; $\eta=\infty$: the fewest bins, ties keep $a$; at $m=1$ the counts are equal, so a finite $\eta$ draws uniformly) \EndIf
  \While{$j\le 3$ and elapsed process CPU time $\ge jB$} $j\gets j+1$; exclude $h_a$; $a\gets$ the remaining member with the
  fewest $u_k$, preferring a surviving copy; stop updating the copies and drawing \EndWhile
  \For{$k=1,\dots,K+1$ not excluded, while the copies are updated} update $S_k$ and $u_k$ with $h_k(x)$; omit a failed copy from future draws and updates \EndFor
  \State place $x$ in the feasible bin that $h_a$ scores highest
\EndFor
\end{algorithmic}
\end{algorithm}

Each rule is an ordinary online program over the same five members in the same order (Table~\ref{tab:online}). The
stream is cut into segments of $L$ items. Scheduled choices occur at segment boundaries. The loss of a segment,
observed live, is $\ell = 100(\Delta B - \Delta V/C)/L$, the bins opened during the segment minus the segment's item
volume in bins, per 100 items. UCB1~\cite{auer2002finite} plays each member once and then the member that minimizes its
mean loss minus $c\sqrt{2\ln s/n_j}$, with $s$ the segments completed and $n_j$ those played by member $j$.
EXP3~\cite{auer2002nonstochastic} draws member $j$ with probability $(1-\gamma)e^{-\eta\hat L_j}/\sum_i e^{-\eta\hat L_i}
+ \gamma/(K+1)$ and adds $\ell/p_a$ to the estimate $\hat L_a$ of the member $a$ it played. Hedge~\cite{freund1997} runs every
member on its own copy of the instance from the first item and, before the first item and at every boundary, draws
member $j$ with probability proportional to $e^{-\eta u_j}$, with $u_j$ the bins of member $j$'s copy so far; $\eta=\infty$ is follow-the-leader. EXP3 and finite-rate Hedge reset the generator to seed 0 on each instance, giving the same first draw ($h_4$) for five members. Their comparisons condition on this random stream. The selected follow-the-leader rule has no random draws. The runtime budget is that of self-validation: at each 30\,s of CPU time
the active member is excluded and the best remaining member by the rule's own statistic continues, and learning stops at
the first trigger. With a single member each rule packs exactly as that member does, and each copy in Hedge opens
exactly the member's own bins.

The grids are $L\in\{50,100,200\}$ for every rule, $c\in\{0.25,0.5,1,2,4\}$ for UCB1,
$\eta\in\{0.03,0.1,0.3,1\}\times\gamma\in\{0.05,0.2\}$ for EXP3 and $\eta\in\{0.1,0.3,1,3,\infty\}$ for Hedge. Each rule's grid point was chosen by the source objective (7) of the delivered program, averaged over
the ten archives: UCB1 $L=200$, $c=4$ (0.824); EXP3 $L=200$, $\eta=0.03$,
$\gamma=0.2$ (0.799); Hedge $L=100$, $\eta=\infty$ (0.727), that is, follow-the-leader. Every Hedge grid point lies
between 0.727 and 0.797, so the full-information result does not hinge on the tuning; no bandit grid point is below 0.799.

Per family on TEST (Uniform, Normal, Lognormal, Exponential, Triangular): self-validation 2.43, 2.98, 1.16, 0.41, 2.28;
UCB1 3.09, 3.69, 1.28, 0.36, 2.45; EXP3 3.11, 3.75, 1.24, 0.36, 2.36; Hedge 2.43, 2.98, 1.07, 0.39, 2.18. Hedge per
archive on TEST: 1.79, 1.88, 1.79, 1.81, 1.82, 1.83, 1.78, 1.82, 1.80, 1.80. No rule fails an instance.

On a 10{,}000-item instance with $K=4$, self-validation replays 15{,}500 items and the continuous form places 50{,}000 in
its shadow copies. Timed in one process on the
same 20 TEST instances as Table~\ref{tab:svseeds}, the continuous form needs a median of 5.1 times the CPU time of the
checkpoint form (4.3 to 11 times over the ten archives); the continuous form updates every shadow copy until a CPU-budget trigger. For the programs timed in both passes, the across-archive medians were 3 to 8\% higher in this
pass than in that of Table~\ref{tab:svseeds}, so only ratios within a pass are compared.

\begin{table}[ht]
\centering
\caption{Standard online-learning rules over the self-validation portfolio, each tuned on the source instances
(DeepSeek witness-set archives, mean waste \%). Last column: archives in which Hedge is below self-validation.}\label{tab:online}
\footnotesize
\begin{tabular}{@{}lccccc@{}}
\toprule
Set & Self-validation & UCB1 & EXP3 & Hedge & Hedge lower\\
\midrule
TEST & 1.852 & 2.174 & 2.164 & 1.812 & 10/10\\
FR1 & 1.955 & 2.236 & 2.227 & 1.921 & 10/10\\
FR2 & 1.584 & 1.900 & 1.873 & 1.522 & 10/10\\
NF & 11.733 & 12.532 & 13.648 & 11.684 & 10/10\\
\bottomrule
\end{tabular}
\end{table}

Table~\ref{tab:contgroups} applies the continuous form, with the same rule and settings, to the saved portfolio of every
archive group of Table~V on TEST. It is lower than the checkpoint form in every group, by 0.03 to 0.06
points, and in every archive of seven of the nine groups (nine of ten archives in the two EoH-S groups). On FR1, FR2 and NF
it is lower than the checkpoint form for the DeepSeek EoH archives on each set (by 0.03 to 0.09 points); for the two
EoH-S groups it is lower on FR1 and within 0.05 points of the checkpoint form on FR2 and NF.

\begin{table}[ht]
\centering
\caption{The continuous form on every archive group of Table~V (TEST, mean waste \%). Difference:
continuous minus checkpoint form, with its 95\% percentile bootstrap interval over archives; $p$: exact paired
one-sided test that the continuous form is lower (groups with five or ten archives); last column: archives in which it is
lower.}\label{tab:contgroups}
\footnotesize
\begin{tabular}{@{}lcccccc@{}}
\toprule
Archives & Checkpoint & Continuous & Difference & 95\% interval & $p$ & Lower\\
\midrule
DeepSeek witness (10) & 1.852 & 1.812 & $-0.040$ & $[-0.05, -0.03]$ & 0.001 & 10/10\\
DeepSeek EoH (10) & 1.993 & 1.939 & $-0.053$ & $[-0.07, -0.04]$ & 0.001 & 10/10\\
DeepSeek RAISE (5) & 1.980 & 1.918 & $-0.062$ & $[-0.08, -0.04]$ & 0.031 & 5/5\\
Sonnet~5 witness (3) & 1.852 & 1.802 & $-0.050$ & -- & -- & 3/3\\
Sonnet~5 EoH (3) & 1.846 & 1.817 & $-0.029$ & -- & -- & 3/3\\
GPT-6.1 witness (5) & 1.976 & 1.917 & $-0.059$ & $[-0.06, -0.05]$ & 0.031 & 5/5\\
GPT-6.1 EoH (5) & 2.004 & 1.946 & $-0.058$ & $[-0.07, -0.04]$ & 0.031 & 5/5\\
EoH-S, its pool (10) & 1.864 & 1.820 & $-0.043$ & $[-0.06, -0.02]$ & 0.003 & 9/10\\
EoH-S, our pool (10) & 1.829 & 1.795 & $-0.034$ & $[-0.05, -0.02]$ & 0.002 & 9/10\\
\bottomrule
\end{tabular}
\end{table}

\subsection{Size of the Constants of Proposition~2}\label{sec:prop2}

On the 64 source instances, for the ten DeepSeek witness-set portfolios (640 cases, no TEST instance), we set each rate $r_k$ to the member's standalone bin count divided by $n$. We compute $|$bins opened $-\ell r_k|$ for each member on each replayed prefix using $\ell$ empty bins and on each live segment from its inherited configuration. A new segment starts immediately before placement of the checkpoint item. At each length, the sampled envelope takes the maximum deviation observed at that length or shorter. With the checkpoints each instance
reaches ($m_c=800$ and $c=4$ on 1{,}000-item instances, $m_c=1{,}600$ and $c=5$ on longer ones), the bound holds in
all 640 cases but is loose: its median is 16.1 waste points, against a median realized loss $b_{\mathrm{SV}}-\min_k b_k$
of 0.15 points. The first term, the price of packing with the early members, has a median of 0.95 points; the second,
the price of estimating the rates on $m_c$ items, 4.4; and the third 8.8. The bound thus describes how the loss depends on
the checkpoints, not its size. The envelope is a sampled diagnostic of the constants on the segments and states listed,
not a verification of the assumption over every segment and reachable configuration.

\subsection{Ablations, Sensitivity and Runtime}\label{sec:ablationtime}

The ablations of Table~IX replace one design choice at a time, and the nearest source distribution to
any TEST family lies at Kolmogorov--Smirnov distance 0.109 (Table~\ref{tab:ks}). \label{sec:noguard}The guard that keeps the generated source families
at distance at least 0.10 reads the definitions of the TEST families, so we also built the source set without it, under a rule
fixed before any program was run on the new instances. Each of the five suites is drawn again from its seed and its
first eight distributions are kept. Of the 40 generated instances, 20 are then new, and 9 come from distributions
closer than 0.10 to a TEST family (four beta, three gamma, one Weibull and one bimodal; the nearest at 0.045). On this
set the portfolio of every archive is rebuilt and the schedule is selected again, by the rules of the method. All ten
portfolios change, in 17 of their 30 greedily added members (the ten first members are fixed), and the same five checkpoints are selected.
Table~\ref{tab:noguard} compares the heuristics delivered this way with the method's. They differ by at most 0.01
points on TEST, FR5 and FR6. On NF3 the variant is 0.05 points higher ($p=0.18$ that it is worse) and below BestFit in
seven archives, against eight for the method. No instance failed. The rule fixed beforehand reads a difference within
0.03 points on TEST as no measurable effect of the guard; on no later set is the variant worse by more than 0.05
points with $p<0.05$. These comparisons detect no dependence on the guard; with ten archives they do not establish equivalence.

\begin{table}[ht]
\centering
\caption{Self-validation with the generated source families drawn without the distance guard, the portfolios and the
schedule rebuilt on them (waste \%, mean over the ten DeepSeek archives). Diff.: variant minus method; $p$: paired
one-sided, that the variant is worse; Lower: archives in which the variant is lower than the method.}\label{tab:noguard}
\footnotesize
\begin{tabular}{@{}lccccccc@{}}
\toprule
Set & BestFit & Method & No guard & Diff. & $p$ & Lower & $<$BestFit\\
\midrule
TEST & 2.220 & 1.852 & 1.852 & $-0.001$ & 0.520 & 3/10 & 10/10\\
FR5 & 2.256 & 1.876 & 1.875 & $-0.001$ & 0.562 & 5/10 & 10/10\\
FR6 & 1.993 & 1.592 & 1.583 & $-0.008$ & 0.797 & 6/10 & 10/10\\
NF3 & 12.078 & 11.672 & 11.725 & $+0.053$ & 0.176 & 3/10 & 7/10\\
\bottomrule
\end{tabular}
\end{table}

The switch accuracy, the share of TEST
instances whose final active member is the per-instance best (with its mean regret in points), is 0.765 (0.037) on
Uniform, 0.715 (0.050) on Normal, 0.448 (0.164) on Lognormal, 0.502 (0.062) on Exponential and 0.475 (0.211) on Triangular
items. The sensitivity variants (Table~\ref{tab:sens}, Fig.~\ref{xfig:sensitivity}) vary one factor at a time around the default, with the
reference rule as a member in each, and larger portfolios extend the saved
one along the same greedy sequence. Every variant stays below BestFit in every archive. The number of archived
members matters little beyond three; the schedule matters when it stops early: with a single checkpoint at 100 items
or two at 100 and 400 the mean is 0.24 and 0.16 points above the default, and a sixth checkpoint at 3{,}200 items
changes it by 0.01. The $\{100,400,1600\}$ schedule tied the default to three decimals on TEST with 2,100 replayed items per member instead of 3,100. The schedule was chosen on the source instances (Section~\ref{sec:history}), not on this table. The median CPU time per 10{,}000-item TEST instance is given per archive in Table~\ref{tab:svseeds};
BestFit needs 0.15\,s.

\begin{figure}[ht]
\centering
\includegraphics[width=252pt]{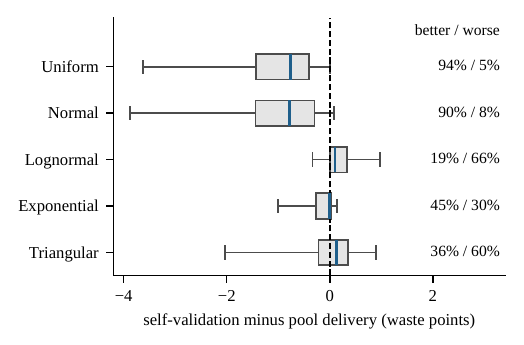}
\caption{Per-instance difference between self-validation and pool delivery on TEST, per family, over the 300 instances
of each of the ten DeepSeek witness-set archives (boxes: quartiles and median; whiskers: 5th and 95th percentiles),
with the shares of pairs on which self-validation wastes less and more.}
\label{xfig:perinst}
\end{figure}

\begin{figure}[ht]
\centering
\includegraphics[width=252pt]{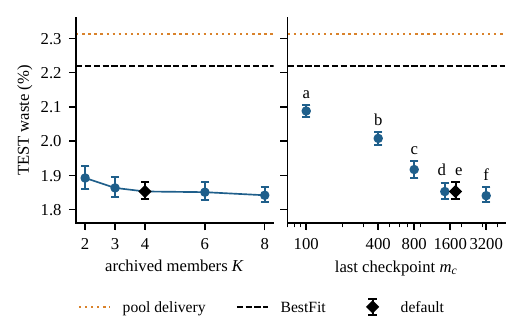}
\caption{Sensitivity of self-validation on the ten DeepSeek archives (the values of Table~\ref{tab:sens}): mean TEST waste against the number of archived
members $K$ (left; default schedule) and against the last checkpoint $m_c$ (right; $K=4$; schedules \{100\},
\{100, 400\}, \{100, 200, 400, 800\}, \{100, 400, 1600\}, the default and the default extended to 3{,}200,
marked a--f), with 95\% bootstrap intervals over the archives. The reference rule is a member in every variant.}
\label{xfig:sensitivity}
\end{figure}

Table~\ref{tab:familysupp} compares each TEST family with the classical rules. Self-validation is below BestFit on
Uniform, Lognormal and Triangular items and on average, and within 0.03 points of it on Normal and Exponential items; Sum-of-Squares is best on Lognormal and Exponential items and worst on
average. Fig.~\ref{xfig:perinst} shows the same comparison per instance, against pool delivery. On Uniform and
Normal items self-validation wastes less on 90--94\% of the 600 instance--archive pairs each, by a median of 0.8
points and by more than 3.6 points on the 5\% where the gain is largest. On Lognormal and Triangular items, where the
members are close, it wastes more on 60--66\% of the pairs, by a median of 0.1 points; on Exponential items
the median difference is zero. Summed over all 3{,}000 pairs, the reductions are 5.6 times the increases.

\begin{table}[ht]
\centering
\caption{Per-family TEST waste (\%) of the classical rules, pool delivery and self-validation on the ten DeepSeek
witness-set archives, with the switch's accuracy.}\label{tab:familysupp}
\footnotesize
\begin{tabular}{@{}lcccccc@{}}
\toprule
 & Uniform & Normal & Lognormal & Exponential & Triangular & Mean\\
\midrule
BestFit & 2.45 & 2.95 & 2.01 & 0.40 & 3.29 & 2.22\\
Sum-of-Squares & 5.37 & 6.10 & 0.75 & 0.36 & 3.47 & 3.21\\
Pool delivery & 3.56 & 4.07 & 0.99 & 0.58 & 2.37 & 2.31\\
Self-validation & 2.43 & 2.98 & 1.16 & 0.41 & 2.28 & 1.85\\
\midrule
Switch on best (\%) & 76 & 72 & 45 & 50 & 48 & --\\
Switch regret (pts.) & 0.04 & 0.05 & 0.16 & 0.06 & 0.21 & --\\
\bottomrule
\end{tabular}
\end{table}

\begin{table}[ht]
\centering
\caption{Minimum Kolmogorov--Smirnov distance of each source family's drawn distributions to each TEST family.}\label{tab:ks}
\footnotesize
\begin{tabular}{@{}lccccc@{}}
\toprule
Source family & Uniform & Normal & Lognormal & Exponential & Triangular\\
\midrule
Weibull & 0.27 & 0.15 & 0.23 & 0.35 & 0.29\\
Gamma & 0.28 & 0.30 & 0.14 & 0.21 & 0.16\\
Beta & 0.20 & 0.11 & 0.27 & 0.23 & 0.14\\
Bimodal & 0.30 & 0.20 & 0.13 & 0.20 & 0.15\\
Few sizes & 0.35 & 0.36 & 0.37 & 0.47 & 0.32\\
\bottomrule
\end{tabular}
\end{table}

\begin{table}[ht]
\centering
\caption{Sensitivity of self-validation (waste \%, mean over ten archives; pool delivery 2.314). The reference rule is
a member in every variant; checkpoint variants use $K=4$; $K$ variants use the default schedule. Largest loss: the largest difference from pool delivery
in any archive (points; negative: every archive improves).}\label{tab:sens}
\footnotesize
\begin{tabular}{@{}lccccc@{}}
\toprule
Variant & Mean & vs.\ default & $<$BestFit & $p$ vs.\ pool & Largest loss\\
\midrule
$K=2$ & 1.892 & $+0.039$ & 10/10 & 0.0010 & $-0.137$\\
$K=3$ & 1.863 & $+0.010$ & 10/10 & 0.0010 & $-0.167$\\
$K=4$, \{100, 200, 400, 800, 1600\} (default) & 1.852 & $+0.000$ & 10/10 & 0.0010 & $-0.172$\\
$K=6$ & 1.850 & $-0.002$ & 10/10 & 0.0010 & $-0.159$\\
$K=8$ & 1.841 & $-0.011$ & 10/10 & 0.0010 & $-0.171$\\
\{100\} & 2.088 & $+0.235$ & 10/10 & 0.0215 & $+0.136$\\
\{100, 400\} & 2.008 & $+0.155$ & 10/10 & 0.0049 & $+0.041$\\
\{100, 400, 1600\} & 1.852 & $-0.000$ & 10/10 & 0.0010 & $-0.164$\\
\{100, 200, 400, 800\} & 1.917 & $+0.064$ & 10/10 & 0.0010 & $-0.095$\\
\{100, 200, 400, 800, 1600, 3200\} & 1.840 & $-0.012$ & 10/10 & 0.0010 & $-0.179$\\
\bottomrule
\end{tabular}
\end{table}

\subsubsection{CPU time per checkpoint replay}\label{sec:latency}
We measured the process CPU time spent inside the synchronous checkpoint replay block for ten DeepSeek witness-set portfolios on the 20 10{,}000-item TEST instances of Table~\ref{tab:svseeds} (200 archive--instance pairs, single process). Table~\ref{tab:latency} gives the median and tail costs. At $m=1{,}600$ the median across archive medians is 299.8\,ms, and the 95th percentile across pairs is 731.0\,ms. Summed over all five checkpoints, replay takes a median of 465.7\,ms per instance (archive medians 332.2 to 940.4\,ms), accounting for a median 25.7\% (18.5 to 59.5\%) of instance CPU time across archives. These measurements exclude scheduling delays. An asynchronous implementation could switch on a later item and would require a separate evaluation.

\begin{table}[ht]
\centering
\caption{Process CPU time per checkpoint replay (ms) on the 20 10{,}000-item TEST instances of Table~\ref{tab:svseeds} across the ten DeepSeek witness-set portfolios (200 archive--instance pairs, single process, Python~3.10 with NumPy~2.2). Archive median and range summarize the ten per-archive medians; pair columns summarize all 200 pairs.}\label{tab:latency}
\footnotesize
\begin{tabular}{@{}lccccc@{}}
\toprule
Checkpoint $m$ & Archive median & Archive range & Pair median & Pair 95th pct. & Pair max\\
\midrule
100 & 6.9 & 4.9--18.1 & 7.1 & 18.1 & 26.1\\
200 & 16.5 & 11.7--40.9 & 17.2 & 40.8 & 59.9\\
400 & 38.8 & 27.9--90.1 & 40.5 & 90.2 & 135.3\\
800 & 103.6 & 74.1--218.5 & 110.1 & 231.6 & 360.9\\
1{,}600 & 299.8 & 211.8--574.2 & 325.8 & 731.0 & 1{,}055.8\\
\midrule
Sum (all five) & 465.7 & 332.2--940.4 & -- & -- & --\\
\bottomrule
\end{tabular}
\end{table}

\section{Other Online Problems}\label{sec:othertasks}

This section gives self-validation on the online job shop, the boundary case of Section~\ref{sec:threats-scope}, and the
details of the online knapsack of Section~\mbox{VI-E}.

\subsection{Online Job Shop by Prefix Replay}\label{sec:ojspreplay}

Self-validation on the job shop assumes that a job's routing and durations become known at its release. The portfolio is
the delivered program plus three greedy additions from the archive, chosen on the 18-instance size pool and eight
instances of each of five generated duration families at capacity 99, each at Kolmogorov--Smirnov distance at least
0.10 from every TEST duration family; each family is normalized by MWKR. At the first feasible dispatch with at least 5 and at least 10 released jobs, respectively, every
member is replayed from time zero on all jobs released so far, and the member with the lowest makespan ratio continues. The
fallback consists of the delivered program and RAISE's published heuristic, the reference rule best on the pool, under
the same rule (Table~\ref{tab:ojspsv}). Pooling the 15 archives, self-validation beats the fallback ($p=0.001$).

Self-validation repairs the poor deliveries: EoH's archives improve from 1.700 to 1.688, in all five seeds.
The arm means of the deliveries that are already good change by less than 0.003, so that over all 15 archives self-validation
delivers 1.684 against 1.687, short of the gain of 0.005 pre-specified for this comparison ($p=0.15$; the search comparison of Section~\ref{sec:ojsp} uses 0.010). These early prefixes may give little evidence for distinguishing good programs. Choosing the best member per instance in hindsight would reach 1.651.

\begin{table}[ht]
\centering
\caption{Self-validation on the online job shop by prefix replay (TEST makespan ratio, mean over five seeds per arm). Fallback: the delivered program and RAISE's published heuristic under the same rule; per-instance best: best portfolio member per TEST instance, never used to choose.}\label{tab:ojspsv}
\footnotesize
\begin{tabular}{@{}lcccc@{}}
\toprule
Archives & Delivered & Self-validation & Fallback & Per-instance best\\
\midrule
EoH & 1.700 & 1.688 & 1.698 & 1.652\\
Witness set & 1.680 & 1.682 & 1.685 & 1.651\\
Fixed five & 1.682 & 1.682 & 1.687 & 1.651\\
\bottomrule
\end{tabular}
\end{table}

\subsection{Online Knapsack}\label{sec:okp}

\subsubsection{Self-validation}
The portfolio has $K=4$ archived members, the delivered program first and then greedy additions on 64 source instances, namely the
24-instance pool and eight instances of each of five generated families (linear, power, lognormal and bimodal densities,
few weights) whose normalized density distribution lies at Kolmogorov--Smirnov distance at least 0.10 from every TEST
class; each family is normalized by the mean of the Adaptive rule, the reference rule of this problem, which is the
fixed last member. At the first item that fits once 10, 20, 40, 80, 160, 320 or 640 items have arrived, every
member is replayed from an empty knapsack on the $k$ items seen so far, with capacity $Ck/n$ rounded to an integer and horizon $k$; checkpoints passed while no item fitted fire at that call, on the same $k$ items.

\subsubsection{Design inputs}
Before the searches, the reference rules and fixed density thresholds were scored on TEST to set the collapse threshold
and to confirm that a training-tuned specialist collapses (a threshold of 2 has a 12.3\% gap on the published instances
and 92.8\% on TEST); a switch between the two baseline rules at 10\% and 25\% of the items, tried on one seventh of
TEST, could not repair a first member that accepts too much. The checkpoint schedule was then chosen on the source instances alone, with reference
rules only. The ten searches used 7.51 million input and 4.24 million output tokens.

\subsubsection{Results}
\begin{figure}[ht]
\centering
\includegraphics[width=252pt]{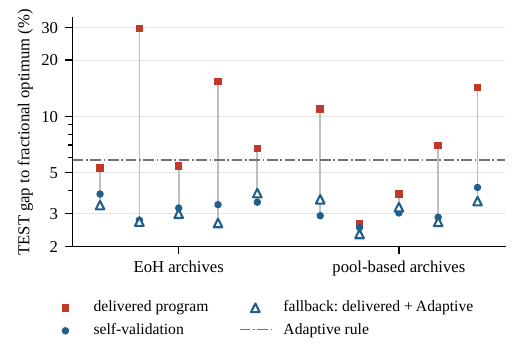}
\caption{Online knapsack per archive (log scale): the delivered program, self-validation,
and the fallback, the same switch with the delivered program and the Adaptive rule as its two members.}
\label{xfig:knapsack}
\end{figure}

The lottery recurs (Table~\ref{tab:okpseeds}, Fig.~\ref{xfig:knapsack}). Self-validation is below the delivered program in every archive (3.21
against 10.11\%, $p=0.001$) and below the Adaptive rule in all ten; on a second draw of the TEST grid (new seeds) it
gives 3.19\%. The reference member was added after the archive portfolio had been scored. Without it, the archive
portfolio gives 3.94\% on TEST and 3.98\% on the second draw ($p=0.001$ on each that the reference member lowers the
gap); it is at least 0.10 below the delivered program
($p=0.002$) and below the Adaptive rule in nine of ten archives. The two-member portfolio of the
delivered program and the Adaptive rule gives 3.10 and 3.01\%; it is better than the archive portfolio in eight of ten
archives, and its advantage over the full portfolio is not resolved in the one-sided tests ($p=0.21$ and $0.09$).

\subsubsection{Continuous form}
At the first item that fits after each further $L$ items, each member is replayed from an empty knapsack on the $k$ items seen so far with capacity $Ck/n$, as at
the checkpoints, and the active member is drawn with probability proportional to $e^{-\eta g_j}$, with $g_j$ the
member's gap to the prefix's fractional optimum in percent; $\eta=\infty$ follows the leader. Chosen from
$L\in\{10,20,40,80\}\times\eta\in\{0.3,1,3,\infty\}$ on the source instances alone, the setting $L=40$,
$\eta=\infty$ (source objective 0.547) gives, for the archive portfolio, a gap of 4.21\% on TEST against
3.94\% for the checkpoint form ($p=0.99$ that it is lower;
Table~\ref{tab:okpseeds}) and 4.16 against 3.98\% on the fresh draw
($p=0.98$). On the knapsack the checkpoint schedule is therefore kept.

\begin{table}[ht]
\centering
\caption{Online knapsack per seed (TEST gap to the fractional optimum, \%). SV: self-validation; Arch.: the archive portfolio without the reference member; Cont.: its continuous form ($L=40$, $\eta=\infty$); Fallback: the delivered program and the Adaptive rule under the same switch; Ref.: per-instance best archived member, never used to choose; Programs: distinct programs per run.}\label{tab:okpseeds}
\footnotesize
\begin{tabular}{@{}lccccccccc@{}}
\toprule
Arm & Seed & Delivered & Oracle & SV & Arch. & Cont. & Fallback & Ref. & Programs\\
\midrule
EoH & 0 & 5.29 & 2.81 & 3.82 & 4.22 & 4.13 & 3.34 & 2.46 & 62\\
EoH & 1 & 29.65 & 2.86 & 2.77 & 3.05 & 3.54 & 2.72 & 2.06 & 60\\
EoH & 2 & 5.41 & 3.05 & 3.22 & 3.31 & 3.35 & 3.00 & 2.16 & 67\\
EoH & 3 & 15.36 & 2.90 & 3.35 & 3.62 & 3.97 & 2.67 & 2.03 & 70\\
EoH & 4 & 6.70 & 3.54 & 3.46 & 3.67 & 4.08 & 3.87 & 2.13 & 63\\
Witness set & 0 & 10.94 & 3.87 & 2.93 & 4.17 & 5.20 & 3.58 & 3.29 & 57\\
Witness set & 1 & 2.65 & 2.65 & 2.53 & 2.71 & 2.66 & 2.33 & 1.96 & 83\\
Witness set & 2 & 3.84 & 2.57 & 3.03 & 3.19 & 3.37 & 3.25 & 1.94 & 86\\
Witness set & 3 & 6.98 & 3.58 & 2.87 & 3.10 & 3.19 & 2.71 & 2.20 & 90\\
Witness set & 4 & 14.31 & 7.56 & 4.15 & 8.37 & 8.63 & 3.50 & 7.16 & 81\\
\bottomrule
\end{tabular}
\end{table}

\section{Limitations}\label{xsec:threats}

This section details the limitations stated in Section~\mbox{VII-C} of the main paper and the conditions of
Section~\mbox{VII-B}.

\subsection{Scope}\label{sec:threats-scope}
Pool-based search repairs delivery on the bin-packing grid and the job shop. Across three language-model generators, self-validation improves mean delivery on bin-packing archives from the witness-set search, EoH, our RAISE re-implementation and EoH-S. It also improves mean delivery on knapsack with one generator; on the job shop it repairs
poor deliveries only.

Self-validation rests on three conditions: the members can re-simulate a prefix of the instance from the requests
alone, the prefix represents the rest of the instance, and it is long enough to separate the members; rate stability
(Proposition~2 of the main paper) formalizes the last two. Online packing, knapsack and assignment problems meet the
first. Independent draws from a common distribution make prefixes representative in expectation. Rate stability further constrains member behavior on inherited states and under replay. Where the item distribution drifts within an instance, the prefix misrepresents the later items and
self-validation, while still below BestFit, is not guaranteed to help: on ND it does not resolvably differ from the program it starts
from on the main archives (12.70 against 12.80\%, $p=0.43$) and is worse on EoH-S's archives with our pool (11.86 against
10.86\%; Section~\ref{sec:newfam}).

The third depends on when the decisive evidence arrives. In an online job shop, with replay thresholds of five and ten released jobs, self-validation repairs EoH's deliveries in all five seeds (from 1.700 to 1.688 in makespan ratio),
and makes little difference to the stronger deliveries. Over all fifteen archives it outperforms the reference-rule fallback ($p=0.001$) but its gain over the delivered programs is not resolved (1.684 against 1.687, $p=0.15$;
Section~\ref{sec:ojspreplay}). On the knapsack the checkpoint form is better than the continuous one (3.94 against 4.21\% for the archive portfolio;
Section~\ref{sec:okp}).

\subsection{Implementation}
RAISE and the online job shop follow our reading of RAISE's paper, which does not reproduce its absolute numbers, so all
comparisons are within our implementation. For EoH-S we evaluate all 128 training instances, as its paper does, rather
than the subset of its public default configuration.

\subsection{Seeds, Generators and Sequential Additions}
The four-method comparison uses five seeds with DeepSeek-flash; the Sonnet~5 replication covers EoH and the witness
set with three seeds, where the smallest attainable $p$ is 0.05, and the GPT-6.1 Terra replication with five. Absolute levels depend on the generator. The DeepSeek
model is accessed through a hosted service whose version can change over time, and the selection controls ran a week
after the witness-set seeds they are compared with. Pool-swap seeds were added in two specified steps after the earlier results were
known; every intermediate result is reported (Table~\ref{tab:looks}), and the $p$ values are not adjusted for these
additions.

\subsection{Measurement and Design Decisions Informed by Data}
Self-validation, including its runtime budget, was
designed after inspecting the per-family TEST results of earlier experiments (the budget after 24 long TEST timeouts in the initial run). Its first configuration (portfolio
rule, $K$ and checkpoints after 100 and 400 items) was fixed before any portfolio was scored. The method as presented
was fixed in two further steps (Section~\ref{sec:history}), so its present configuration was fixed with the results on
TEST and on seven later sets known (FR1 to FR4, NF, NF2 and ND): its checkpoint schedule was chosen on the source instances, and its reference member
was added after a first round of fresh sets. Only on FR5, FR6, NF3 (540 instances, reusing earlier generators with fresh seeds) and NF4 (180 instances from three held-out generators) was no program run before the frozen method and its decision rules were fixed. On these sets the ten main archives are the ones the design was fixed with; the 41 archives of the other groups took no part in fixing it and were evaluated on the four sets afterwards, under a test specified after the confirmations of the main group (Section~\ref{sec:cohortconfirm}). The archive oracle uses TEST only to decompose, never to select, and its held-out version gives the same
decomposition (Table~IV of the main paper). The source families were generated to differ from the TEST
families (Section~\mbox{IV-B}), which uses the definitions of those families but none of their instances; without this
guard the delivered heuristics change by at most 0.01 points on TEST, FR5 and FR6 and by $+0.05$ on NF3 ($p=0.18$;
Section~\ref{sec:noguard}). On the knapsack, the reference member was added after the archive portfolio had been
scored. Before any search, the classical rules were scored on TEST to set the collapse threshold, which labels runs and
enters no choice, and a switch between two classical rules was tried on one seventh of TEST before the checkpoint
schedule was chosen on source instances (Section~\ref{sec:okp}); no generated program was scored on TEST before the
searches. The selection comparisons were designed while
looking at the same 300 TEST instances, and the pool shares TEST's capacities; re-scoring the delivered programs on the
later sets kept the main selection result.

\bibliographystyle{IEEEtran}
\bibliography{refs}